%% file: main.tex
\documentclass[english]{article}
\usepackage[T1]{fontenc}
\usepackage[utf8]{inputenc}
\usepackage{babel}
\usepackage{array}
\usepackage{float}
\usepackage{units}
\usepackage{amsmath}
\usepackage{amsthm}
\usepackage{amssymb}
\usepackage[authoryear]{natbib}
\usepackage[pdfusetitle,
 bookmarks=true,bookmarksnumbered=false,bookmarksopen=false,
 breaklinks=false,pdfborder={0 0 1},backref=false,colorlinks=false]
 {hyperref}

\makeatletter

\newcommand{\lyxmathsym}[1]{\ifmmode\begingroup\def\b@ld{bold}
  \text{\ifx\math@version\b@ld\bfseries\fi#1}\endgroup\else#1\fi}

\let\SF@@footnote\footnote
\def\footnote{\ifx\protect\@typeset@protect
    \expandafter\SF@@footnote
  \else
    \expandafter\SF@gobble@opt
  \fi
}
\expandafter\def\csname SF@gobble@opt \endcsname{\@ifnextchar[
  \SF@gobble@twobracket
  \@gobble
}
\edef\SF@gobble@opt{\noexpand\protect
  \expandafter\noexpand\csname SF@gobble@opt \endcsname}
\def\SF@gobble@twobracket[#1]#2{}
\providecommand{\tabularnewline}{\\}
\floatstyle{ruled}
\newfloat{algorithm}{tbp}{loa}
\providecommand{\algorithmname}{Algorithm}
\floatname{algorithm}{\protect\algorithmname}

\theoremstyle{remark}
\newtheorem{rem}{\protect\remarkname}
\theoremstyle{definition}
\newtheorem{defn}{\protect\definitionname}
\theoremstyle{plain}
\newtheorem{assumption}{\protect\assumptionname}
\theoremstyle{plain}
\newtheorem{thm}{\protect\theoremname}
\theoremstyle{definition}
 \newtheorem{example}{\protect\examplename}
\theoremstyle{plain}
\newtheorem{lem}{\protect\lemmaname}

\@ifundefined{date}{}{\date{}}
\usepackage{iclr2027_conference,times}

\usepackage{hyperref}
\usepackage{url}

\usepackage{algorithmic}
\usepackage{dsfont}

\usepackage{enumitem}
\setlist[itemize]{leftmargin=*}
\setlist[enumerate]{leftmargin=*}

\makeatletter
\newcommand{\setref}[1]{%
  \def\@currentlabel{#1}%
}
\makeatother

\usepackage{pifont}
\usepackage{savefnmark}

\title{Improved Analysis for Stein Variational Gradient Descent}

\author{Zijian Liu\thanks{Work done during an internship at IBM Research.}\\
New York University\\
\texttt{zl3067@stern.nyu.edu}
\And
Soumyadip Ghosh \& Yingdong Lu \& Tomasz Nowicki \\
IBM Research\\
\texttt{\{ghoshs,yingdong,tnowicki\}@us.ibm.com}
}

\iclrfinalcopy 

\makeatother

\providecommand{\assumptionname}{Assumption}
\providecommand{\definitionname}{Definition}
\providecommand{\examplename}{Example}
\providecommand{\lemmaname}{Lemma}
\providecommand{\remarkname}{Remark}
\providecommand{\theoremname}{Theorem}

\begin{document}
\global\long\def\E{\mathbb{E}}%
\global\long\def\F{\mathcal{F}}%
\global\long\def\H{\mathcal{H}}%
\global\long\def\N{\mathbb{N}}%
\global\long\def\O{\mathcal{O}}%
\global\long\def\P{\mathsf{P}}%
\global\long\def\Q{\mathsf{Q}}%
\global\long\def\R{\mathbb{R}}%
\global\long\def\S{\mathrm{S}}%
\global\long\def\T{\mathcal{T}}%
\global\long\def\X{\mathbb{X}}%
\global\long\def\Y{\mathbb{Y}}%

\global\long\def\bA{\boldsymbol{A}}%
\global\long\def\bG{\boldsymbol{G}}%
\global\long\def\bI{\boldsymbol{I}}%
\global\long\def\bJ{\boldsymbol{J}}%

\global\long\def\be{\boldsymbol{e}}%
\global\long\def\bff{\boldsymbol{f}}%
\global\long\def\bg{\boldsymbol{g}}%
\global\long\def\bx{\boldsymbol{x}}%
\global\long\def\by{\boldsymbol{y}}%
\global\long\def\bz{\boldsymbol{z}}%

\global\long\def\calP{\mathcal{P}}%

\global\long\def\defeq{\triangleq}%
\global\long\def\mydots{\dots}%
\global\long\def\1{\mathds{1}}%
\global\long\def\d{\mathrm{d}}%
\global\long\def\Tr{\mathrm{Tr}}%
\global\long\def\op{\mathrm{op}}%
\global\long\def\Fro{\mathrm{F}}%
\global\long\def\support{\mathrm{supp}}%
\global\long\def\num{N}%
\global\long\def\KL{\mathsf{KL}}%
\global\long\def\Leb{\mathsf{Leb}}%
\global\long\def\KSD{\mathsf{KSD}}%
\global\long\def\Law{\mathrm{Law}}%
\global\long\def\Lip{\mathrm{Lip}}%
\global\long\def\stack#1{\vec{#1}}%
\global\long\def\FP{\mathrm{FP}}%

\title{Improved Analysis of Stein Variational Gradient Descent}
\maketitle
\begin{abstract}
Stein Variational Gradient Descent (SVGD) is a particle-based variational
inference method that transports a collection of particles toward
a target distribution through deterministic interacting updates. Existing
convergence analyses of SVGD can broadly be divided into two regimes:
Mean-Field SVGD, which studies the population (infinite-particle)
limit of the algorithm, and Finite-Particle SVGD, which directly analyzes
the practical algorithm with finitely many interacting particles.
Despite substantial recent progress, existing theories in both regimes
typically rely on restrictive assumptions that significantly limit
their applicability. For instance, available convergence guarantees
for Mean-Field SVGD may fail to cover even commonly used target distributions
such as Gaussian mixtures, while existing finite-particle analyses
can impose conditions that exclude even Gaussian target distributions.
In this work, we develop an improved convergence analysis of SVGD
that addresses these limitations in both the mean-field and finite-particle
settings. Our results establish convergence under weaker assumptions
than those required in prior work, thereby covering a broader class
of practically relevant target distributions. Moreover, our analysis
yields improved convergence guarantees over existing results. Together,
these results provide a more general and sharper theoretical understanding
of SVGD and help narrow the gap between its theoretical guarantees
and its practical applicability.
\end{abstract}

\input{introduction.tex}

\input{preliminaries.tex}
\input{algorithms.tex}

\input{conclusion.tex}

\section*{AI use statement}

In this work, we used generative AI tools for editing and polishing
the text. We have not used generative AI tools to generate mathematical
proofs. We have reviewed all AI-assisted work and take responsibility
for the final content of this work, including text, claims, or artifacts
produced with the aid of generative AI.

\section*{Reproducibility statement}

All missing proofs are deferred to the appendix.

\bibliographystyle{iclr2027_conference}
\bibliography{svgd}

\clearpage

\appendix
\input{appendix.tex}

\end{document}

%% file: introduction.tex
\section{Introduction}

Sampling from probability distributions is a fundamental task in Bayesian
inference, machine learning, computational statistics, and related
fields. Classical approaches such as Markov chain Monte Carlo (MCMC)
\citep{10.1063/1.1699114,b1878965-730b-33c7-b1ad-dfd3acb6f61b,10.1214/10-STS351}
generate samples through stochastic transitions, while variational
inference \citep{Blei03042017} typically approximates the target
distribution within a prescribed parametric family. Stein Variational
Gradient Descent (SVGD), introduced by \citet{NIPS2016_b3ba8f1b},
provides an alternative that combines features of particle-based sampling
and variational inference. Starting from a collection of particles,
SVGD deterministically transports them to match the target distribution
through iterative updates designed to decrease the Kullback-Leibler
($\KL$) divergence \citep{10.1214/aoms/1177729694} as rapidly as
possible at each step.

Since its introduction, SVGD has attracted considerable attention
and has been successfully applied to a wide range of problems \citep{pmlr-v70-haarnoja17a,liu2017stein,NIPS2017_443dec30,https://doi.org/10.1029/2019JB018589,Barcelos-RSS-21,pmlr-v155-lambert21a,doi:10.1137/21M1440773,10966056,10.1093/gji/ggaf096},
owing to its strong empirical performance and broad applicability.
Its particle-based formulation is particularly appealing, as it provides
a flexible nonparametric approximation to the target distribution,
while its deterministic updates are straightforward to implement.
This combination of flexibility, algorithmic simplicity, and favorable
empirical performance has made SVGD an appealing alternative to both
conventional MCMC methods and parametric variational inference.

Despite its empirical success, establishing rigorous convergence guarantees
for SVGD has remained challenging. Existing theoretical analyses of
SVGD have largely developed along two directions. The first is the
mean-field regime, in which the number of particles is taken to infinity
and the algorithm is described by the evolution of the underlying
probability measure. The second is the finite-particle regime, which
directly studies the particle-based update implemented in practice.

In the mean-field regime, a series of works \citep{NEURIPS2020_3202111c,pmlr-v162-salim22a,pmlr-v206-sun23d,fujisawa2025on}
has established sublinear convergence rates for SVGD. However, existing
results typically rely on two types of assumptions: one concerns the
smoothness of the potential function $V$ of the target distribution
(see (\ref{eq:obj}) for the definition of $V$), and the other involves
trajectory-dependent bounds, transport inequalities, or functional
inequalities on the target distribution (see Subsection \ref{subsec:Related-Work}
for details). While such assumptions provide useful tools for establishing
convergence, they can be restrictive for general non-log-concave and
multimodal targets. In particular, even setting aside the additional
conditions imposed on the target distribution, Gaussian mixture distributions
can fail to satisfy the existing (generalized) smoothness conditions
on $V$ (see Example \ref{exa:Gaussian-mixture} in Appendix \ref{sec:Gaussian-mixture}).
Therefore, the scope of existing convergence guarantees remains limited.
Motivated by this limitation, we are led to the following research
question:
\begin{center}
\textit{Q1: Can we establish convergence guarantees for Mean-Field
SVGD under more general and less restrictive assumptions that cover
at least Gaussian mixtures as target distributions?}
\par\end{center}

The finite-particle regime has fewer known theoretical results. \citet{NEURIPS2023_54e5d7af}
established the first finite-particle convergence rate for SVGD, showing
convergence in Kernelized Stein Discrepancy ($\KSD$) \citep{pmlr-v48-chwialkowski16,pmlr-v48-liub16,pmlr-v70-gorham17a}
under a decay condition on the kernel derivatives, Talagrand’s $T_{1}$
inequality \citep[Definition 22.1]{villani2009optimal}, and two other
standard assumptions, but with a relatively slow dependence on the
number of particles. More recently, \citet{ICLR2025_a9f61e75} substantially
improved the rate under additional growth and regularity conditions.
However, the additional growth condition excludes even Gaussian targets
(see Subsection \ref{subsec:Related-Work} for details). In a complementary
direction, \citet{NEURIPS2023_c0ae4874} obtained sharper convergence
guarantees for centered Gaussian targets, but their analysis is specialized
to SVGD with bilinear kernels and requires additional conditions on
the initialization. Thus, existing finite-particle analyses either
provide general guarantees under nontrivial structural assumptions
or obtain sharper results in specialized settings. These limitations
naturally motivate the following research question:
\begin{center}
\textit{Q2: Can we establish sharp convergence guarantees for standard
Finite-Particle SVGD under broadly applicable conditions that cover
at least Gaussian target distributions?}
\par\end{center}

\subsection{Our Contributions\protect\footnote{See also Appendix \ref{sec:Comparison} for two tables summarizing
the comparisons with prior work.}}

This work answers the two questions above affirmatively by providing
an improved analysis of SVGD in both mean-field and finite-particle
regimes. Specifically, we establish the following results:
\begin{enumerate}
\item To address \textit{Q1}, we prove in Theorem \ref{thm:MF-SVGD-rate}
that Mean-Field SVGD converges for $\beta$-upper smooth $V$ (see
Assumption \ref{enu:MF-SVGD-upper-smooth}) without requiring any
extra structural assumptions on the target distribution, while retaining
the best-known $\O(1/T)$ convergence rate, where $T$ denotes the
number of iterations. Notably, $\beta$-upper smoothness is a strict
relaxation of the $\beta$-smoothness assumption adopted in many prior
works and, importantly, is satisfied by all Gaussian mixture distributions.
\item Furthermore, we propose a new adaptive stepsize strategy in Theorem
\ref{thm:MF-NSVGD-rate}, yielding an improved rate with a better
higher-order term than that in Theorem \ref{thm:MF-SVGD-rate}.
\item As a byproduct, Theorem \ref{thm:MF-SVGD-SLSI-rate} establishes a
linear convergence rate under the same $\beta$-upper smoothness condition
when the target distribution additionally satisfies the Stein-log-Sobolev
inequality \citep{JMLR:v24:20-602,carrillo2024stein}.
\item To address \textit{Q2}, we prove in Theorem \ref{thm:FP-SVGD-better-rate}
that Finite-Particle SVGD achieves an $\O(1/\sqrt{\num})$ convergence
rate, where $\num$ denotes the number of particles, matching the
best-known bound in the literature, while avoiding the additional
growth condition and thereby covering Gaussian targets. Moreover,
we highlight that our bound is attainable with $T=\num^{2}$ iterations,
which substantially sharpens the known iteration complexity $T=\num^{\frac{2-\alpha}{1-2\alpha}}$,
since the latter can become arbitrarily large as $\alpha\to1/2$,
where $\alpha\in\left[0,1/2\right)$ parameterizes the growth condition.
Thus, our result simultaneously weakens the assumptions and improves
the iteration complexity.
\item Moreover, under an even weaker set of assumptions, we show in Theorem
\ref{thm:FP-SVGD-worse-rate} that Finite-Particle SVGD converges
at a rate of $\O(1/\sqrt[3]{\num})$ with $T=\num^{\frac{3}{2}}$
iterations. Although this rate is slower than that in Theorem \ref{thm:FP-SVGD-better-rate},
it holds under strictly weaker assumptions and therefore provides
a favorable convergence guarantee in a more general setting.
\end{enumerate}
For both regimes, our proofs contain several novel ideas that may
be of independent interest and potentially useful for future research.
For details, we refer readers to Appendices \ref{sec:general-lemmas},
\ref{sec:MF-SVGD-proofs} (especially Subsection \ref{subsec:MF-SVGD-analysis}),
and \ref{sec:FP-SVGD-proofs} (especially Subsection \ref{subsec:FP-SVGD-analysis}).

\subsection{Related Work\label{subsec:Related-Work}}

The SVGD algorithm was first proposed by \citet{NIPS2016_b3ba8f1b}
as a particle-based method for approximate Bayesian inference. Since
then, a large body of work has investigated its theoretical properties,
including its limiting behavior and convergence guarantees.

\paragraph{SVGD in discrete time.}

Existing discrete-time analyses of SVGD have mainly proceeded in two
directions: the mean-field regime, which studies the evolution of
the probability distribution arising in the population limit of the
algorithm, and the finite-particle setting, which directly analyzes
the interacting particle system implemented in practice. These two
regimes capture complementary aspects of SVGD and have led to fruitful
theoretical results in the literature.

In the mean-field regime, assuming that $V$ is twice differentiable
and $\beta$-smooth for some $\beta>0$ (i.e., $\left\Vert \nabla^{2}V\right\Vert _{\op}\leq\beta$),
\citet{NEURIPS2020_3202111c} established the first $\O(1/T)$ convergence
rate for SVGD. However, their proof critically relies on the assumption
that the trajectory has a uniformly bounded $\KSD$ and requires a
known upper bound on the $\KSD$ to determine the stepsize. Later,
\citet{pmlr-v162-salim22a} obtained the same $\O(1/T)$ rate under
the same differentiability and smoothness conditions on $V$, while
replacing the restrictive condition in \citet{NEURIPS2020_3202111c}
with Talagrand’s $T_{1}$ inequality. Subsequently, \citet{pmlr-v206-sun23d}
extended the approach of \citet{pmlr-v162-salim22a} to twice differentiable
$(\beta_{0},\beta_{1})$-smooth $V$ (i.e., $\left\Vert \nabla^{2}V\right\Vert _{\op}\leq\beta_{0}+\beta_{1}\left\Vert \nabla V\right\Vert $
for some $\beta_{0},\beta_{1}\geq0$) \citep{Zhang2020Why} and to
the generalized $T_{p}$ inequality \citep[Definition 1]{pmlr-v206-sun23d}
for some $p\geq1$. However, this extension requires a new, additional
assumption on the target distribution (see their Assumption ($\mathrm{poly}$,
$\mathrm{Q}$)). Recently, for twice differentiable and $\beta$-smooth
$V$, \citet{fujisawa2025on} proved a sublinear convergence rate
for the $\KL$ divergence under the log-Sobolev inequality \citep{3f89ed44-5628-3112-93f5-de6a2b2ab43a},
together with other technical requirements on the target distribution.
However, as mentioned previously, these results do not apply to general
Gaussian mixture distributions because such targets can fail to satisfy
the required (generalized) smoothness conditions on $V$. See Example
\ref{exa:Gaussian-mixture} in Appendix \ref{sec:Gaussian-mixture}
for a concrete illustration.

In the finite-particle regime, the convergence analysis is known to
be more difficult, and the first finite-time convergence rate was
derived by \citet{NEURIPS2023_54e5d7af}, showing a convergence rate
$\O(1/\sqrt{\log\log\num})$ for $\KSD$ after $T=\log\log\num$ iterations.
Their analysis assumes a decay condition on the kernel derivatives
(see their Assumption 3), Talagrand’s $T_{1}$ inequality (equivalently,
the target distribution is sub-Gaussian), and two other standard assumptions.
More recently, \citet{ICLR2025_a9f61e75} proved a sharper $\O(1/\sqrt{\num})$
rate under additional growth and regularity conditions, after $T=\num^{\frac{2-\alpha}{1-2\alpha}}$
iterations\footnote{This statement is based on the updated arXiv version of \citet{ICLR2025_a9f61e75}.
The number of iterations in the conference version contains typos,
as noted by the authors of the paper.}, where $\alpha\in\left[0,1/2\right)$ and the potential $V$ is required
to satisfy $\left\Vert \nabla V\right\Vert \leq A\left(V-\inf V\right)^{\alpha}$
for some constant $A>0$ (i.e., the growth condition; see their Assumption
2.(b)). However, this growth condition excludes even the standard
Gaussian distribution as a target, since the Gaussian potential requires
$\alpha=1/2$. In another line of work, \citet{NEURIPS2023_c0ae4874}
focused specifically on centered Gaussian targets and established
linear convergence of the empirical covariance matrix, but their analysis
is specialized to SVGD with bilinear kernels and requires additional
conditions on the initialization.

\paragraph{SVGD in continuous time.}

Another line of work studies SVGD through its continuous-time limit,
obtained by letting the stepsize tend to zero. This perspective, first
investigated by \citet{NIPS2017_17ed8abe}, describes the continuous-time
behavior of the particle distribution and provides an alternative
framework for analyzing the dynamics and convergence behavior of SVGD. 

Similar to the discrete-time setting, existing theoretical studies
of SVGD in continuous time can also be broadly divided into the mean-field
regime, often formulated as a gradient flow, and the finite-particle
regime. Since continuous-time SVGD is not the main focus of this paper,
and to keep the discussion concise, we do not review these two lines
of work separately; instead, we refer readers to the relevant literature
\citep{doi:10.1137/18M1187611,NEURIPS2020_16f8e136,nusken2023stein,NEURIPS2023_aebbbfa9,JMLR:v24:20-602,carrillo2024stein,carrillo2025convergence,carrillo2026stein,chizat2026quantitative,balasubramanian2026uniform,teolis2026riesz}.

\paragraph{Variants of SVGD.}

In addition to the original formulation of SVGD, a broad range of
variants have been developed in the literature to adapt the method
to different computational settings, target geometries, and model
structures. Examples include Amortized SVGD \citep{feng2017learning},
Riemannian SVGD \citep{liu2018riemannian}, Gradient-Free SVGD \citep{pmlr-v80-han18b},
Graphical SVGD \citep{pmlr-v80-wang18l}, Message Passing SVGD \citep{pmlr-v80-zhuo18a},
Parallel SGLD plus repulsion \citep{gallego2018stochastic}, Matrix
SVGD \citep{NEURIPS2019_5dcd0ddd}, Random Batch Method SVGD \citep{10.2140/camcos.2020.15.37},
Stochastic Particle-Optimization Sampling \citep{pmlr-v108-zhang20d,hong2026mean},
Projected SVGD \citep{NEURIPS2020_14faf969}, Stochastic SVGD \citep{NEURIPS2020_d03a857a},
Sliced SVGD \citep{gong2021sliced}, Annealed SVGD \citep{d'angelo2021annealed},
Hybrid-kernel SVGD \citep{d2021stein,macdonald2025convergence}, Grassmann
SVGD \citep{pmlr-v151-liu22a}, Mirrored SVGD \citep{shi2022sampling},
Normalized SVGD \citep{pmlr-v162-xu22d}, Multilevel SVGD \citep{pmlr-v145-alsup22a},
Virtual Particle SVGD and Global Batch SVGD \citep{NEURIPS2023_9bf1962c},
Regularized SVGD \citep{he2025regularized,he2026finite}, Noisy SVGD
\citep{ICLR2025_410bbba8}, SVGD with adaptive kernel selection \citep{melcher2025adaptive},
and Accelerated SVGD \citep{10.1007/978-3-032-03921-7_9}.

%% file: preliminaries.tex
\section{Preliminaries}

\paragraph{Notation.}

$\N$ denotes the set of natural numbers (excluding $0$). $\left[n\right]\defeq\left\{ 1,\mydots,n\right\} ,\forall n\in\N$.
$\left\langle \cdot,\cdot\right\rangle $ is the Euclidean inner product
and $\left\Vert \cdot\right\Vert \defeq\sqrt{\left\langle \cdot,\cdot\right\rangle }$
is the standard $2$-norm. $\left\Vert \cdot\right\Vert _{\op}$ and
$\left\Vert \cdot\right\Vert _{\Fro}$ denote the operator norm and
the Frobenius norm, respectively. $\Tr$ is the trace operator. $\bI$
denotes the identity map and $\bJ$ denotes the Jacobian matrix. $\Delta$
represents the Laplacian operator. Given $f:\R^{d}\times\R^{d}\to\R$,
$\nabla_{2}f(\bx,\by)$ and $\nabla_{2}^{2}f(\bx,\by)$ denote the
gradient and Hessian w.r.t. $\by$, respectively (whenever well-defined).
Given $\bff:\R^{d}\to\R^{d}$, $\left\langle \nabla,\bff\right\rangle \defeq\sum_{i=1}^{d}\partial_{i}f_{i}$
denotes the divergence of $\bff$. $\Leb_{d}$ is the Lebesgue measure
on $\R^{d}$. Given two probability measures $\P$ and $\Q$ on a
common measurable space $\X$ equipped with $\sigma$-algebra $\Sigma_{\X}$,
$\P\ll\Q$ means that $\P$ is absolutely continuous w.r.t. $\Q$.
The Kullback-Leibler ($\KL$) divergence between $\P$ and $\Q$ is
defined as $\KL(\P\Vert\Q)\defeq\int\log\left(\frac{\d\P}{\d\Q}\right)\d\P$
when $\P\ll\Q$, and $\KL(\P\Vert\Q)\defeq+\infty$ otherwise. For
$n\in\N$, $\P^{\otimes n}$ denotes the $n$-fold product measure
of $\P$ on $(\X^{n},\Sigma_{\X}^{\otimes n})$. Given another measurable
space $(\Y,\Sigma_{\Y})$ and a measurable function $f:\X\to\Y$,
the pushforward measure $f_{\#}\P(\cdot)$ on $(\Y,\Sigma_{\Y})$
is defined by $f_{\#}\P(A)\defeq\P(f^{-1}(A)),\forall A\in\Sigma_{\Y}$.

\paragraph{Objective.}

Our goal is to sample from a probability measure $\Q$ on $\R^{d}$
with density (w.r.t. $\Leb_{d}$)
\begin{eqnarray}
q(\bx)=\frac{\exp(-V(\bx))}{Z} & \text{where} & V:\R^{d}\to\R\text{ and }Z\defeq\int_{\R^{d}}\exp(-V(\bx))\d\bx<+\infty.\label{eq:obj}
\end{eqnarray}

\begin{rem}
Unless otherwise specified, $\Q$ hereinafter denotes the target distribution
defined in (\ref{eq:obj}).
\end{rem}

\paragraph{Reproducing kernel Hilbert space.}

We provide basic background on reproducing kernel Hilbert spaces.
For more details on the basic properties and applications, we refer
readers to, e.g., \citet{saitoh2016theory}. In what follows, $\X$
denotes an arbitrary set, which can be abstract and not necessarily
a subset of $\R^{d}$.
\begin{defn}[Reproducing kernel Hilbert space]
\label{def:RKHS}A Hilbert space $\H\subseteq\R^{\X}$, equipped
with an inner product $\left\langle \cdot,\cdot\right\rangle _{\H}$
and the induced norm $\left\Vert \cdot\right\Vert _{\H}\defeq\sqrt{\left\langle \cdot,\cdot\right\rangle _{\H}}$,
is called a Reproducing Kernel Hilbert Space (RKHS) if $\sup_{f\in\H,\left\Vert f\right\Vert _{\H}\leq1}\left|f(\bx)\right|<+\infty$
for every $\bx\in\X$.
\end{defn}
By the Moore-Aronszajn theorem \citep{6fc4e20b-e6b8-3651-8988-bc9975065f31},
every RKHS is associated with a unique symmetric positive definite
kernel\footnote{This means that $K(\bx,\by)=K(\by,\bx)$ for all $\bx,\by\in\X$ and
$\sum_{i=1}^{n}\sum_{j=1}^{n}a_{i}a_{j}K(\bx_{i},\bx_{j})\geq0$ for
every $n\in\N$, $\left\{ a_{i}\in\R\right\} _{i=1}^{n}$, and $\left\{ \bx_{i}\in\X\right\} _{i=1}^{n}$.} $K:\X\times\X\to\R$ called the reproducing kernel, such that $K(\bx,\cdot)\in\H,\forall\bx\in\X$
and $f(\bx)=\left\langle f,K(\bx,\cdot)\right\rangle _{\H},\forall f\in\H,\bx\in\X$,
where the latter identity is known as the reproducing property. Conversely,
given a symmetric positive definite kernel $K:\X\times\X\to\R$, there
exists a unique RKHS $\H\subseteq\R^{\X}$ whose reproducing kernel
is $K$. 

Accordingly, throughout the remainder of the paper, we use the tuple
$(\H,K,\X)$ to denote an RKHS $\H$ on $\X$ with reproducing kernel
$K$.

\begin{defn}[Product RKHS]
\label{def:RKHS-d}Given an RKHS $(\H,K,\X)$ and $d\in\N$, we define
the product RKHS $\H^{d}\defeq\left\{ \bff=(f_{1},f_{2},\mydots,f_{d})^{\top}:f_{i}\in\H,\forall i\in\left[d\right]\right\} \subseteq(\R^{d})^{\X}$.
The space $\H^{d}$ is a Hilbert space equipped with inner product
$\left\langle \bff,\bg\right\rangle _{\H^{d}}\defeq\sum_{i=1}^{d}\left\langle f_{i},g_{i}\right\rangle _{\H},\forall\bff,\bg\in\H^{d}$.
\end{defn}

\paragraph{Langevin Stein operator.}

We provide the definition of the Langevin Stein operator \citep{stein1972bound,NIPS2015_698d51a1}.
Here, $\Q$ need not denote the target distribution introduced earlier.
\begin{defn}[Langevin Stein operator]
\label{def:Langevin-Stein-op}Given a probability measure $\Q$ on
$\R^{d}$ with a differentiable density $q>0$, the Langevin Stein
operator $\T_{\Q}:(\R^{d})^{(\R^{d})}\to\R^{(\R^{d})}$ is defined
as
\[
\T_{\Q}\left[\bff\right]\defeq\left\langle \nabla\log q,\bff\right\rangle +\left\langle \nabla,\bff\right\rangle .
\]
\end{defn}

\paragraph{Kernelized Stein discrepancy.}

We provide the definition of the kernelized Stein discrepancy \citep{pmlr-v48-chwialkowski16,pmlr-v48-liub16,pmlr-v70-gorham17a}.
Here, $\Q$ need not denote the target distribution introduced earlier.
\begin{defn}[Kernelized Stein discrepancy]
\label{def:KSD}Given an RKHS $(\H,K,\R^{d})$, let $\P$ be a probability
measure on $\R^{d}$ and $\T_{\Q}$ be the Langevin Stein operator
associated with a probability measure $\Q$ on $\R^{d}$ with a differentiable
density $q>0$ (cf. Definition \ref{def:Langevin-Stein-op}), then
the Kernelized Stein Discrepancy ($\KSD$) between $\P$ and $\Q$
is defined as
\[
\KSD_{\H}(\P\Vert\Q)\defeq\sup_{\bff\in\H^{d},\left\Vert \bff\right\Vert _{\H^{d}}\leq1}\E_{\bx\sim\P}\left[\T_{\Q}\left[\bff\right](\bx)\right].
\]
\end{defn}

%% file: algorithms.tex
\section{Stein Variational Gradient Descent}

In this section, we present our new convergence results for SVGD.
In Subsection \ref{subsec:MF-SVGD}, we focus on Mean-Field SVGD,
i.e., the infinite-particle limit of the practical algorithm. In Subsection
\ref{subsec:FP-SVGD}, we turn our attention to Finite-Particle SVGD,
i.e., the algorithm actually implemented in practice.

\subsection{Mean-Field SVGD\label{subsec:MF-SVGD}}

\begin{algorithm}[H]
\caption{\label{alg:MF-SVGD}Mean-Field Stein Variational Gradient Descent
\citep{NIPS2016_b3ba8f1b}}

\begin{algorithmic}[1]

\STATE \textbf{Input:} initial probability measure $\P_{1}$ on $\R^{d}$,
symmetric positive definite kernel $K:\R^{d}\times\R^{d}\to\R$, stepsize
$\left\{ \eta_{t}>0\right\} _{t=1}^{T}$

\FOR{$t=1$ \textbf{to} $T$}

\STATE $\P_{t+1}=\left(\bI-\eta_{t}\bg_{\Q}\left[\P_{t}\right]\right)_{\#}\P_{t}$
where $\bg_{\Q}\left[\P\right](\cdot)=\E_{\bx\sim\P}\left[K(\cdot,\bx)\nabla V(\bx)-\nabla_{2}K(\cdot,\bx)\right]$

\ENDFOR

\end{algorithmic}
\end{algorithm}

We present Mean-Field SVGD in Algorithm \ref{alg:MF-SVGD}. At each
iteration, Mean-Field SVGD directly updates the probability distribution
$\P_{t}$ by pushing it forward through the transport map $\bI-\eta_{t}\bg_{\Q}\left[\P_{t}\right]$,
rather than evolving a finite collection of particles. This update
can be viewed as the population limit of the practical SVGD update
and produces a sequence of probability measures that aims to approach
the target distribution $\Q$. Although Mean-Field SVGD is generally
not directly implementable in practice, it provides a natural first
step toward understanding the convergence behavior of SVGD and has
therefore been extensively studied.

Next, we list the assumptions on which our analysis for Mean-Field
SVGD relies.
\begin{assumption}
\label{assu:MF-SVGD}We make the following assumptions:
\begin{enumerate}
\item \setref{\ref*{assu:MF-SVGD}.\arabic*}\label{enu:MF-SVGD-upper-smooth}$V$
is differentiable and $\beta$-upper smooth for some $\beta>0$, i.e.,
\[
V(\bx)\leq V(\by)+\left\langle \nabla V(\by),\bx-\by\right\rangle +\frac{\beta}{2}\left\Vert \bx-\by\right\Vert ^{2},\forall\bx,\by\in\R^{d}.
\]
\item \setref{\ref*{assu:MF-SVGD}.\arabic*}\label{enu:MF-SVGD-initial}The
initial probability measure $\P_{1}$ satisfies $\KL(\P_{1}\Vert\Q)<+\infty$.
\item \setref{\ref*{assu:MF-SVGD}.\arabic*}\label{enu:MF-SVGD-kernel}The
kernel function $K$ satisfies the following conditions: (a) $K\in C^{2}(\R^{d}\times\R^{d},\R)$;
(b) $K_{0}\defeq\sup_{\bx\in\R^{d}}\left\Vert K(\cdot,\bx)\right\Vert _{\H}<+\infty$;
and (c) $K_{1}\defeq\sup_{\bx\in\R^{d}}\left\Vert \nabla_{2}K(\cdot,\bx)\right\Vert _{\H^{d}}<+\infty$.
\end{enumerate}
\end{assumption}

\paragraph{Discussion of Assumption \ref{assu:MF-SVGD}.}

As far as we are aware, Assumption \ref{assu:MF-SVGD} captures a
minimal set of conditions for the convergence analysis of Mean-Field
SVGD. As discussed in Subsection \ref{subsec:Related-Work}, prior
convergence analyses of Mean-Field SVGD typically impose additional
conditions on the algorithm trajectory or structural assumptions on
the target distribution, such as Talagrand’s $T_{1}$ inequality.
In contrast, our analysis proceeds under Assumption \ref{assu:MF-SVGD}
alone, without requiring such additional transport or functional inequalities.
Consequently, our result applies under a weaker and more broadly applicable
set of assumptions, thereby covering a broader range of settings.

In particular, Assumption \ref{enu:MF-SVGD-upper-smooth} requires
only that the potential $V$ be $\beta$-upper smooth instead of being
$\beta$-smooth \citep{NEURIPS2020_3202111c,pmlr-v162-salim22a,fujisawa2025on}
or $(\beta_{0},\beta_{1})$-smooth \citep{pmlr-v206-sun23d}. Since
$\beta$-smoothness implies $\beta$-upper smoothness but not vice
versa, Assumption \ref{enu:MF-SVGD-upper-smooth} is a strict relaxation
of the smoothness assumption in these prior works. Although $\beta$-upper
smoothness is not directly comparable to $(\beta_{0},\beta_{1})$-smoothness,
we highlight an important distinction that Gaussian mixture distributions
are always $\beta$-upper smooth for some $\beta>0$, but may fail
to satisfy any $(\beta_{0},\beta_{1})$-smoothness condition (and
hence any $\beta$-smoothness condition) required in existing analyses.
See Example \ref{exa:Gaussian-mixture} in Appendix \ref{sec:Gaussian-mixture}
for details.

Lastly, we note that Assumptions \ref{enu:MF-SVGD-initial} and \ref{enu:MF-SVGD-kernel}
are standard in the existing literature. For example, the widely used
Radial Basis Function (RBF) kernel, also known as the Gaussian kernel,
satisfies Assumption \ref{enu:MF-SVGD-kernel}.

\paragraph{Convergence rates.}

Our first new result for Mean-Field SVGD is stated in Theorem \ref{thm:MF-SVGD-rate}.
\begin{thm}[Simplified version of Theorem \ref{thm:MF-SVGD-rate-full}]
\label{thm:MF-SVGD-rate}Under Assumption \ref{assu:MF-SVGD}, let
the stepsize $\left\{ \eta_{t}\right\} _{t=1}^{T}$ be
\[
\eta_{t}=\min\left\{ \frac{1}{K_{0}^{2}\beta+2K_{1}^{2}},\frac{1}{2K_{1}\left[\sqrt{2(K_{0}^{2}\beta+2K_{1}^{2})\KL(\P_{1}\Vert\Q)}+4K_{1}\KL(\P_{1}\Vert\Q)\right]}\right\} ,\forall t\in\left[T\right],
\]
then Mean-Field SVGD (Algorithm \ref{alg:MF-SVGD}) guarantees that
\begin{eqnarray*}
\KSD_{\H}^{2}(\bar{\P}_{T}\Vert\Q)\lesssim\frac{K_{1}^{2}\KL^{2}(\P_{1}\Vert\Q)+\left(K_{0}^{2}\beta+K_{1}^{2}\right)\KL(\P_{1}\Vert\Q)}{T} & \text{where} & \bar{\P}_{T}\defeq\frac{\sum_{t=1}^{T}\P_{t}}{T}.
\end{eqnarray*}
\end{thm}
Theorem \ref{thm:MF-SVGD-rate} establishes an $\O(1/T)$ convergence
rate in terms of the standard squared $\KSD$ criterion, matching
the rates obtained in prior work \citep{NEURIPS2020_3202111c,pmlr-v162-salim22a,pmlr-v206-sun23d},
while requiring only the weaker Assumption \ref{assu:MF-SVGD} and
no additional structural assumptions on $\Q$. To the best of our
knowledge, this is the first result that applies to arbitrary Gaussian
mixture targets.

Next, Theorem \ref{thm:MF-NSVGD-rate} provides another new result,
showing that an adaptive stepsize can further improve the dependence
on $\KL^{2}(\P_{1}\Vert\Q)$, which may be large under poor initialization.
\begin{thm}[Simplified version of Theorem \ref{thm:MF-NSVGD-rate-full}]
\label{thm:MF-NSVGD-rate}Under Assumption \ref{assu:MF-SVGD}, let
the stepsize $\left\{ \eta_{t}\right\} _{t=1}^{T}$ be
\[
\eta_{t}=\frac{\gamma_{t}}{\left\Vert \bg_{\Q}\left[\P_{t}\right]\right\Vert _{\H^{d}}},\gamma_{t}=\min\left\{ \frac{1}{2K_{1}},\sqrt{\frac{2\KL(\P_{1}\Vert\Q)}{(K_{0}^{2}\beta+2K_{1}^{2})T}}\right\} ,\forall t\in\left[T\right],
\]
then Mean-Field SVGD (Algorithm \ref{alg:MF-SVGD}) guarantees that
\begin{eqnarray*}
\KSD_{\H}^{2}(\bar{\P}_{T}\Vert\Q)\lesssim\frac{K_{1}^{2}\KL^{2}(\P_{1}\Vert\Q)}{T^{2}}+\frac{\left(K_{0}^{2}\beta+K_{1}^{2}\right)\KL(\P_{1}\Vert\Q)}{T} & \text{where} & \bar{\P}_{T}\defeq\frac{\sum_{t=1}^{T}\P_{t}}{T}.
\end{eqnarray*}
\end{thm}
\begin{rem}
The time horizon $T$ in $\left\{ \gamma_{t}\right\} _{t=1}^{T}$
can be replaced by $t$ if $T$ is unknown in advance, at the cost
of changing the second $\O(1/T)$ term to $\O(\log^{2}T/T)$.
\end{rem}
Compared to Theorem \ref{thm:MF-SVGD-rate}, the rate in Theorem \ref{thm:MF-NSVGD-rate}
has a smaller higher-order term, which is due to the adaptive normalization
factor $\left\Vert \bg_{\Q}\left[\P_{t}\right]\right\Vert _{\H^{d}}$.
The stepsize design is inspired by Normalized Gradient Descent \citep{nesterov1984minimization}.
Specifically, the term quadratic in the initial $\KL$ divergence
improves from $\O(K_{1}^{2}\KL^{2}(\P_{1}\Vert\Q)/T)$ to $\O(K_{1}^{2}\KL^{2}(\P_{1}\Vert\Q)/T^{2})$,
while the leading $\O(1/T)$ term remains unchanged. Thus, the adaptive
stepsize retains the best-known $\O(1/T)$ dependence on the number
of iterations while becoming less sensitive to a large initial $\KL$
divergence $\KL(\P_{1}\Vert\Q)$.

Lastly, one may wonder whether convergence can be established in $\KL$
divergence rather than $\KSD$, thereby providing a stronger notion
of convergence. In Theorem \ref{thm:MF-SVGD-SLSI-rate}, under the
Stein-log-Sobolev inequality \citep{JMLR:v24:20-602,carrillo2024stein},
we show that Mean-Field SVGD converges linearly in $\KL$ divergence.
For details, we refer interested readers to Appendix \ref{sec:MF-SVGD-proofs}.

\paragraph{Proofs.}

Due to limited space, we defer all proofs to Appendix \ref{sec:MF-SVGD-proofs}.
In particular, in Subsection \ref{subsec:MF-SVGD-analysis}, we provide
a detailed discussion of the proof roadmap and the main novel ideas
in our analysis.

Here, we provide a high-level overview of our proof strategy and highlight
the main novel technical ideas. Our analysis consists of three key
ingredients. First, we show a new inequality that bounds the expected
gradient norm of the target potential $\E_{\bx\sim\P}\left[\left\Vert \nabla V(\bx)\right\Vert \right]$
in terms of $\KL(\P\Vert\Q)$ for any $\P$, which plays a key role
in establishing the well-posedness of Mean-Field SVGD under $\beta$-upper
smoothness. Second, we prove a one-step $\KL$ descent inequality
for a general update (similar to those in prior work). Third, we establish
a novel bound on $\left\Vert \bg_{\Q}\left[\P\right]\right\Vert _{\H^{d}}$
in terms of $\KL(\P\Vert\Q)$, which enables the use of a nonadaptive
stepsize. The adaptive stepsize analysis, on the other hand, only
requires the first two ingredients. We refer readers to the appendix
for further details.

\subsection{Finite-Particle SVGD\label{subsec:FP-SVGD}}

\begin{algorithm}[H]
\caption{\label{alg:FP-SVGD}Finite-Particle Stein Variational Gradient Descent
\citep{NIPS2016_b3ba8f1b}}

\begin{algorithmic}[1]

\STATE \textbf{Input:} initial points $\left\{ \bx_{i}(1)\in\R^{d}\right\} _{i=1}^{\num}$,
symmetric positive definite kernel $K:\R^{d}\times\R^{d}\to\R$, stepsize
$\left\{ \eta_{t}>0\right\} _{t=1}^{T}$

\FOR{$t=1$ \textbf{to} $T$}

\STATE $\bx_{i}(t+1)=\bx_{i}(t)-\frac{\eta_{t}}{\num}\sum_{j=1}^{\num}K(\bx_{i}(t),\bx_{j}(t))\nabla V(\bx_{j}(t))-\nabla_{2}K(\bx_{i}(t),\bx_{j}(t)),\forall i\in\left[\num\right]$

\ENDFOR

\end{algorithmic}
\end{algorithm}

We present Finite-Particle SVGD in Algorithm \ref{alg:FP-SVGD}. The
algorithm maintains $\num$ particles and, at each iteration, updates
the particles simultaneously through kernel-based interactions that
guide them toward the target distribution. Equivalently, the algorithm
evolves the empirical measure $\hat{\P}_{t}\defeq\frac{1}{\num}\sum_{i=1}^{\num}\delta_{\bx_{i}(t)}$
according to $\bx_{i}(t+1)=\bx_{i}(t)-\eta_{t}\bg_{\Q}[\hat{\P}_{t}](\bx_{i}(t)),\forall i\in\left[\num\right]$,
which serves as a finite-particle approximation to the target distribution
$\Q$. Unlike Mean-Field SVGD, Finite-Particle SVGD is directly implementable
in practice and corresponds to the algorithm actually used in applications.
However, despite its practical relevance, fewer theoretical guarantees
are known due to the difficulty of finite-particle analysis.

Next, we list the assumptions on which our analysis for Finite-Particle
SVGD relies.
\begin{assumption}
\label{assu:FP-SVGD}We make the following assumptions:
\begin{enumerate}
\item \setref{\ref*{assu:FP-SVGD}.\arabic*}\label{enu:FP-SVGD-smooth+lb}$V$
is twice differentiable, $\beta$-smooth for some $\beta>0$, and
lower bounded, i.e.,
\begin{eqnarray*}
\sup_{\bx\in\R^{d}}\left\Vert \nabla^{2}V(\bx)\right\Vert _{\op}\leq\beta & \text{and} & V_{\star}\defeq\inf_{\bx\in\R^{d}}V(\bx)>-\infty.
\end{eqnarray*}
\item \setref{\ref*{assu:FP-SVGD}.\arabic*}\label{enu:FP-SVGD-initial}The
initial point $\stack{\bx}(1)\defeq(\bx_{1}^{\top}(1),\mydots,\bx_{\num}^{\top}(1))^{\top}\in(\R^{d})^{\num}$
is random and satisfies the following two conditions:
\begin{enumerate}
\item $\stack{\bx}(1)\in\S_{1}\defeq\left\{ (\bx_{1}^{\top},\mydots,\bx_{\num}^{\top})^{\top}\in(\R^{d})^{\num}:\frac{1}{\num}\sum_{i=1}^{\num}V(\bx_{i})<V^{\star}\right\} $
for some constant $V^{\star}$;
\item $\KL(\Law(\stack{\bx}(1))\Vert\Q^{\otimes\num})\leq C_{\KL}d\num$
for some constant $C_{\KL}>0$.
\end{enumerate}
\item \setref{\ref*{assu:FP-SVGD}.\arabic*}\label{enu:FP-SVGD-kernel}The
kernel function $K$ satisfies the following conditions: (a) $K\in C^{2}(\R^{d}\times\R^{d},\R)$;
(b) $K_{0}\defeq\sup_{\bx\in\R^{d}}\left\Vert K(\cdot,\bx)\right\Vert _{\H}<+\infty$;
(c) $K_{1}\defeq\sup_{\bx\in\R^{d}}\left\Vert \nabla_{2}K(\cdot,\bx)\right\Vert _{\H^{d}}<+\infty$;
and (d) $K_{2}\defeq\sup_{\bx,\by\in\R^{d}}\left\Vert \nabla_{2}^{2}K(\bx,\by)\right\Vert _{\Fro}<+\infty$.
\item \setref{\ref*{assu:FP-SVGD}.\arabic*}\label{enu:FP-SVGD-optional}(\textbf{Optional})
There exists a constant $C_{\star}>0$ such that
\[
\sup_{\bx\in\R^{d}}\left\langle \nabla_{2}K(\bx,\bx),\nabla V(\bx)\right\rangle +K(\bx,\bx)\Delta V(\bx)-\Delta_{2}K(\bx,\bx)\leq C_{\star}d,
\]
where $\Delta_{2}$ denotes the Laplacian operator w.r.t. the second
argument.
\end{enumerate}
\end{assumption}
\begin{rem}
In fact, the specific form of (\ref{eq:obj}), together with $\beta$-smoothness
(or even the weaker $\beta$-upper smoothness), already implies that
$V$ is uniformly bounded from below (see Lemma \ref{lem:upper-smooth-lb}
in Appendix \ref{sec:general-lemmas}), and hence $V_{\star}$ is
well-defined without explicitly assuming its existence. However, for
simplicity, we still state lower boundedness explicitly as an assumption,
but do not regard it as an additional requirement when comparing with
the existing literature.
\end{rem}

\paragraph{Discussion of Assumption \ref{assu:FP-SVGD}.}

Compared with existing finite-particle analyses, we drop several restrictive
conditions imposed in prior work. In particular, we do not require
the decay condition on the kernel derivatives \citep[Assumption 3]{NEURIPS2023_54e5d7af}
or Talagrand’s $T_{1}$ inequality \citep[Assumption 4]{NEURIPS2023_54e5d7af},
nor the additional growth condition imposed by \citet[Assumption 2.(b)]{ICLR2025_a9f61e75},
which, as discussed in Subsection \ref{subsec:Related-Work}, excludes
even Gaussian distributions as possible targets. As a consequence,
our theory applies to a broader range of settings.

First, Assumption \ref{enu:FP-SVGD-smooth+lb} is a standard smoothness
condition and is also adopted in \citet[Assumption 1]{NEURIPS2023_54e5d7af}\footnote{We clarify that $V$ is only required to be differentiable in \citet{NEURIPS2023_54e5d7af}.}
and \citet[Assumption 2.(c)]{ICLR2025_a9f61e75}. We note, however,
that it is stronger than the $\beta$-upper smoothness condition in
Assumption \ref{enu:MF-SVGD-upper-smooth}. Extending the finite-particle
analysis to the weaker upper-smoothness setting remains open and appears
technically challenging. The main barrier lies in Lemma \ref{lem:FP-SVGD-g-lift-prop}
in Appendix \ref{sec:FP-SVGD-proofs}, whose proof relies on the Lipschitz
continuity of $\nabla V$, which is not guaranteed by $\beta$-upper
smoothness alone. We leave this question for future work.

Next, Assumption \ref{enu:FP-SVGD-initial} is inspired by \citet[Theorem 3 and Assumption 2.(e)]{ICLR2025_a9f61e75}.
In fact, condition (b) in Assumption \ref{enu:FP-SVGD-initial} is
stronger than what is required by our analysis, and it suffices to
assume only $\KL(\Law(\stack{\bx}(1))\Vert\Q^{\otimes\num})<+\infty$.
The current condition is imposed only to align with \citet{ICLR2025_a9f61e75}
for a fair comparison.

Moreover, Assumption \ref{enu:FP-SVGD-kernel} consists of standard
regularity conditions on the kernel $K$ and is similar to the corresponding
conditions used in \citet[Assumption 2]{NEURIPS2023_54e5d7af}\footnote{In fact, their assumption is stronger due to an additional condition
on the fourth-order derivatives of $K$.} and \citet[Assumption 2.(a)]{ICLR2025_a9f61e75}.

Finally, Assumption \ref{enu:FP-SVGD-optional} was considered in
\citet[Assumption 2.(d)]{ICLR2025_a9f61e75} and holds in many settings
(including the commonly used RBF kernel), as noted by \citet[Remark 1]{ICLR2025_a9f61e75}.
However, we observe that this assumption is actually optional: removing
it yields a slower convergence rate but allows our analysis to cover
a broader range of situations. For details, we refer readers to Theorems
\ref{thm:FP-SVGD-better-rate} and \ref{thm:FP-SVGD-worse-rate} below.

\paragraph{Convergence rates.}

Before stating our new results, we recall that $\hat{\P}_{t}=\frac{1}{\num}\sum_{i=1}^{\num}\delta_{\bx_{i}(t)}$
denotes the empirical distribution of the particles at time $t\in\left[T\right]$.
Moreover, in later comparisons with the existing literature, we report
convergence rates in terms of $\KSD^{2}$. Accordingly, the bounds
of \citet{NEURIPS2023_54e5d7af} and \citet{ICLR2025_a9f61e75} correspond
to $\O(1/\log\log\num)$ and $\O(1/\num)$, respectively.
\begin{rem}
In our subsequent comparison with \citet{NEURIPS2023_54e5d7af} and
\citet{ICLR2025_a9f61e75}, we omit the dependence on the dimension
$d$, even though ours is more favorable. More precisely, our Theorem
\ref{thm:FP-SVGD-better-rate} has a dependence of $\O(d)$, while
\citet[Corollary 2]{NEURIPS2023_54e5d7af} and \citet[Theorem 3]{ICLR2025_a9f61e75}
have dependences of $\O(d^{2})$ and $\O(d^{\max\left\{ \frac{3-\alpha}{2(1-\alpha)},2\right\} })$
for $\alpha\in\left[0,1/2\right)$, respectively. To clarify, we do
not intend to claim that our result is superior in terms of its dependence
on $d$, since the regularity conditions on $K$ differ slightly across
the three works (although they are essentially equivalent up to polynomial
factors in $d$), making a direct comparison potentially unfair.
\end{rem}
\begin{thm}[Simplified version of Theorem \ref{thm:FP-SVGD-better-rate-full}]
\label{thm:FP-SVGD-better-rate}Under Assumption \ref{assu:FP-SVGD}
(with Assumption \ref{enu:FP-SVGD-optional}), let the stepsize $\left\{ \eta_{t}\right\} _{t=1}^{T}$
be
\begin{align*}
\eta_{t}=\min & \left\{ \frac{1}{4\sqrt{5K_{0}^{4}\beta^{2}+5K_{1}^{4}+5K_{2}^{2}+20K_{0}^{2}K_{1}^{2}\beta\left(V^{\star}-V_{\star}\right)\num}},\frac{1}{2\sqrt[3]{20K_{0}^{2}K_{1}^{4}\beta\num T}},\right.\\
 & \left.\sqrt{\frac{C_{\KL}d\num}{\left(dK_{0}^{4}\beta^{2}+K_{2}^{2}+2K_{0}^{2}K_{1}^{2}\beta(V^{\star}-V_{\star})\right)T}},\sqrt[3]{\frac{C_{\KL}d\num}{K_{0}^{2}K_{1}^{4}\beta T^{2}}}\right\} ,\forall t\in\left[T\right],
\end{align*}
then Finite-Particle SVGD (Algorithm \ref{alg:FP-SVGD}) guarantees
that
\begin{eqnarray*}
\E_{\stack{\bx}(1)}\left[\KSD_{\H}^{2}\left(\frac{\sum_{t=1}^{T}\hat{\P}_{t}}{T}\Big\Vert\Q\right)\right]\lesssim\frac{C_{\FP,1}}{N^{2}}+\frac{C_{\FP,2}}{\num^{\frac{3}{2}}}+\frac{C_{\FP,3}}{\num} & \text{when} & T=\num^{2},
\end{eqnarray*}
where 
\begin{align*}
 & C_{\FP,1}\defeq C_{\KL}d(K_{0}^{2}\beta+K_{1}^{2}+K_{2}),\ C_{\FP,3}\defeq C_{\KL}d\sqrt[3]{K_{0}^{2}K_{1}^{4}\beta}+\sqrt[3]{C_{\KL}^{2}d^{2}K_{0}^{2}K_{1}^{4}\beta}+C_{\star}d,\\
 & C_{\FP,2}\defeq C_{\KL}dK_{0}K_{1}\sqrt{\beta(V^{\star}-V_{\star})}+\sqrt{C_{\KL}d\left(dK_{0}^{4}\beta^{2}+K_{2}^{2}+K_{0}^{2}K_{1}^{2}\beta(V^{\star}-V_{\star})\right)}.
\end{align*}
\end{thm}
To better understand Theorem \ref{thm:FP-SVGD-better-rate}, let us
compare it with \citet[Theorem 3]{ICLR2025_a9f61e75}. Our bound yields
the same $\O(1/\num)$ dependence on $\num$ in terms of squared $\KSD$,
both substantially better than the $\O(1/\log\log\num)$ bound of
\citet[Corollary 2]{NEURIPS2023_54e5d7af}. However, \citet{ICLR2025_a9f61e75}
require the additional growth condition, i.e., $\left\Vert \nabla V\right\Vert \leq A(V-\inf V)^{\alpha}$
for some $A>0$ and $\alpha\in\left[0,1/2\right)$, and their $\O(1/\num)$
rate is attained after $T=\num^{\frac{2-\alpha}{1-2\alpha}}$ iterations.
In contrast, Theorem \ref{thm:FP-SVGD-better-rate} does not require
this growth condition, and the same rate is attainable with only $T=\num^{2}$
iterations. Thus, our result matches the best-known rate while achieving
a sharper iteration complexity under less restrictive assumptions.
Moreover, removing the growth condition allows our result to cover
a broader class of targets, including Gaussian distributions, which
are excluded by the growth condition of \citet{ICLR2025_a9f61e75}.

We note that $T=\num^{2}$ is chosen to balance different terms. In
fact, our analysis applies to arbitrary $T\in\N$. See Theorem \ref{thm:FP-SVGD-better-rate-full}
for details.
\begin{thm}[Simplified version of Theorem \ref{thm:FP-SVGD-worse-rate-full}]
\label{thm:FP-SVGD-worse-rate}Under Assumption \ref{assu:FP-SVGD}
(without Assumption \ref{enu:FP-SVGD-optional}), let the stepsize
$\left\{ \eta_{t}\right\} _{t=1}^{T}$ be
\begin{align*}
\eta_{t}=\min & \left\{ \frac{1}{4\sqrt{5K_{0}^{4}\beta^{2}+5K_{1}^{4}+5K_{2}^{2}+20\num K_{0}^{2}K_{1}^{2}\beta\left(V^{\star}-V_{\star}\right)}},\frac{1}{2\sqrt[3]{20\num K_{0}^{2}K_{1}^{4}\beta T}},\right.\\
 & \left.\sqrt{\frac{C_{\KL}d\num}{\left(dK_{0}^{4}\beta^{2}+K_{2}^{2}+2K_{0}^{2}K_{1}^{2}\beta(V^{\star}-V_{\star})\right)T}},\sqrt[3]{\frac{C_{\KL}d\num}{K_{0}^{2}K_{1}^{4}\beta T^{2}}},\sqrt[3]{\frac{C_{\KL}^{2}d^{2}\num^{2}}{K_{0}^{2}K_{1}^{4}\beta T^{3}}}\right\} ,\forall t\in\left[T\right],
\end{align*}
then Finite-Particle SVGD (Algorithm \ref{alg:FP-SVGD}) guarantees
that
\begin{eqnarray*}
\E_{\stack{\bx}(1)}\left[\KSD_{\H}^{2}\left(\frac{\sum_{t=1}^{T}\hat{\P}_{t}}{T}\Big\Vert\Q\right)\right]\lesssim\frac{C_{\FP,1}}{N^{\frac{3}{2}}}+\frac{C_{\FP,4}}{\num^{\frac{5}{4}}}+\frac{C_{\FP,5}}{\num}+\frac{C_{\FP,6}}{\num^{\frac{5}{6}}}+\frac{C_{\FP,7}}{\num^{\frac{2}{3}}} & \text{when} & T=\num^{\frac{3}{2}},
\end{eqnarray*}
where
\begin{align*}
 & C_{\FP,4}\defeq\sqrt{C_{\KL}d\left(dK_{0}^{4}\beta^{2}+K_{2}^{2}+K_{0}^{2}K_{1}^{2}\beta(V^{\star}-V_{\star})\right)},\\
 & C_{\FP,5}\defeq K_{0}K_{1}(1+C_{\KL}d)\sqrt{\beta(V^{\star}-V_{\star})}+dK_{0}^{2}\beta+\sqrt{d}K_{2},\\
 & C_{\FP,6}\defeq\sqrt[3]{C_{\KL}^{2}d^{2}K_{0}^{2}K_{1}^{4}\beta},\ C_{\FP,7}\defeq\sqrt[3]{C_{\KL}dK_{0}^{2}K_{1}^{4}\beta}+C_{\KL}d\sqrt[3]{K_{0}^{2}K_{1}^{4}\beta}.
\end{align*}
\end{thm}
In Theorem \ref{thm:FP-SVGD-worse-rate}, we further remove Assumption
\ref{enu:FP-SVGD-optional}, which may fail for certain kernel choices.
As a result, the rate slows to $\O(1/\num^{\frac{2}{3}})$, but can
be achieved with $T=\num^{\frac{3}{2}}$ iterations. As far as we
are aware, this is the first finite-particle convergence result for
SVGD under such a minimal set of assumptions, considerably weaker
than those in \citet{NEURIPS2023_54e5d7af} and \citet{ICLR2025_a9f61e75}.
However, whether, and if so, how this rate can be improved to match
that of Theorem \ref{thm:FP-SVGD-better-rate} remains unclear, and
we leave this question for future work.

Similar to Theorem \ref{thm:FP-SVGD-better-rate}, the number of iterations
$T=\num^{\frac{3}{2}}$ is made to balance different terms and the
full version, Theorem \ref{thm:FP-SVGD-worse-rate-full}, applies
to all $T\in\N$.

\paragraph{Proofs.}

Due to space limitations, we place the complete proofs in Appendix
\ref{sec:FP-SVGD-proofs}. Subsection \ref{subsec:FP-SVGD-analysis}
further summarizes the overall proof strategy and highlights the key
new ingredients in our analysis.

Here, we provide a high-level overview of our proof strategy and highlight
the main novel technical ideas. Our analysis is inspired by \citet{ICLR2025_a9f61e75},
but introduces several technical improvements and new ideas. In particular,
our analysis consists of three key ingredients. First, we show new
inequalities for the Finite-Particle SVGD update, including a novel
result that allows us to remove Assumption \ref{enu:FP-SVGD-optional}
and a sharper bound on the Frobenius norm of the Jacobian of the update
direction. Second, we establish an improved bound on the average target
potential along the particle trajectory, i.e., $\frac{1}{\num}\sum_{i=1}^{\num}V(\bx_{i}(t))$,
without requiring the additional growth condition imposed in \citet{ICLR2025_a9f61e75}.
Moreover, this bound only requires a constant threshold on the stepsize,
rather than a threshold depending on the number of iterations $T$
required by \citet{ICLR2025_a9f61e75}. Third, combining these inequalities,
we establish a one-step $\KL$ descent inequality by exploiting a
lower-Lipschitz property on a set of full measure, rather than relying
solely on pointwise control of the Jacobian as in prior work. Further
details are provided in the appendix.

%% file: conclusion.tex
\section{Conclusion}

In this work, we develop an improved convergence analysis of SVGD
in both the mean-field and finite-particle regimes under weaker assumptions
than those commonly imposed in the literature. Using squared $\KSD$
as the convergence metric, for Mean-Field SVGD, we retain the best-known
$\O(1/T)$ rate while allowing $\beta$-upper smooth targets, including
Gaussian mixtures. For Finite-Particle SVGD, we obtain an $\O(1/\num)$
rate with only $T=\num^{2}$ iterations, yielding a sharper iteration
complexity than the best-known one under weaker conditions, and an
$\O(1/\num^{\frac{2}{3}})$ rate with only $T=\num^{\frac{3}{2}}$
iterations under the weakest assumptions currently available.

Several questions remain open, and we highlight a few of them here.
For the mean-field analysis, one can similarly extend the notion of
$\beta$-upper smoothness to $(\beta_{0},\beta_{1})$-upper smoothness,
and it would be interesting to study convergence under this even weaker
condition, which could cover a broader range of settings. Another
interesting but challenging question is whether Theorem \ref{thm:MF-NSVGD-rate}
is tight. Moreover, extending the finite-particle analysis from $\beta$-smooth
potentials to the weaker $\beta$-upper smooth setting remains technically
challenging. It is also unclear whether the $\O(1/\num^{\frac{2}{3}})$
rate obtained without Assumption \ref{enu:FP-SVGD-optional} can be
improved to match the $\O(1/\num)$ rate. More broadly, it would be
interesting to determine the weakest conditions under which sharp
finite-particle convergence guarantees can be established and whether
the proof techniques developed here can be extended to other practical
variants of SVGD.

%% file: appendix.tex
\section{Comparison with Prior Work\label{sec:Comparison}}

In this section, we provide a detailed comparison of our convergence
results with those established in prior work. These comparisons aim
to provide a clearer overview of the improvements achieved by our
analysis and highlight the differences between our results and those
in the existing literature.

Specifically, Table \ref{tab:MF-SVGD-comparison} summarizes the existing
convergence guarantees for Mean-Field SVGD (Algorithm \ref{alg:MF-SVGD}),
comparing their convergence rates, assumptions, and applicability
to Gaussian mixture distributions.

\noindent\begin{minipage}[c]{1\columnwidth}%
\vspace{-0.25in}
\begin{table}[H]
\centering
\caption{\label{tab:MF-SVGD-comparison}Comparison of convergence guarantees
for Mean-Field SVGD in terms of squared $\protect\KSD$}
\vspace{0.1in}

\centering{}%
\begin{tabular}{|>{\centering}m{0.225\textwidth}|>{\centering}m{0.1\textwidth}|>{\centering}m{0.375\textwidth}|>{\centering}m{0.125\textwidth}|}
\hline 
References & Rate & Assumption & Gaussian Mixtures?\tabularnewline
\hline 
\citet{NEURIPS2020_3202111c,pmlr-v162-salim22a,pmlr-v206-sun23d} & $\O(1/T)$ & Conditions stronger than or additional to those in Assumption \ref{assu:MF-SVGD}\footnote{See Subsections \ref{subsec:Related-Work} and \ref{subsec:MF-SVGD}
for a detailed discussion.} & \ding{55}\tabularnewline
\hline 
\textbf{Ours} (Theorem \ref{thm:MF-SVGD-rate}) & $\O(1/T)$ & Assumption \ref{assu:MF-SVGD} & \ding{51}\tabularnewline
\hline 
\textbf{Ours} (Theorem \ref{thm:MF-NSVGD-rate}) & $\O(1/T)$\footnote{This bound has an improved higher-order term.} & Assumption \ref{assu:MF-SVGD} & \ding{51}\tabularnewline
\hline 
\end{tabular}
\end{table}
\end{minipage}

Similarly, Table \ref{tab:FP-SVGD-comparison} presents a comparison
of convergence guarantees for Finite-Particle SVGD (Algorithm \ref{alg:FP-SVGD}),
focusing on convergence rates, iteration complexity, assumptions,
and applicability to Gaussian distributions.

\noindent\begin{minipage}[c]{1\columnwidth}%
\vspace{-0.25in}

\begin{table}[H]
\centering
\caption{\label{tab:FP-SVGD-comparison}Comparison of convergence guarantees
for Finite-Particle SVGD in terms of squared $\protect\KSD$}
\vspace{0.1in}

\centering{}%
\begin{tabular}{|>{\centering}m{0.225\textwidth}|>{\centering}m{0.125\textwidth}|>{\centering}m{0.125\textwidth}|>{\centering}m{0.375\textwidth}|>{\centering}m{0.125\textwidth}|}
\hline 
References & Rate\footnote{$N$ denotes the number of particles.}\saveFN\sfna\  & Iterations\useFN\sfna\ & Assumption & Gaussian?\tabularnewline
\hline 
\citet{NEURIPS2023_54e5d7af} & $\O(\nicefrac{1}{\log\log N})$ & $\O(\log\log\num)$ & Conditions similar to Assumption \ref{assu:FP-SVGD}, plus additional
kernel regularity and Talagrand's $T_{1}$ inequality\footnote{Without requiring Assumption \ref{enu:FP-SVGD-optional}. See also
Subsections \ref{subsec:Related-Work} and \ref{subsec:FP-SVGD} for
a detailed discussion.}  & \ding{51}\tabularnewline
\hline 
\multicolumn{1}{|c|}{\citet{ICLR2025_a9f61e75}} & \multicolumn{1}{c|}{$\O(1/N)$} & \multicolumn{1}{c|}{$\O(\num^{\frac{2-\alpha}{1-2\alpha}})$\footnote{$\alpha\in\left[0,1/2\right)$ is the exponent in the growth condition
$\left\Vert \nabla V\right\Vert \leq A\left(V-\inf V\right)^{\alpha}$
for some constant $A>0$, as assumed in \citet{ICLR2025_a9f61e75}.
See also Subsections \ref{subsec:Related-Work} and \ref{subsec:FP-SVGD}
for a detailed discussion.}\saveFN\sfnb\ } & Conditions similar to Assumption \ref{assu:FP-SVGD}, plus an additional
growth condition\useFN\sfnb\ & \multicolumn{1}{c|}{\ding{55}}\tabularnewline
\hline 
\textbf{Ours} (Theorem \ref{thm:FP-SVGD-better-rate}) & $\O(1/N)$ & $\O(\num^{2})$ & Assumption \ref{assu:FP-SVGD} & \ding{51}\tabularnewline
\hline 
\textbf{Ours} (Theorem \ref{thm:FP-SVGD-worse-rate}) & $\O(1/N^{\frac{2}{3}})$ & $\O(\num^{\frac{3}{2}})$ & Assumption \ref{assu:FP-SVGD}\footnote{Without requiring Assumption \ref{enu:FP-SVGD-optional}.}  & \ding{51}\tabularnewline
\hline 
\end{tabular}
\end{table}
\end{minipage}

\section{Gaussian Mixtures Are Upper Smooth but Need Not Be Smooth\label{sec:Gaussian-mixture}}
\begin{example}
\label{exa:Gaussian-mixture}Let $\Q\defeq\sum_{i=1}^{n}w_{i}\mathcal{N}(\boldsymbol{\mu}_{i},\boldsymbol{\Sigma}_{i})$
be a Gaussian mixture distribution with $2\leq n\in\N$ components,
where $w_{i}>0$, $\boldsymbol{\mu}_{i}\in\R^{d}$, and $\boldsymbol{\Sigma}_{i}\in\R^{d\times d}$
is symmetric positive definite for every $i\in\left[n\right]$, with
$\sum_{i=1}^{n}w_{i}=1$. Moreover, we denote by $V\defeq-\log q$,
where $q$ is the density of $\Q$.
\begin{itemize}
\item $V$ is $\left[\max_{i\in\left[n\right]}\lambda_{\max}(\boldsymbol{\Sigma}_{i}^{-1})\right]$-upper
smooth, where $\lambda_{\max}(\boldsymbol{A})$ denotes the largest
eigenvalue of $\boldsymbol{A}$.
\item $V$ is not $(\beta_{0},\beta_{1})$-smooth for any $\beta_{0},\beta_{1}\geq0$
if the following conditions hold:
\begin{enumerate}
\item There exists $i_{\star}\neq j_{\star}$ in $\left[n\right]$ such
that $\boldsymbol{\mu}_{i_{\star}}=\boldsymbol{\mu}_{j_{\star}}=\boldsymbol{\mu}_{\star}$.
\item There exists $\by_{\star}\in\R^{d}$ such that $\boldsymbol{\Sigma}_{i_{\star}}^{-1}\by_{\star}\neq\boldsymbol{\Sigma}_{j_{\star}}^{-1}\by_{\star}$
and $\left\{ i_{\star},j_{\star}\right\} =\arg\min_{k\in\left[n\right]}\by_{\star}^{\top}\boldsymbol{\Sigma}_{k}^{-1}\by_{\star}$.
\end{enumerate}
\end{itemize}
\end{example}
\begin{rem}
Recall that, for twice differentiable $V$, $(\beta_{0},\beta_{1})$-smoothness
is equivalent to $\left\Vert \nabla^{2}V\right\Vert _{\op}\leq\beta_{0}+\beta_{1}\left\Vert \nabla V\right\Vert $.
Note that every twice differentiable $\beta$-smooth function is $(\beta_{0}=\beta,\beta_{1}=0)$-smooth.
Hence, under the specified conditions, $V$ is also not $\beta$-smooth
for any $\beta>0$.
\end{rem}
\begin{proof}
Let $q_{i}$ be the density of $\mathcal{N}(\boldsymbol{\mu}_{i},\boldsymbol{\Sigma}_{i})$,
i.e.,
\begin{equation}
q_{i}(\bx)\defeq\frac{\exp\left(-\frac{1}{2}(\bx-\boldsymbol{\mu}_{i})^{\top}\boldsymbol{\Sigma}_{i}^{-1}(\bx-\boldsymbol{\mu}_{i})\right)}{\sqrt{(2\pi)^{d}\det(\boldsymbol{\Sigma}_{i})}},\forall i\in\left[n\right].\label{eq:Gaussian-mixture-1}
\end{equation}
A direct calculation yields, for all $i\in\left[n\right]$,
\begin{eqnarray}
\nabla q_{i}(\bx)=-q_{i}(\bx)\bff_{i}(\bx) & \text{and} & \nabla^{2}q_{i}(\bx)=q_{i}(\bx)\left(\bff_{i}(\bx)\bff_{i}^{\top}(\bx)-\boldsymbol{\Sigma}_{i}^{-1}\right),\label{eq:Gaussian-mixture-2}
\end{eqnarray}
where 
\begin{equation}
\bff_{i}(\bx)\defeq\boldsymbol{\Sigma}_{i}^{-1}(\bx-\boldsymbol{\mu}_{i}).\label{eq:Gaussian-mixture-f}
\end{equation}

Now, we can find that $q(\bx)=\sum_{i=1}^{n}w_{i}q_{i}(\bx)$, which
further implies that
\[
V(\bx)=-\log q(\bx)=-\log\left(\sum_{i=1}^{n}w_{i}q_{i}(\bx)\right).
\]
Therefore, we have
\begin{equation}
\nabla V(\bx)=-\frac{\sum_{i=1}^{n}w_{i}\nabla q_{i}(\bx)}{q(\bx)}.\label{eq:Gaussian-mixture-3}
\end{equation}
Differentiating once more gives
\begin{equation}
\nabla^{2}V(\bx)=\frac{\left(\sum_{i=1}^{n}w_{i}\nabla q_{i}(\bx)\right)\left(\sum_{i=1}^{n}w_{i}\nabla q_{i}(\bx)\right)^{\top}}{q^{2}(\bx)}-\frac{\sum_{i=1}^{n}w_{i}\nabla^{2}q_{i}(\bx)}{q(\bx)}.\label{eq:Gaussian-mixture-4}
\end{equation}
Plug (\ref{eq:Gaussian-mixture-2}) into (\ref{eq:Gaussian-mixture-4})
to have
\begin{align}
\nabla^{2}V(\bx)= & \left(\frac{\sum_{i=1}^{n}w_{i}q_{i}(\bx)\bff_{i}(\bx)}{q(\bx)}\right)\left(\frac{\sum_{i=1}^{n}w_{i}q_{i}(\bx)\bff_{i}(\bx)}{q(\bx)}\right)^{\top}\nonumber \\
 & -\frac{\sum_{i=1}^{n}w_{i}q_{i}(\bx)\left(\bff_{i}(\bx)\bff_{i}^{\top}(\bx)\right)}{q(\bx)}+\frac{\sum_{i=1}^{n}w_{i}q_{i}(\bx)\boldsymbol{\Sigma}_{i}^{-1}}{q(\bx)}.\label{eq:Gaussian-mixture-5}
\end{align}
\begin{itemize}
\item We first prove that $V$ is $\left[\max_{i\in\left[n\right]}\lambda_{\max}(\boldsymbol{\Sigma}_{i}^{-1})\right]$-upper
smooth. Note that
\[
\left(\frac{\sum_{i=1}^{n}w_{i}q_{i}(\bx)\bff_{i}(\bx)}{q(\bx)}\right)\left(\frac{\sum_{i=1}^{n}w_{i}q_{i}(\bx)\bff_{i}(\bx)}{q(\bx)}\right)^{\top}\preceq\frac{\sum_{i=1}^{n}w_{i}q_{i}(\bx)\left(\bff_{i}(\bx)\bff_{i}^{\top}(\bx)\right)}{q(\bx)},\forall\bx\in\R^{d},
\]
which implies that, by (\ref{eq:Gaussian-mixture-5}),
\[
\nabla^{2}V(\bx)\preceq\frac{\sum_{i=1}^{n}w_{i}q_{i}(\bx)\boldsymbol{\Sigma}_{i}^{-1}}{q(\bx)}\preceq\frac{\sum_{i=1}^{n}w_{i}q_{i}(\bx)\lambda_{\max}(\boldsymbol{\Sigma}_{i}^{-1})\bI}{q(\bx)}\preceq\left[\max_{i\in\left[n\right]}\lambda_{\max}(\boldsymbol{\Sigma}_{i}^{-1})\right]\bI,\forall\bx\in\R^{d}.
\]
Therefore,
\begin{align*}
V(\bx)-V(\by)-\left\langle \nabla V(\by),\bx-\by\right\rangle  & =\int_{0}^{1}\int_{0}^{t}\left(\bx-\by\right)^{\top}\nabla^{2}V(\by+s(\bx-\by))\left(\bx-\by\right)\d s\d t\\
 & \leq\left[\max_{i\in\left[n\right]}\lambda_{\max}(\boldsymbol{\Sigma}_{i}^{-1})\right]\left\Vert \bx-\by\right\Vert ^{2}\int_{0}^{1}\int_{0}^{t}\d s\d t\\
 & =\frac{\max_{i\in\left[n\right]}\lambda_{\max}(\boldsymbol{\Sigma}_{i}^{-1})}{2}\left\Vert \bx-\by\right\Vert ^{2}.
\end{align*}
\item We next prove that $V$ is not $(\beta_{0},\beta_{1})$-smooth for
any $\beta_{0},\beta_{1}\geq0$ under the two stated conditions. By
(\ref{eq:Gaussian-mixture-5}), we know
\begin{align}
\Tr(\nabla^{2}V(\bx)) & =\left\Vert \frac{\sum_{i=1}^{n}w_{i}q_{i}(\bx)\bff_{i}(\bx)}{q(\bx)}\right\Vert ^{2}-\frac{\sum_{i=1}^{n}w_{i}q_{i}(\bx)\left\Vert \bff_{i}(\bx)\right\Vert ^{2}}{q(\bx)}+\frac{\sum_{i=1}^{n}w_{i}q_{i}(\bx)\Tr\left(\boldsymbol{\Sigma}_{i}^{-1}\right)}{q(\bx)}\nonumber \\
 & =-\frac{1}{2}\sum_{i=1}^{n}\sum_{j=1}^{n}\frac{w_{i}w_{j}q_{i}(\bx)q_{j}(\bx)}{q^{2}(\bx)}\left\Vert \bff_{i}(\bx)-\bff_{j}(\bx)\right\Vert ^{2}+\frac{\sum_{i=1}^{n}w_{i}q_{i}(\bx)\Tr\left(\boldsymbol{\Sigma}_{i}^{-1}\right)}{q(\bx)}\nonumber \\
 & \leq-\frac{1}{2}\sum_{i=1}^{n}\sum_{j=1}^{n}\frac{w_{i}w_{j}q_{i}(\bx)q_{j}(\bx)}{q^{2}(\bx)}\left\Vert \bff_{i}(\bx)-\bff_{j}(\bx)\right\Vert ^{2}+\max_{i\in\left[n\right]}\Tr\left(\boldsymbol{\Sigma}_{i}^{-1}\right)\nonumber \\
 & \leq-\frac{w_{i_{\star}}w_{j_{\star}}q_{i_{\star}}(\bx)q_{j_{\star}}(\bx)}{q^{2}(\bx)}\left\Vert \bff_{i_{\star}}(\bx)-\bff_{j_{\star}}(\bx)\right\Vert ^{2}+\max_{i\in\left[n\right]}\Tr\left(\boldsymbol{\Sigma}_{i}^{-1}\right).\label{eq:Gaussian-mixture-6}
\end{align}
Now, we take 
\begin{eqnarray}
\bx_{\star}(t)=t\by_{\star}+\boldsymbol{\mu}_{\star} & \text{where} & t\in\R,\label{eq:Gaussian-mixture-x_star}
\end{eqnarray}
 to have (since $\boldsymbol{\mu}_{i_{\star}}=\boldsymbol{\mu}_{j_{\star}}=\boldsymbol{\mu}_{\star}$
and $\by_{\star}^{\top}\boldsymbol{\Sigma}_{i_{\star}}^{-1}\by_{\star}=\by_{\star}^{\top}\boldsymbol{\Sigma}_{j_{\star}}^{-1}\by_{\star}$)
\begin{equation}
\left\Vert \bff_{i_{\star}}(\bx_{\star}(t))-\bff_{j_{\star}}(\bx_{\star}(t))\right\Vert ^{2}\overset{(\ref{eq:Gaussian-mixture-f})}{=}\left\Vert \left(\boldsymbol{\Sigma}_{i_{\star}}^{-1}-\boldsymbol{\Sigma}_{j_{\star}}^{-1}\right)\by_{\star}\right\Vert ^{2}t^{2}\label{eq:Gaussian-mixture-7}
\end{equation}
and
\begin{eqnarray}
\frac{q_{i_{\star}}(\bx_{\star}(t))}{q(\bx_{\star}(t))}\overset{(\ref{eq:Gaussian-mixture-1})}{=}\frac{\frac{1}{\sqrt{\det(\boldsymbol{\Sigma}_{i_{\star}})}}}{\sum_{k=1}^{n}\frac{w_{k}\exp(h_{k}(t))}{\sqrt{\det(\boldsymbol{\Sigma}_{k})}}}, &  & \frac{q_{j_{\star}}(\bx_{\star}(t))}{q(\bx_{\star}(t))}\overset{(\ref{eq:Gaussian-mixture-1})}{=}\frac{\frac{1}{\sqrt{\det(\boldsymbol{\Sigma}_{j_{\star}})}}}{\sum_{k=1}^{n}\frac{w_{k}\exp(h_{k}(t))}{\sqrt{\det(\boldsymbol{\Sigma}_{k})}}},\label{eq:Gaussian-mixture-8}
\end{eqnarray}
where, for $Q_{\star}=\by_{\star}^{\top}\boldsymbol{\Sigma}_{i_{\star}}^{-1}\by_{\star}=\by_{\star}^{\top}\boldsymbol{\Sigma}_{j_{\star}}^{-1}\by_{\star}$
and $k\in\left[n\right]$,
\begin{align}
 & h_{k}(t)\defeq-\frac{(t\by_{\star}+\boldsymbol{\mu}_{\star}-\boldsymbol{\mu}_{k})^{\top}\boldsymbol{\Sigma}_{k}^{-1}(t\by_{\star}+\boldsymbol{\mu}_{\star}-\boldsymbol{\mu}_{k})-Q_{\star}t^{2}}{2}\nonumber \\
= & -\frac{(\by_{\star}\boldsymbol{\Sigma}_{k}^{-1}\by_{\star}-Q_{\star})t^{2}+2(\boldsymbol{\mu}_{\star}-\boldsymbol{\mu}_{k})^{\top}\boldsymbol{\Sigma}_{k}^{-1}\by_{\star}t+(\boldsymbol{\mu}_{\star}-\boldsymbol{\mu}_{k})^{\top}\boldsymbol{\Sigma}_{k}^{-1}(\boldsymbol{\mu}_{\star}-\boldsymbol{\mu}_{k})}{2}.\label{eq:Gaussian-mixture-9}
\end{align}
The condition $\boldsymbol{\Sigma}_{i_{\star}}^{-1}\by_{\star}\neq\boldsymbol{\Sigma}_{j_{\star}}^{-1}\by_{\star}$
implies that
\[
\lim_{t\to\infty}\left\Vert \bff_{i_{\star}}(\bx_{\star}(t))-\bff_{j_{\star}}(\bx_{\star}(t))\right\Vert ^{2}\overset{(\ref{eq:Gaussian-mixture-7})}{=}\lim_{t\to\infty}\left\Vert \left(\boldsymbol{\Sigma}_{i_{\star}}^{-1}-\boldsymbol{\Sigma}_{j_{\star}}^{-1}\right)\by_{\star}\right\Vert ^{2}t^{2}=+\infty,
\]
and the conditions $\by_{\star}^{\top}\boldsymbol{\Sigma}_{k}^{-1}\by_{\star}>Q_{\star},\forall k\notin\left\{ i_{\star},j_{\star}\right\} $
and $\boldsymbol{\mu}_{i_{\star}}=\boldsymbol{\mu}_{j_{\star}}=\boldsymbol{\mu}_{\star}$
imply that
\[
\lim_{t\to\infty}h_{k}(t)\overset{(\ref{eq:Gaussian-mixture-9})}{=}\begin{cases}
0 & k\in\left\{ i_{\star},j_{\star}\right\} \\
-\infty & k\notin\left\{ i_{\star},j_{\star}\right\} 
\end{cases}\Rightarrow\begin{array}{c}
\lim_{t\to\infty}\frac{q_{i_{\star}}(\bx_{\star}(t))}{q(\bx_{\star}(t))}\overset{(\ref{eq:Gaussian-mixture-8})}{=}\frac{1}{w_{i_{\star}}+w_{j_{\star}}\sqrt{\frac{\det(\boldsymbol{\Sigma}_{i_{\star}})}{\det(\boldsymbol{\Sigma}_{j_{\star}})}}}\\
\lim_{t\to\infty}\frac{q_{j_{\star}}(\bx_{\star}(t))}{q(\bx_{\star}(t))}\overset{(\ref{eq:Gaussian-mixture-8})}{=}\frac{1}{w_{j_{\star}}+w_{i_{\star}}\sqrt{\frac{\det(\boldsymbol{\Sigma}_{j_{\star}})}{\det(\boldsymbol{\Sigma}_{i_{\star}})}}}
\end{array}.
\]
Therefore, there exists a constant $C>0$ such that, for all sufficiently
large $t$,
\begin{align*}
 & \frac{w_{i_{\star}}w_{j_{\star}}q_{i_{\star}}(\bx_{\star}(t))q_{j_{\star}}(\bx_{\star}(t))}{q^{2}(\bx_{\star}(t))}\left\Vert \bff_{i_{\star}}(\bx_{\star}(t))-\bff_{j_{\star}}(\bx_{\star}(t))\right\Vert ^{2}\geq Ct^{2}\\
\Rightarrow & \Tr(-\nabla^{2}V(\bx_{\star}(t)))\overset{(\ref{eq:Gaussian-mixture-6})}{\geq}Ct^{2}-\max_{i\in\left[n\right]}\Tr\left(\boldsymbol{\Sigma}_{i}^{-1}\right).
\end{align*}
We can also observe that 
\begin{align*}
\left\Vert \nabla V(\bx_{\star}(t))\right\Vert  & \overset{(\ref{eq:Gaussian-mixture-2}),(\ref{eq:Gaussian-mixture-3})}{=}\left\Vert \frac{\sum_{i=1}^{n}w_{i}q_{i}(\bx_{\star}(t))\bff_{i}(\bx_{\star}(t))}{q(\bx_{\star}(t))}\right\Vert \leq\max_{i\in\left[n\right]}\left\Vert \bff_{i}(\bx_{\star}(t))\right\Vert \\
 & \overset{(\ref{eq:Gaussian-mixture-f}),(\ref{eq:Gaussian-mixture-x_star})}{=}\max_{i\in\left[n\right]}\left\Vert \boldsymbol{\Sigma}_{i}^{-1}(t\by_{\star}+\boldsymbol{\mu}_{\star}-\boldsymbol{\mu}_{i})\right\Vert \\
 & \leq\max_{i\in\left[n\right]}\left\Vert \boldsymbol{\Sigma}_{i}^{-1}\by_{\star}\right\Vert \left|t\right|+\max_{i\in\left[n\right]}\left\Vert \boldsymbol{\Sigma}_{i}^{-1}(\boldsymbol{\mu}_{\star}-\boldsymbol{\mu}_{i})\right\Vert .
\end{align*}
However, if $V$ is $(\beta_{0},\beta_{1})$-smooth for some $\beta_{0},\beta_{1}\geq0$,
then $\nabla^{2}V(\bx_{\star}(t))\succeq-(\beta_{0}+\beta_{1}\left\Vert \nabla V(\bx_{\star}(t))\right\Vert )\bI,\forall t\in\R$,
which implies that 
\[
\Tr(-\nabla^{2}V(\bx_{\star}(t)))\leq d\left(\beta_{0}+\beta_{1}\left\Vert \nabla V(\bx_{\star}(t))\right\Vert \right),\forall t\in\R.
\]
But this cannot hold because, as shown above, $\Tr(-\nabla^{2}V(\bx_{\star}(t)))=\Omega(t^{2})$
and $\left\Vert \nabla V(\bx_{\star}(t))\right\Vert =\O(t)$ for all
sufficiently large $t$. Therefore, $V$ cannot be $(\beta_{0},\beta_{1})$-smooth
for any $\beta_{0},\beta_{1}\geq0$.
\end{itemize}
\end{proof}

\section{General Technical Lemmas\label{sec:general-lemmas}}

In this section, we provide some general technical lemmas used in
the later analysis, some of which (e.g., Lemmas \ref{lem:upper-smooth-core}
and \ref{lem:upper-smooth-variation}) are new to the best of our
knowledge. We note that $\Q$ in this section does not necessarily
denote the target distribution defined earlier in (\ref{eq:obj}).

\subsection{Lemmas for RKHS}

We provide some basic inequalities related to RKHS.
\begin{lem}
\label{lem:RKHS-differentiability}Given an RKHS $(\H,K,\R^{d})$
with $K\in C^{2}(\R^{d}\times\R^{d},\R)$, then for every $i\in\left[d\right]$,
we have:
\begin{enumerate}
\item For any $\bx\in\R^{d}$, $\partial_{2,i}K(\cdot,\bx)\in\H$.
\item For any $\bx\in\R^{d}$ and $f\in\H$, $\partial_{i}f(\bx)$ is well-defined
and $\partial_{i}f(\bx)=\left\langle f,\partial_{2,i}K(\cdot,\bx)\right\rangle _{\H}$.
\end{enumerate}
\end{lem}
\begin{proof}
See \citet[Theorem 2.6]{saitoh2016theory}.
\end{proof}

\begin{lem}
\label{lem:RKHS-smooth}Given an RKHS $(\H,K,\R^{d})$ with $K\in C^{2}(\R^{d}\times\R^{d},\R)$,
then for every $\bx,\by,\bz\in\R^{d}$, we have:
\begin{enumerate}
\item $\left|K(\bz,\bx)-K(\bz,\by)\right|\leq\left\Vert K(\cdot,\bz)\right\Vert _{\H}\left(\int_{0}^{1}\left\Vert \nabla_{2}K(\cdot,\by+t(\bx-\by))\right\Vert _{\H^{d}}\d t\right)\left\Vert \bx-\by\right\Vert $.
\item $\left\Vert \nabla_{2}K(\bx,\bz)-\nabla_{2}K(\by,\bz)\right\Vert \leq\left\Vert \nabla_{2}K(\cdot,\bz)\right\Vert _{\H^{d}}\left(\int_{0}^{1}\left\Vert \nabla_{2}K(\cdot,\by+t(\bx-\by))\right\Vert _{\H^{d}}\d t\right)\left\Vert \bx-\by\right\Vert $.
\item $\left\Vert \nabla_{2}K(\bz,\bx)-\nabla_{2}K(\bz,\by)\right\Vert \leq\left(\int_{0}^{1}\left\Vert \nabla_{2}^{2}K(\bz,\by+t(\bx-\by))\right\Vert _{\op}\d t\right)\left\Vert \bx-\by\right\Vert $.
\end{enumerate}
\end{lem}
\begin{proof}
We first note that, by Lemma \ref{lem:RKHS-differentiability}, $\nabla_{2}K(\cdot,\bx)\in\H^{d},\forall\bx\in\R^{d}$.
Hence, the R.H.S. of the first two inequalities is well-defined. Now,
we are ready to prove them.
\begin{enumerate}
\item Observe that
\begin{align*}
K(\bz,\bx)-K(\bz,\by) & =\int_{0}^{1}\left\langle \nabla_{2}K(\bz,\by+t(\bx-\by)),\bx-\by\right\rangle \d t\\
 & =\int_{0}^{1}\left\langle \nabla_{2}K(\cdot,\by+t(\bx-\by)),K(\cdot,\bz)(\bx-\by)\right\rangle _{\H^{d}}\d t,
\end{align*}
which implies that
\begin{align*}
\left|K(\bz,\bx)-K(\bz,\by)\right| & \leq\int_{0}^{1}\left|\left\langle \nabla_{2}K(\cdot,\by+t(\bx-\by)),K(\cdot,\bz)(\bx-\by)\right\rangle _{\H^{d}}\right|\d t\\
 & \leq\int_{0}^{1}\left\Vert \nabla_{2}K(\cdot,\by+t(\bx-\by))\right\Vert _{\H^{d}}\left\Vert K(\cdot,\bz)(\bx-\by)\right\Vert _{\H^{d}}\d t\\
 & =\left\Vert K(\cdot,\bz)\right\Vert _{\H}\left(\int_{0}^{1}\left\Vert \nabla_{2}K(\cdot,\by+t(\bx-\by))\right\Vert _{\H^{d}}\d t\right)\left\Vert \bx-\by\right\Vert .
\end{align*}
\item Observe that
\begin{align*}
 & \left\Vert \nabla_{2}K(\bx,\bz)-\nabla_{2}K(\by,\bz)\right\Vert =\sqrt{\sum_{i=1}^{d}\left(\partial_{2,i}K(\bx,\bz)-\partial_{2,i}K(\by,\bz)\right)^{2}}\\
\overset{\text{Lemma }\ref{lem:RKHS-differentiability}}{=} & \sqrt{\sum_{i=1}^{d}\left(\left\langle K(\cdot,\bx)-K(\cdot,\by),\partial_{2,i}K(\cdot,\bz)\right\rangle _{\H}\right)^{2}}\leq\sqrt{\sum_{i=1}^{d}\left\Vert K(\cdot,\bx)-K(\cdot,\by)\right\Vert _{\H}^{2}\left\Vert \partial_{2,i}K(\cdot,\bz)\right\Vert _{\H}^{2}}\\
= & \left\Vert \nabla_{2}K(\cdot,\bz)\right\Vert _{\H^{d}}\left\Vert K(\cdot,\bx)-K(\cdot,\by)\right\Vert _{\H}.
\end{align*}
Moreover, when $K\in C^{2}(\R^{d}\times\R^{d},\R)$, we have
\[
K(\cdot,\bx)-K(\cdot,\by)=\int_{0}^{1}\left\langle \nabla_{2}K(\cdot,\by+t(\bx-\by)),\bx-\by\right\rangle \d t,
\]
which implies that
\begin{align*}
\left\Vert K(\cdot,\bx)-K(\cdot,\by)\right\Vert _{\H} & \leq\int_{0}^{1}\left\Vert \left\langle \nabla_{2}K(\cdot,\by+t(\bx-\by)),\bx-\by\right\rangle \right\Vert _{\H}\d t\\
 & \leq\int_{0}^{1}\sum_{i=1}^{d}\left\Vert \partial_{2,i}K(\cdot,\by+t(\bx-\by))\right\Vert _{\H}\left|x_{i}-y_{i}\right|\d t\\
 & \leq\int_{0}^{1}\sqrt{\sum_{i=1}^{d}\left\Vert \partial_{2,i}K(\cdot,\by+t(\bx-\by))\right\Vert _{\H}^{2}}\left\Vert \bx-\by\right\Vert \d t\\
 & =\left(\int_{0}^{1}\left\Vert \nabla_{2}K(\cdot,\by+t(\bx-\by))\right\Vert _{\H^{d}}\d t\right)\left\Vert \bx-\by\right\Vert .
\end{align*}
Therefore, we obtain that
\[
\left\Vert \nabla_{2}K(\bx,\bz)-\nabla_{2}K(\by,\bz)\right\Vert \leq\left\Vert \nabla_{2}K(\cdot,\bz)\right\Vert _{\H^{d}}\left(\int_{0}^{1}\left\Vert \nabla_{2}K(\cdot,\by+t(\bx-\by))\right\Vert _{\H^{d}}\d t\right)\left\Vert \bx-\by\right\Vert .
\]
\item Observe that
\[
\nabla_{2}K(\bz,\bx)-\nabla_{2}K(\bz,\by)=\int_{0}^{1}\nabla_{2}^{2}K(\bz,\by+t(\bx-\by))(\bx-\by)\d t,
\]
which implies that
\begin{align*}
\left\Vert \nabla_{2}K(\bz,\bx)-\nabla_{2}K(\bz,\by)\right\Vert  & \leq\int_{0}^{1}\left\Vert \nabla_{2}^{2}K(\bz,\by+t(\bx-\by))(\bx-\by)\right\Vert \d t\\
 & \leq\left(\int_{0}^{1}\left\Vert \nabla_{2}^{2}K(\bz,\by+t(\bx-\by))\right\Vert _{\op}\d t\right)\left\Vert \bx-\by\right\Vert .
\end{align*}
\end{enumerate}
\end{proof}

\begin{lem}
\label{lem:RKHS-norm}Given an RKHS $(\H,K,\R^{d})$ with $K\in C^{2}(\R^{d}\times\R^{d},\R)$,
then for every $\bff\in\H^{d}$ and $\bx\in\R^{d}$, we have:
\begin{enumerate}
\item $\left\Vert \bff(\bx)\right\Vert \leq\left\Vert K(\cdot,\bx)\right\Vert _{\H}\left\Vert \bff\right\Vert _{\H^{d}}$.
\item $\left\Vert \bJ\left[\bff\right](\bx)\right\Vert _{\Fro}\leq\left\Vert \nabla_{2}K(\cdot,\bx)\right\Vert _{\H^{d}}\left\Vert \bff\right\Vert _{\H^{d}}$.
\end{enumerate}
\end{lem}
\begin{proof}
We first note that, by Lemma \ref{lem:RKHS-differentiability}, $\nabla_{2}K(\cdot,\bx)\in\H^{d},\forall\bx\in\R^{d}$.
Hence, the R.H.S. of the second inequality is well-defined. Now, we
are ready to prove them.
\begin{enumerate}
\item Note that
\begin{align*}
\left\Vert \bff(\bx)\right\Vert  & =\sqrt{\sum_{i=1}^{d}\left(f_{i}(\bx)\right)^{2}}=\sqrt{\sum_{i=1}^{d}\left(\left\langle f_{i},K(\cdot,\bx)\right\rangle _{\H}\right)^{2}}\\
 & \leq\sqrt{\sum_{i=1}^{d}\left\Vert f_{i}\right\Vert _{\H}^{2}\left\Vert K(\cdot,\bx)\right\Vert _{\H}^{2}}=\left\Vert K(\cdot,\bx)\right\Vert _{\H}\left\Vert \bff\right\Vert _{\H^{d}}.
\end{align*}
\item Note that, for every $i,j\in\left[d\right]$, we have
\[
\left(\bJ\left[\bff\right](\bx)\right)_{i,j}=\partial_{j}f_{i}(\bx)\overset{\text{Lemma }\ref{lem:RKHS-differentiability}}{=}\left\langle f_{i},\partial_{2,j}K(\cdot,\bx)\right\rangle _{\H},\forall\bx\in\R^{d}.
\]
Hence, for every $\bx\in\R^{d}$,
\begin{align*}
\left\Vert \bJ\left[\bff\right](\bx)\right\Vert _{\Fro} & =\sqrt{\sum_{i=1}^{d}\sum_{j=1}^{d}\left[\left(\bJ\left[\bff\right](\bx)\right)_{i,j}\right]^{2}}=\sqrt{\sum_{i=1}^{d}\sum_{j=1}^{d}\left[\left\langle f_{i},\partial_{2,j}K(\cdot,\bx)\right\rangle _{\H}\right]^{2}}\\
 & \leq\sqrt{\sum_{i=1}^{d}\sum_{j=1}^{d}\left\Vert f_{i}\right\Vert _{\H}^{2}\left\Vert \partial_{2,j}K(\cdot,\bx)\right\Vert _{\H}^{2}}=\left\Vert \nabla_{2}K(\cdot,\bx)\right\Vert _{\H^{d}}\left\Vert \bff\right\Vert _{\H^{d}}.
\end{align*}
\end{enumerate}
\end{proof}

\subsection{One Lemma for Langevin Stein Operator}

We provide a representation lemma for the Langevin Stein operator
\citep{pmlr-v48-chwialkowski16,pmlr-v48-liub16,pmlr-v70-gorham17a}.
\begin{lem}
\label{def:Langevin-Stein-op-representation}Given an RKHS $(\H,K,\R^{d})$
with $K\in C^{2}(\R^{d}\times\R^{d},\R)$, let $\bff\in\H^{d}$ and
$\T_{\Q}$ be the Langevin Stein operator associated with a probability
measure $\Q$ on $\R^{d}$ with a differentiable density $q>0$ (cf.
Definition \ref{def:Langevin-Stein-op}), then we have
\[
\T_{\Q}\left[\bff\right](\bx)=\left\langle \bff,K(\cdot,\bx)\nabla\log q(\bx)+\nabla_{2}K(\cdot,\bx)\right\rangle _{\H^{d}},\forall\bx\in\R^{d},
\]
where 
\[
K(\cdot,\bx)\nabla\log q(\bx)+\nabla_{2}K(\cdot,\bx)\in\H^{d},\forall\bx\in\R^{d}.
\]
\end{lem}
\begin{proof}
By the definition of the Langevin Stein operator $\T_{\Q}$ (cf. Definition
\ref{def:Langevin-Stein-op}), for any $\bx\in\R^{d}$,
\begin{align*}
\T_{\Q}\left[\bff\right](\bx) & =\sum_{i=1}^{d}f_{i}(\bx)\partial_{i}\log q(\bx)+\partial_{i}f_{i}(\bx)\overset{\text{Lemma \ref{lem:RKHS-differentiability}}}{=}\sum_{i=1}^{d}\left\langle f_{i},K(\cdot,\bx)\right\rangle _{\H}\partial_{i}\log q(\bx)+\left\langle f_{i},\partial_{2,i}K(\cdot,\bx)\right\rangle _{\H}\\
 & =\sum_{i=1}^{d}\left\langle f_{i},K(\cdot,\bx)\partial_{i}\log q(\bx)+\partial_{2,i}K(\cdot,\bx)\right\rangle _{\H}=\left\langle \bff,K(\cdot,\bx)\nabla\log q(\bx)+\nabla_{2}K(\cdot,\bx)\right\rangle _{\H^{d}}.
\end{align*}
\end{proof}

\subsection{One Lemma for $\protect\KSD$}

We provide a basic property of $\KSD$ \citep{pmlr-v48-chwialkowski16,pmlr-v48-liub16,pmlr-v70-gorham17a}.
\begin{lem}
\label{lem:g_Q}Given an RKHS $(\H,K,\R^{d})$ satisfying the following
conditions:
\begin{eqnarray*}
K\in C^{2}(\R^{d}\times\R^{d},\R), & K_{0}\defeq\sup_{\bx\in\R^{d}}\left\Vert K(\cdot,\bx)\right\Vert _{\H}<+\infty, & K_{1}\defeq\sup_{\bx\in\R^{d}}\left\Vert \nabla_{2}K(\cdot,\bx)\right\Vert _{\H^{d}}<+\infty.
\end{eqnarray*}
Let $\bff\in\H^{d}$, $\T_{\Q}$ be the Langevin Stein operator associated
with a probability measure $\Q$ on $\R^{d}$ with a differentiable
density $q>0$ (cf. Definition \ref{def:Langevin-Stein-op}), and
$\P$ be a probability measure on $\R^{d}$ satisfying $\E_{\bx\sim\P}\left[\left\Vert \nabla\log q(\bx)\right\Vert \right]<+\infty$,
then we have
\[
\E_{\bx\sim\P}\left[\T_{\Q}\left[\bff\right](\bx)\right]=-\left\langle \bg_{\Q}\left[\P\right],\bff\right\rangle _{\H^{d}},
\]
where
\[
\bg_{\Q}\left[\P\right](\cdot)\defeq-\E_{\bx\sim\P}\left[K(\cdot,\bx)\nabla\log q(\bx)+\nabla_{2}K(\cdot,\bx)\right]\in\H^{d}.
\]
Consequently, 
\[
\KSD_{\H}(\P\Vert\Q)=\left\Vert \bg_{\Q}\left[\P\right]\right\Vert _{\H^{d}}.
\]
\end{lem}
\begin{rem}
In contrast to the existing literature, Lemma \ref{lem:g_Q} provides
a simple sufficient condition for the well-posedness of $\bg_{\Q}\left[\P\right]$.
\end{rem}
\begin{proof}
We first note that, by Lemma \ref{lem:RKHS-differentiability}, $\nabla_{2}K(\cdot,\bx)\in\H^{d},\forall\bx\in\R^{d}$.
Hence, $\left\Vert \nabla_{2}K(\cdot,\bx)\right\Vert _{\H^{d}}$ is
well-defined.

Next, for every $\bx\in\R^{d}$,
\begin{align*}
 & \left\Vert K(\cdot,\bx)\nabla\log q(\bx)+\nabla_{2}K(\cdot,\bx)\right\Vert _{\H^{d}}\leq\left\Vert K(\cdot,\bx)\nabla\log q(\bx)\right\Vert _{\H^{d}}+\left\Vert \nabla_{2}K(\cdot,\bx)\right\Vert _{\H^{d}}\\
= & \left\Vert K(\cdot,\bx)\right\Vert _{\H}\left\Vert \nabla\log q(\bx)\right\Vert +\left\Vert \nabla_{2}K(\cdot,\bx)\right\Vert _{\H^{d}}\leq K_{0}\left\Vert \nabla\log q(\bx)\right\Vert +K_{1},
\end{align*}
which implies that
\[
\E_{\bx\sim\P}\left[\left\Vert K(\cdot,\bx)\nabla\log q(\bx)+\nabla_{2}K(\cdot,\bx)\right\Vert _{\H^{d}}\right]\leq K_{0}\E_{\bx\sim\P}\left[\left\Vert \nabla\log q(\bx)\right\Vert \right]+K_{1}<+\infty.
\]
Thus, $K(\cdot,\bx)\nabla\log q(\bx)+\nabla_{2}K(\cdot,\bx)$ is Bochner
integrable and 
\[
\E_{\bx\sim\P}\left[K(\cdot,\bx)\nabla\log q(\bx)+\nabla_{2}K(\cdot,\bx)\right]\in\H^{d}.
\]
Finally, we have
\begin{align*}
\E_{\bx\sim\P}\left[\T_{\Q}\left[\bff\right](\bx)\right] & \overset{\text{Lemma }\ref{def:Langevin-Stein-op-representation}}{=}\E_{\bx\sim\P}\left[\left\langle \bff,K(\cdot,\bx)\nabla\log q(\bx)+\nabla_{2}K(\cdot,\bx)\right\rangle _{\H^{d}}\right]\\
 & =\left\langle \bff,\E_{\bx\sim\P}\left[K(\cdot,\bx)\nabla\log q(\bx)+\nabla_{2}K(\cdot,\bx)\right]\right\rangle _{\H^{d}}=-\left\langle \bg_{\Q}\left[\P\right],\bff\right\rangle _{\H^{d}}.
\end{align*}
Consequently, by the definition of $\KSD$ (cf. Definition \ref{def:KSD}),
we obtain that
\begin{align*}
\KSD_{\H}(\P\Vert\Q) & =\sup_{\bff\in\H^{d},\left\Vert \bff\right\Vert _{\H^{d}}\leq1}\E_{\bx\sim\P}\left[\T_{\Q}\left[\bff\right](\bx)\right]\\
 & =\sup_{\bff\in\H^{d},\left\Vert \bff\right\Vert _{\H^{d}}\leq1}-\left\langle \bg_{\Q}\left[\P\right],\bff\right\rangle _{\H^{d}}=\left\Vert \bg_{\Q}\left[\P\right]\right\Vert _{\H^{d}}.
\end{align*}
\end{proof}

\subsection{One Lemma for $\protect\KL$ Divergence}

Lemma \ref{lem:KL-identity} is one of the key differences between
our analysis and the existing literature. Unlike standard change-of-variables
arguments that require the map to be globally invertible or bi-Lipschitz,
Lemma \ref{lem:KL-identity} only requires the lower-Lipschitz condition
to hold on a Borel set $\S$ with $\P(\S)=1$. This weaker formulation
is crucial for our finite-particle analysis, where such control is
available only on the set of points reachable along the SVGD trajectory
rather than on the entire space.
\begin{lem}
\label{lem:KL-identity}Given two probability measures $\P$ and $\Q$
on $\R^{d}$ with densities $p\defeq\frac{\d\P}{\d\Leb_{d}}$ and
$q\defeq\frac{\d\Q}{\d\Leb_{d}}>0$, respectively, and suppose that
$\KL(\P\Vert\Q)<+\infty$, let $\bff:\R^{d}\to\R^{d}$ be a differentiable
function satisfying $\left\Vert \bff(\bx)-\bff(\by)\right\Vert \geq C\left\Vert \bx-\by\right\Vert ,\forall\bx,\by\in\S$
for some $C>0$, where $\S\subseteq\R^{d}$ is a Borel set with $\P(\S)=1$,
then we have
\[
\KL(\bff_{\#}\P\Vert\Q)=\KL(\P\Vert\Q)+\E_{\bx\sim\P}\left[-\log q(\bff(\bx))+\log q(\bx)-\log\left|\det\left(\bJ\left[\bff\right](\bx)\right)\right|\right].
\]
\end{lem}
\begin{proof}
By the condition on $\bff$, its inverse on $\bff(\S)$, i.e., $\bff_{\mid\S}^{-1}(\by):\bff(\S)\to\S,\by\mapsto\bx\in\S$
such that $\bff(\bx)=\by$, is well-defined and $\frac{1}{C}$-Lipschitz
on $\bff(\S)$. As such, given a Borel measurable set $A\subseteq\R^{d}$
satisfying $\Leb_{d}(A)=0$, we know
\begin{align}
 & 0\leq\Leb_{d}(\bff_{\mid\S}^{-1}(A\cap\bff(\S)))\leq\left(\frac{1}{C}\right)^{d}\Leb_{d}(A\cap\bff(\S))\leq\Leb_{d}(A)=0\nonumber \\
\Rightarrow & \Leb_{d}(\bff_{\mid\S}^{-1}(A\cap\bff(\S)))=0\overset{\P\ll\Leb_{d}}{\Rightarrow}\P(\bff_{\mid\S}^{-1}(A\cap\bff(\S)))=0,\label{eq:KL-identity-1}
\end{align}
which implies that
\[
\bff_{\#}\P(A)=\P(\bff^{-1}(A))\overset{(a)}{=}\P(\bff^{-1}(A)\cap\S)=\P(\bff_{\mid\S}^{-1}(A\cap\bff(\S)))\overset{(\ref{eq:KL-identity-1})}{=}0\Rightarrow\bff_{\#}\P\ll\Leb_{d},
\]
where $(a)$ holds because $\bff^{-1}(A)\cap(\R^{d}\setminus\S)$
is a $\P$-null set. Therefore, $\bff_{\#}\P\ll\Leb_{d}$ and its
density $p_{\bff}\defeq\frac{\d\bff_{\#}\P}{\d\Leb_{d}}$ exists and
satisfies (by the area formula)
\begin{equation}
p_{\bff}(\bff(\bx))=\frac{p(\bx)}{\left|\det\left(\bJ\left[\bff\right](\bx)\right)\right|},\enspace\P\text{-almost surely}.\label{eq:KL-identity-2}
\end{equation}
Finally, we have
\begin{align*}
\KL(\bff_{\#}\P\Vert\Q) & =\E_{\bx\sim\bff_{\#}\P}\left[\log\frac{p_{\bff}(\bx)}{q(\bx)}\right]=\E_{\bx\sim\P}\left[\log\frac{p_{\bff}(\bff(\bx))}{q(\bff(\bx))}\right]\\
 & =\E_{\bx\sim\P}\left[\log\frac{p(\bx)}{q(\bx)}+\log\frac{q(\bx)}{q(\bff(\bx))}+\log\frac{p_{\bff}(\bff(\bx))}{p(\bx)}\right]\\
 & \overset{(\ref{eq:KL-identity-2})}{=}\KL(\P\Vert\Q)+\E_{\bx\sim\P}\left[-\log q(\bff(\bx))+\log q(\bx)-\log\left|\det\left(\bJ\left[\bff\right](\bx)\right)\right|\right].
\end{align*}
\end{proof}

\subsection{One Lemma for Matrix Inequality}

We state a useful matrix inequality.
\begin{lem}
\label{lem:matrix-ineq}Given $\bA\in\R^{d\times d}$ such that $\left\Vert \bA\right\Vert _{\op}<1$,
we have
\[
-\log\left|\det\left(\bI-\bA\right)\right|\leq\Tr\left(\bA\right)+\frac{\left\Vert \bA\right\Vert _{\Fro}^{2}}{2(1-\left\Vert \bA\right\Vert _{\op})}.
\]
\end{lem}
\begin{rem}
Using $\sum_{k=2}^{+\infty}\frac{a^{k-2}}{k}=\frac{-\log(1-a)-a}{a^{2}}$
for $0\leq a<1$, one can tighten the last term in the above bound
to $\left\Vert \bA\right\Vert _{\Fro}^{2}\frac{-\log(1-\left\Vert \bA\right\Vert _{\op})-\left\Vert \bA\right\Vert _{\op}}{\left\Vert \bA\right\Vert _{\op}^{2}}.$
However, we retain the current one for simplicity.
\end{rem}
\begin{proof}
Note that $\det\left(\bI-\bA\right)$ must be positive, we hence have
\begin{align*}
-\log\left|\det\left(\bI-\bA\right)\right| & =-\log\det\left(\bI-\bA\right)\overset{(a)}{=}\Tr\left(-\log\left(\bI-\bA\right)\right)\overset{(b)}{=}\Tr\left(\sum_{k=1}^{+\infty}\frac{\bA^{k}}{k}\right)\\
 & =\sum_{k=1}^{+\infty}\frac{\Tr(\bA^{k})}{k}\overset{(c)}{\leq}\Tr(\bA)+\sum_{k=2}^{+\infty}\frac{\left\Vert \bA\right\Vert _{\op}^{k-2}\left\Vert \bA\right\Vert _{\Fro}^{2}}{k}\\
 & \leq\Tr(\bA)+\sum_{k=2}^{+\infty}\frac{\left\Vert \bA\right\Vert _{\op}^{k-2}\left\Vert \bA\right\Vert _{\Fro}^{2}}{2}\leq\Tr(\bA)+\frac{\left\Vert \bA\right\Vert _{\mathrm{F}}^{2}}{2(1-\left\Vert \bA\right\Vert _{\op})},
\end{align*}
where $(a)$ and $(b)$ hold due to $\left\Vert \bA\right\Vert _{\op}<1$
and $(c)$ is by, for $2\leq k\in\N$ and standard basis $\left\{ \be_{i}\in\R^{d}\right\} _{i=1}^{d}$,
\begin{align*}
\Tr(\bA^{k}) & =\sum_{i=1}^{d}\left\langle \bA^{k-1}\be_{i},\bA^{\top}\be_{i}\right\rangle \leq\sum_{i=1}^{d}\left\Vert \bA^{k-1}\be_{i}\right\Vert \left\Vert \bA^{\top}\be_{i}\right\Vert \leq\sum_{i=1}^{d}\left\Vert \bA^{k-2}\right\Vert _{\op}\left\Vert \bA\be_{i}\right\Vert \left\Vert \bA^{\top}\be_{i}\right\Vert \\
 & \leq\left\Vert \bA^{k-2}\right\Vert _{\op}\sqrt{\left(\sum_{i=1}^{d}\left\Vert \bA\be_{i}\right\Vert ^{2}\right)\left(\sum_{i=1}^{d}\left\Vert \bA^{\top}\be_{i}\right\Vert ^{2}\right)}=\left\Vert \bA^{k-2}\right\Vert _{\op}\left\Vert \bA\right\Vert _{\Fro}^{2}\leq\left\Vert \bA\right\Vert _{\op}^{k-2}\left\Vert \bA\right\Vert _{\Fro}^{2}.
\end{align*}
\end{proof}

\subsection{Lemmas for Upper Smooth Functions}

We provide several technical results on upper smooth functions, many
of which are new.

We start by recalling the definition of upper smoothness.
\begin{defn}[$\beta$-upper smoothness]
\label{def:upper-smooth}A differentiable function $f:\R^{d}\to\R$
is called $\beta$-upper smooth for some $\beta>0$, if
\[
f(\bx)\leq f(\by)+\left\langle \nabla f(\by),\bx-\by\right\rangle +\frac{\beta}{2}\left\Vert \bx-\by\right\Vert ^{2},\forall\bx,\by\in\R^{d}.
\]
\end{defn}
\begin{rem}
Differentiability is not essential for defining upper smoothness.
More generally, a function $f:\R^{d}\to\R$ may be called $\beta$-upper
smooth if $\bx\mapsto\frac{\beta}{2}\left\Vert \bx\right\Vert ^{2}-f(\bx)$
is convex. For simplicity, however, we restrict our attention to differentiable
functions.
\end{rem}
Lemma \ref{lem:upper-smooth-operator} gives a useful property of
upper smooth functions.
\begin{lem}
\label{lem:upper-smooth-operator}Given a function $f:\R^{d}\to\R$
that is differentiable and $\beta$-upper smooth (cf. Definition \ref{def:upper-smooth}),
for $\eta>0$, let 
\begin{equation}
\bG_{\eta}(\bx)\defeq\bx-\eta\nabla f(\bx),\forall\bx\in\R^{d},\label{eq:upper-smooth-operator-G}
\end{equation}
then, when $\eta<\frac{1}{\beta}$, $\bG_{\eta}$ is invertible on
$\bG_{\eta}(\R^{d})$ and its inverse $\bG_{\eta}^{-1}:\bG_{\eta}(\R^{d})\to\R^{d}$
is $\frac{1}{1-\beta\eta}$-Lipschitz.
\end{lem}
\begin{proof}
By $\beta$-upper smoothness, for any $\bx,\by\in\R^{d}$, we have
\begin{eqnarray*}
f(\bx)\leq f(\by)+\left\langle \nabla f(\by),\bx-\by\right\rangle +\frac{\beta}{2}\left\Vert \bx-\by\right\Vert ^{2} & \text{and} & f(\by)\leq f(\bx)+\left\langle \nabla f(\bx),\by-\bx\right\rangle +\frac{\beta}{2}\left\Vert \bx-\by\right\Vert ^{2},
\end{eqnarray*}
which together imply that
\begin{equation}
\left\langle \nabla f(\bx)-\nabla f(\by),\bx-\by\right\rangle \leq\beta\left\Vert \bx-\by\right\Vert ^{2},\forall\bx,\by\in\R^{d}.\label{eq:upper-smooth-operator-1}
\end{equation}

Next, we observe that, for any $\bx,\by\in\R^{d}$,
\[
\left\langle \bG_{\eta}(\bx)-\bG_{\eta}(\by),\bx-\by\right\rangle \overset{(\ref{eq:upper-smooth-operator-G})}{=}\left\Vert \bx-\by\right\Vert ^{2}-\eta\left\langle \nabla f(\bx)-\nabla f(\by),\bx-\by\right\rangle \overset{(\ref{eq:upper-smooth-operator-1})}{\geq}(1-\beta\eta)\left\Vert \bx-\by\right\Vert ^{2}.
\]
Combining the above inequality with $\left\langle \bG_{\eta}(\bx)-\bG_{\eta}(\by),\bx-\by\right\rangle \leq\left\Vert \bG_{\eta}(\bx)-\bG_{\eta}(\by)\right\Vert \left\Vert \bx-\by\right\Vert $
(due to Cauchy-Schwarz inequality), we obtain that
\[
\left\Vert \bG_{\eta}(\bx)-\bG_{\eta}(\by)\right\Vert \geq(1-\beta\eta)\left\Vert \bx-\by\right\Vert ,\forall\bx,\by\in\R^{d}.
\]
In particular, when $\eta<\frac{1}{\beta}$, the above inequality
is saying that $\bG_{\eta}$ is invertible on $\bG_{\eta}(\R^{d})$
and satisfies
\[
\left\Vert \bG_{\eta}^{-1}(\bx)-\bG_{\eta}^{-1}(\by)\right\Vert \leq\frac{1}{1-\beta\eta}\left\Vert \bx-\by\right\Vert ,\forall\bx,\by\in\bG_{\eta}(\R^{d}).
\]
\end{proof}

We are now ready to state our first new result, Lemma \ref{lem:upper-smooth-core}.
As far as we know, Lemma \ref{lem:upper-smooth-core} provides the
first exponential-moment bound for the score norm under only $\beta$-upper
smoothness, without convexity, a lower Hessian bound, or additional
functional inequalities as required in prior work \citep{pmlr-v125-lee20b,11240222}.
\begin{lem}
\label{lem:upper-smooth-core}Given a function $f:\R^{d}\to\R$ that
is differentiable and $\beta$-upper smooth (cf. Definition \ref{def:upper-smooth}),
suppose 
\begin{equation}
Z\defeq\int_{\R^{d}}\exp\left(-f(\bx)\right)\d\bx<+\infty,\label{eq:upper-smooth-core-Z}
\end{equation}
let
\begin{equation}
C(\lambda)\defeq\int_{\R^{d}}\frac{\exp\left(\lambda\left\Vert \nabla f(\bx)\right\Vert -f(\bx)\right)}{Z}\d\bx,\forall\lambda\geq0,\label{eq:upper-smooth-core-C-lambda}
\end{equation}
then we have
\[
C(\lambda)\leq\exp\left(\frac{\lambda\sqrt{4d\beta+\lambda^{2}\beta^{2}}+\lambda^{2}\beta}{4}+d\log\left(\frac{\sqrt{4d+\lambda^{2}\beta}+\lambda\sqrt{\beta}}{2\sqrt{d}}\right)\right),\forall\lambda\geq0.
\]
\end{lem}
\begin{proof}
Let $0<\eta<\frac{1}{\beta}$ be a parameter, we define
\begin{equation}
\bG_{\eta}(\bx)\defeq\bx-\eta\nabla f(\bx),\forall\bx\in\R^{d}.\label{eq:upper-smooth-core-G}
\end{equation}
By Lemma \ref{lem:upper-smooth-operator}, $\bG_{\eta}$ is invertible
on $\bG_{\eta}(\R^{d})$ and its inverse $\bG_{\eta}^{-1}$ is $\frac{1}{1-\beta\eta}$-Lipschitz,
i.e.,
\begin{equation}
\left\Vert \bG_{\eta}^{-1}(\bx)-\bG_{\eta}^{-1}(\by)\right\Vert \leq\frac{1}{1-\beta\eta}\left\Vert \bx-\by\right\Vert ,\forall\bx,\by\in\bG_{\eta}(\R^{d}).\label{eq:upper-smooth-core-Lip}
\end{equation}

Now, by $\beta$-upper smoothness, we know
\[
f(\by)\leq f(\bx)+\left\langle \nabla f(\bx),\by-\bx\right\rangle +\frac{\beta}{2}\left\Vert \by-\bx\right\Vert ^{2},\forall\bx,\by\in\R^{d}.
\]
Plugging $\by=\bG_{\eta}(\bx)$ into the above inequality, we obtain
that
\begin{equation}
f(\bG_{\eta}(\bx))\leq f(\bx)-\left(\eta-\frac{\eta^{2}\beta}{2}\right)\left\Vert \nabla f(\bx)\right\Vert ^{2}=f(\bx)-h(\eta)\left\Vert \nabla f(\bx)\right\Vert ^{2},\forall\bx\in\R^{d},\label{eq:upper-smooth-core-1}
\end{equation}
where, for simplicity, we denote by
\begin{equation}
h(\eta)\defeq\eta-\frac{\eta^{2}\beta}{2},\forall\eta>0.\label{eq:upper-smooth-core-k}
\end{equation}
Note that $h(\eta)>0$, since we assume $\eta<\frac{1}{\beta}$.

Next, for any $\lambda>0$, there is
\begin{equation}
\lambda\left\Vert \nabla f(\bx)\right\Vert -f(\bx)\overset{(\ref{eq:upper-smooth-core-1})}{\leq}\lambda\left\Vert \nabla f(\bx)\right\Vert -h(\eta)\left\Vert \nabla f(\bx)\right\Vert ^{2}-f(\bG_{\eta}(\bx))\leq\frac{\lambda^{2}}{4h(\eta)}-f(\bG_{\eta}(\bx)),\forall\bx\in\R^{d},\label{eq:upper-smooth-core-2}
\end{equation}
where the last step follows from the AM-GM inequality,
\[
\lambda\left\Vert \nabla f(\bx)\right\Vert -h(\eta)\left\Vert \nabla f(\bx)\right\Vert ^{2}\leq\frac{\lambda^{2}}{4h(\eta)}.
\]
As such, we can find that
\begin{align}
C(\lambda) & \overset{(\ref{eq:upper-smooth-core-C-lambda})}{=}\int_{\R^{d}}\frac{\exp\left(\lambda\left\Vert \nabla f(\bx)\right\Vert -f(\bx)\right)}{Z}\d\bx\overset{(\ref{eq:upper-smooth-core-2})}{\leq}\exp\left(\frac{\lambda^{2}}{4h(\eta)}\right)\int_{\R^{d}}\frac{\exp\left(-f(\bG_{\eta}(\bx))\right)}{Z}\d\bx\nonumber \\
 & \overset{(a)}{=}\exp\left(\frac{\lambda^{2}}{4h(\eta)}\right)\int_{\R^{d}}\frac{\exp\left(-f(\bx)\right)}{Z}\d\left(\bG_{\eta}\right)_{\#}\Leb_{d}(\bx)\overset{(b)}{\leq}\frac{\exp\left(\frac{\lambda^{2}}{4h(\eta)}\right)}{(1-\beta\eta)^{d}}\int_{\R^{d}}\frac{\exp\left(-f(\bx)\right)}{Z}\d\bx\nonumber \\
 & \overset{(\ref{eq:upper-smooth-core-Z}),(\ref{eq:upper-smooth-core-k})}{=}\exp\left(\frac{\lambda^{2}}{4\eta-2\eta^{2}\beta}-d\log(1-\beta\eta)\right),\label{eq:upper-smooth-core-3}
\end{align}
where $(a)$ is by the basic property of the pushforward measure,
i.e., given a mapping $\bG:\R^{d}\to\R^{d}$, for any nonnegative
function $h$, there is
\[
\int_{\R^{d}}h(\bG(\bx))\d\Leb_{d}(\bx)=\int_{\R^{d}}h(\bx)\d\bG_{\#}\Leb_{d}(\bx),
\]
and $(b)$ follows from, for any Borel measurable set $A\subseteq\R^{d}$,
\begin{align*}
\left(\bG_{\eta}\right)_{\#}\Leb_{d}(A) & =\Leb_{d}\left(\bG_{\eta}^{-1}(A)\right)=\Leb_{d}\left(\bG_{\eta}^{-1}(A\cap\bG_{\eta}(\R^{d}))\right)\\
 & \overset{(c)}{\leq}\left(\Lip(\bG_{\eta}^{-1})\right)^{d}\Leb_{d}(A\cap\bG_{\eta}(\R^{d}))\leq\left(\Lip(\bG_{\eta}^{-1})\right)^{d}\Leb_{d}(A)\overset{(\ref{eq:upper-smooth-core-Lip})}{\leq}\frac{\Leb_{d}(A)}{(1-\beta\eta)^{d}},
\end{align*}
see, for example, \citet[Theorem 2.8]{evans2025measure} for the proof
of $(c)$.

Therefore, we have
\begin{align*}
C(\lambda) & \overset{(\ref{eq:upper-smooth-core-3})}{\leq}\exp\left(\frac{\lambda^{2}}{4\eta-2\eta^{2}\beta}-d\log(1-\beta\eta)\right),\forall0<\eta<\frac{1}{\beta}\\
\Rightarrow C(\lambda) & \leq\exp\left(\inf_{0<\eta<\frac{1}{\beta}}\left(\frac{\lambda^{2}}{4\eta-2\eta^{2}\beta}-d\log(1-\beta\eta)\right)\right)\\
 & \overset{\eta=\frac{\gamma}{\beta}}{=}\exp\left(\inf_{0<\gamma<1}\left(\frac{\lambda^{2}\beta}{4\gamma-2\gamma^{2}}-d\log(1-\gamma)\right)\right)=\exp\left(\inf_{0<\gamma<1}k(\gamma)\right),
\end{align*}
where
\[
k(\gamma)\defeq\frac{\lambda^{2}\beta}{4\gamma-2\gamma^{2}}-d\log(1-\gamma).
\]
We can find that
\[
k^{\prime}(\gamma)=-\frac{\lambda^{2}\beta}{4\gamma^{2}}+\frac{\lambda^{2}\beta}{4(2-\gamma)^{2}}+\frac{d}{1-\gamma}=\frac{d\gamma^{2}(2-\gamma)^{2}-\lambda^{2}\beta(1-\gamma)^{2}}{\gamma^{2}(2-\gamma)^{2}(1-\gamma)}.
\]
Let $\gamma_{\star}\defeq\frac{2\sqrt{d}+\lambda\sqrt{\beta}-\sqrt{4d+\lambda^{2}\beta}}{2\sqrt{d}}\in\left(0,1\right)$
be the only solution of $k^{\prime}(\gamma)=0$ in $\left(0,1\right)$,
then
\begin{align*}
\inf_{0<\gamma<1}k(\gamma) & =\min\left\{ k(0),k(\gamma_{\star}),k(1)\right\} =k(\gamma_{\star})\\
 & =\frac{\lambda\sqrt{4d\beta+\lambda^{2}\beta^{2}}+\lambda^{2}\beta}{4}+d\log\left(\frac{\sqrt{4d+\lambda^{2}\beta}+\lambda\sqrt{\beta}}{2\sqrt{d}}\right),
\end{align*}
which leads us to
\[
C(\lambda)\leq\exp\left(\frac{\lambda\sqrt{4d\beta+\lambda^{2}\beta^{2}}+\lambda^{2}\beta}{4}+d\log\left(\frac{\sqrt{4d+\lambda^{2}\beta}+\lambda\sqrt{\beta}}{2\sqrt{d}}\right)\right).
\]
\end{proof}

Equipped with Lemma \ref{lem:upper-smooth-core}, we can establish
another novel inequality in Lemma \ref{lem:upper-smooth-variation}
below. As far as we can check, this score-moment bound under only
$\beta$-upper smoothness has not previously appeared. Notably, when
$\P=\Q$, it recovers the standard bound $\E_{\bx\sim\Q}\left[\left\Vert \nabla f(\bx)\right\Vert \right]\leq\sqrt{d\beta}$
\citep{pmlr-v65-dalalyan17a,NEURIPS2019_65a99bb7}.

We highlight that Lemma \ref{lem:upper-smooth-variation} plays a
fundamental role in our analysis of Mean-Field SVGD. For details,
we refer interested readers to Appendix \ref{subsec:MF-SVGD-analysis}.
\begin{lem}
\label{lem:upper-smooth-variation}Under the same setting as in Lemma
\ref{lem:upper-smooth-core}, let $\d\Q\defeq\frac{\exp(-f(\bx))}{Z}\d\bx$
and $\P$ be an arbitrary probability measure on $\R^{d}$, then we
have
\[
\E_{\bx\sim\P}\left[\left\Vert \nabla f(\bx)\right\Vert \right]\leq\sqrt{d\beta}+\sqrt{2\beta\KL(\P\Vert\Q)}.
\]
\end{lem}
\begin{proof}
By the Donsker-Varadhan variational formula of $\KL$ divergence \citep{https://doi.org/10.1002/cpa.3160360204},
for any $h:\R^{d}\to\R$ such that $\E_{\bx\sim\Q}\left[\exp(h(\bx))\right]\in(0,+\infty)$,
there is
\begin{align}
\KL(\P\Vert\Q) & \geq\E_{\bx\sim\P}\left[h(\bx)\right]-\log\E_{\bx\sim\Q}\left[\exp(h(\bx))\right]\nonumber \\
\Rightarrow\E_{\bx\sim\P}\left[h(\bx)\right] & \leq\KL(\P\Vert\Q)+\log\E_{\bx\sim\Q}\left[\exp(h(\bx))\right].\label{eq:upper-smooth-variation-DV}
\end{align}
Now, note that for $h(\bx)=\lambda\left\Vert \nabla f(\bx)\right\Vert $,
where $\lambda>0$, 
\[
\E_{\bx\sim\Q}\left[\exp\left(h(\bx)\right)\right]=\underbrace{\int_{\R^{d}}\frac{\exp\left(\lambda\left\Vert \nabla f(\bx)\right\Vert -f(\bx)\right)}{Z}\d\bx}_{\defeq C(\lambda)},
\]
which satisfies, by Lemma \ref{lem:upper-smooth-core},
\[
0<C(\lambda)\leq\exp\left(\frac{\lambda\sqrt{4d\beta+\lambda^{2}\beta^{2}}+\lambda^{2}\beta}{4}+d\log\left(\frac{\sqrt{4d+\lambda^{2}\beta}+\lambda\sqrt{\beta}}{2\sqrt{d}}\right)\right)<+\infty.
\]
Plug the above inequality into (\ref{eq:upper-smooth-variation-DV})
and divide both sides of the obtained inequality by $\lambda$ to
have
\begin{equation}
\E_{\bx\sim\P}\left[\left\Vert \nabla f(\bx)\right\Vert \right]\leq\frac{\KL(\P\Vert\Q)}{\lambda}+\frac{\sqrt{4d\beta+\lambda^{2}\beta^{2}}+\lambda\beta}{4}+\frac{d}{\lambda}\log\left(\frac{\sqrt{4d+\lambda^{2}\beta}+\lambda\sqrt{\beta}}{2\sqrt{d}}\right),\forall\lambda>0.\label{eq:upper-smooth-variation-1}
\end{equation}

Next, substituting $\lambda=2\sqrt{\frac{d}{\beta}}\gamma$ (where
$\gamma>0$) in (\ref{eq:upper-smooth-variation-1}), we obtain that
\begin{equation}
\E_{\bx\sim\P}\left[\left\Vert \nabla f(\bx)\right\Vert \right]\leq\frac{\sqrt{d\beta}}{2}\left[\sqrt{1+\gamma^{2}}+\gamma+\frac{\log\left(\sqrt{1+\gamma^{2}}+\gamma\right)+\frac{\KL(\P\Vert\Q)}{d}}{\gamma}\right]=\frac{\sqrt{d\beta}}{2}h(\gamma),\forall\gamma>0,\label{eq:upper-smooth-variation-2}
\end{equation}
where we define
\begin{equation}
h(\gamma)\defeq\sqrt{1+\gamma^{2}}+\gamma+\frac{\log\left(\sqrt{1+\gamma^{2}}+\gamma\right)+\frac{\KL(\P\Vert\Q)}{d}}{\gamma},\forall\gamma>0.\label{eq:upper-smooth-variation-h}
\end{equation}
Note that (\ref{eq:upper-smooth-variation-2}) implies that
\begin{equation}
\E_{\bx\sim\P}\left[\left\Vert \nabla f(\bx)\right\Vert \right]\leq\frac{\sqrt{d\beta}}{2}\inf_{\gamma>0}h(\gamma).\label{eq:upper-smooth-variation-3}
\end{equation}

We observe that
\begin{equation}
h^{\prime}(\gamma)=\frac{\gamma^{2}+\gamma\sqrt{1+\gamma^{2}}-\log\left(\sqrt{1+\gamma^{2}}+\gamma\right)-\frac{\KL(\P\Vert\Q)}{d}}{\gamma^{2}}=\frac{k(\gamma)-\frac{\KL(\P\Vert\Q)}{d}}{\gamma^{2}},\label{eq:upper-smooth-variation-h'}
\end{equation}
where
\[
k(\gamma)\defeq\gamma^{2}+\gamma\sqrt{1+\gamma^{2}}-\log\left(\sqrt{1+\gamma^{2}}+\gamma\right),\forall\gamma>0.
\]
Note that $k^{\prime}(\gamma)=2\gamma+2\sqrt{1+\gamma^{2}}-\frac{2}{\sqrt{1+\gamma^{2}}}$
is nondecreasing in $(0,+\infty)$, $\lim_{\gamma\to0^{+}}k(\gamma)=0$,
$\lim_{\gamma\to+\infty}k(\gamma)=+\infty$. Therefore, by (\ref{eq:upper-smooth-variation-3}),
\begin{equation}
\E_{\bx\sim\P}\left[\left\Vert \nabla f(\bx)\right\Vert \right]\leq\frac{\sqrt{d\beta}}{2}\inf_{\gamma>0}h(\gamma)=\frac{\sqrt{d\beta}}{2}h(\gamma_{\star}),\label{eq:upper-smooth-variation-4}
\end{equation}
where $\gamma_{\star}>0$ is the unique solution satisfying that
\begin{align}
h^{\prime}(\gamma_{\star})\overset{(\ref{eq:upper-smooth-variation-h'})}{=}0 & \Leftrightarrow\gamma_{\star}^{2}+\gamma_{\star}\sqrt{1+\gamma_{\star}^{2}}-\log\left(\sqrt{1+\gamma_{\star}^{2}}+\gamma_{\star}\right)=\frac{\KL(\P\Vert\Q)}{d}\label{eq:upper-smooth-variation-5}\\
 & \Leftrightarrow\left(\sqrt{1+\gamma_{\star}^{2}}+\gamma_{\star}\right)^{2}-\log\left(\sqrt{1+\gamma_{\star}^{2}}+\gamma_{\star}\right)^{2}=1+\frac{2\KL(\P\Vert\Q)}{d}\label{eq:upper-smooth-variation-6}\\
 & \Leftrightarrow-\left(\sqrt{1+\gamma_{\star}^{2}}+\gamma_{\star}\right)^{2}\exp\left(-\left(\sqrt{1+\gamma_{\star}^{2}}+\gamma_{\star}\right)^{2}\right)=-\frac{1}{\exp\left(1+\frac{2\KL(\P\Vert\Q)}{d}\right)}\nonumber \\
 & \Leftrightarrow\sqrt{1+\gamma_{\star}^{2}}+\gamma_{\star}=\sqrt{-W_{-1}\left(-\frac{1}{\exp\left(1+\frac{2\KL(\P\Vert\Q)}{d}\right)}\right)},\label{eq:upper-smooth-variation-7}
\end{align}
where $W_{-1}$ is the $-1$ branch of the Lambert $W$ function.

Finally, we conclude that
\begin{align}
\E_{\bx\sim\P}\left[\left\Vert \nabla f(\bx)\right\Vert \right] & \overset{(\ref{eq:upper-smooth-variation-h}),(\ref{eq:upper-smooth-variation-4})}{\leq}\frac{\sqrt{d\beta}}{2}\left[\sqrt{1+\gamma_{\star}^{2}}+\gamma_{\star}+\frac{\log\left(\sqrt{1+\gamma_{\star}^{2}}+\gamma_{\star}\right)+\frac{\KL(\P\Vert\Q)}{d}}{\gamma_{\star}}\right]\nonumber \\
 & \overset{(\ref{eq:upper-smooth-variation-5})}{=}\sqrt{d\beta}\left(\sqrt{1+\gamma_{\star}^{2}}+\gamma_{\star}\right)\overset{(\ref{eq:upper-smooth-variation-7})}{=}\sqrt{-d\beta W_{-1}\left(-\frac{1}{\exp\left(1+\frac{2\KL(\P\Vert\Q)}{d}\right)}\right)}.\label{eq:upper-smooth-variation-8}
\end{align}
A simpler bound is that
\begin{align*}
\left(\sqrt{1+\gamma_{\star}^{2}}+\gamma_{\star}\right)^{2}-2\left(\sqrt{1+\gamma_{\star}^{2}}+\gamma_{\star}-1\right) & \overset{(\ref{eq:upper-smooth-variation-6})}{\leq}\left(\sqrt{1+\gamma_{\star}^{2}}+\gamma_{\star}\right)^{2}-\log\left(\sqrt{1+\gamma_{\star}^{2}}+\gamma_{\star}\right)^{2}\\
 & =1+\frac{2\KL(\P\Vert\Q)}{d},
\end{align*}
which implies that
\[
\sqrt{1+\gamma_{\star}^{2}}+\gamma_{\star}\overset{(\ref{eq:upper-smooth-variation-7})}{=}\sqrt{-W_{-1}\left(-\frac{1}{\exp\left(1+\frac{2\KL(\P\Vert\Q)}{d}\right)}\right)}\leq1+\sqrt{\frac{2\KL(\P\Vert\Q)}{d}}.
\]
Hence, we know
\[
\E_{\bx\sim\P}\left[\left\Vert \nabla f(\bx)\right\Vert \right]\overset{(\ref{eq:upper-smooth-variation-8})}{\leq}\sqrt{-d\beta W_{-1}\left(-\frac{1}{\exp\left(1+\frac{2\KL(\P\Vert\Q)}{d}\right)}\right)}\leq\sqrt{d\beta}+\sqrt{2\beta\KL(\P\Vert\Q)}.
\]
\end{proof}

Moreover, we show that if $\exp(-f(\bx))$ is integrable, then $\beta$-upper
smoothness of $f$ implies that $f$ is bounded from below, with an
explicit lower bound. As far as we can check, this result is new.
\begin{lem}
\label{lem:upper-smooth-lb}Given a function $f:\R^{d}\to\R$ that
is differentiable and $\beta$-upper smooth (cf. Definition \ref{def:upper-smooth}),
suppose 
\begin{equation}
Z\defeq\int_{\R^{d}}\exp\left(-f(\bx)\right)\d\bx<+\infty,\label{eq:upper-smooth-core-Z-1}
\end{equation}
then we have
\[
f(\bx)\geq\frac{\left\Vert \nabla f(\bx)\right\Vert ^{2}}{2\beta}+\frac{d}{2}\log\frac{2\pi}{\beta}-\log Z,\forall\bx\in\R^{d}.
\]
Consequently, 
\[
\inf_{\bx\in\R^{d}}f(\bx)\geq\frac{d}{2}\log\frac{2\pi}{\beta}-\log Z.
\]
\end{lem}
\begin{proof}
By $\beta$-upper smoothness, for any $\bx,\by\in\R^{d}$, we have
\[
f(\bx)\leq f(\by)+\left\langle \nabla f(\by),\bx-\by\right\rangle +\frac{\beta}{2}\left\Vert \bx-\by\right\Vert ^{2},
\]
which implies that, for any $\by\in\R^{d}$,
\begin{align*}
Z & =\int_{\R^{d}}\exp\left(-f(\bx)\right)\d\bx\geq\int_{\R^{d}}\exp\left(-f(\by)-\left\langle \nabla f(\by),\bx-\by\right\rangle -\frac{\beta}{2}\left\Vert \bx-\by\right\Vert ^{2}\right)\d\bx\\
 & =\exp\left(-f(\by)+\frac{\left\Vert \nabla f(\by)\right\Vert ^{2}}{2\beta}\right)\int_{\R^{d}}\exp\left(-\frac{\beta}{2}\left\Vert \bx-\by+\frac{\nabla f(\by)}{\beta}\right\Vert ^{2}\right)\d\bx\\
 & =\exp\left(-f(\by)+\frac{\left\Vert \nabla f(\by)\right\Vert ^{2}}{2\beta}\right)\sqrt{(2\pi/\beta)^{d}}.
\end{align*}
Taking logarithms on both sides and rearranging terms completes the
proof.
\end{proof}

Finally, we state a well-known result in the optimization literature
\citep{nesterov2013introductory}.
\begin{lem}
\label{lem:upper-smooth-gradient-value-bound}Given a function $f:\R^{d}\to\R$
that is differentiable, $\beta$-upper smooth (cf. Definition \ref{def:upper-smooth}),
and lower bounded, i.e., $f_{\star}\defeq\inf_{\bx\in\R^{d}}f(\bx)>-\infty$,
we have
\[
\left\Vert \nabla f(\bx)\right\Vert ^{2}\leq2\beta\left(f(\bx)-f_{\star}\right),\forall\bx\in\R^{d}.
\]
\end{lem}
\begin{proof}
By lower-boundedness and $\beta$-upper smoothness, we have
\[
f_{\star}\leq f(\by)\leq f(\bx)+\left\langle \nabla f(\bx),\by-\bx\right\rangle +\frac{\beta}{2}\left\Vert \by-\bx\right\Vert ^{2},\forall\bx,\by\in\R^{d}.
\]
Fix $\bx\in\R^{d}$ and take $\by=\bx-\frac{\nabla f(\bx)}{\beta}$
to obtain that
\[
f_{\star}\leq f(\bx)-\frac{\left\Vert \nabla f(\bx)\right\Vert ^{2}}{2\beta}\Rightarrow\left\Vert \nabla f(\bx)\right\Vert ^{2}\leq2\beta\left(f(\bx)-f_{\star}\right).
\]
\end{proof}

\section{Missing Proofs for Mean-Field SVGD\label{sec:MF-SVGD-proofs}}

We provide the omitted proofs for Mean-Field SVGD in this section.
In particular, we discuss our proof strategy in Subsection \ref{subsec:MF-SVGD-analysis}.

\subsection{Full Version of Theorem \ref{thm:MF-SVGD-rate} and Its Proof.}
\begin{thm}[Full version of Theorem \ref{thm:MF-SVGD-rate}]
\label{thm:MF-SVGD-rate-full}Under Assumption \ref{assu:MF-SVGD},
suppose the stepsize $\left\{ \eta_{t}\right\} _{t=1}^{T}$ satisfies
\[
\eta_{t}\leq\min\left\{ \frac{2}{L},\frac{1}{2K_{1}\left[\sqrt{2L\KL(\P_{1}\Vert\Q)}+4K_{1}\KL(\P_{1}\Vert\Q)\right]}\right\} ,\forall t\in\left[T\right],
\]
where $L=K_{0}^{2}\beta+2K_{1}^{2}$ is defined in Lemma \ref{lem:descent},
then Mean-Field SVGD (Algorithm \ref{alg:MF-SVGD}) guarantees that
\begin{eqnarray*}
\KSD_{\H}^{2}(\bar{\P}_{T}\Vert\Q)\leq\frac{\KL(\P_{1}\Vert\Q)}{\sum_{t=1}^{T}\eta_{t}-\frac{\eta_{t}^{2}L}{2}} & \text{where} & \bar{\P}_{T}\defeq\frac{\sum_{t=1}^{T}\left(\eta_{t}-\frac{\eta_{t}^{2}L}{2}\right)\P_{t}}{\sum_{t=1}^{T}\eta_{t}-\frac{\eta_{t}^{2}L}{2}}.
\end{eqnarray*}
In particular, when
\[
\eta_{t}=\eta_{\star}\defeq\min\left\{ \frac{1}{L},\frac{1}{2K_{1}\left[\sqrt{2L\KL(\P_{1}\Vert\Q)}+4K_{1}\KL(\P_{1}\Vert\Q)\right]}\right\} ,\forall t\in\left[T\right],
\]
we have
\[
\KSD_{\H}^{2}(\bar{\P}_{T}\Vert\Q)\leq\frac{24K_{1}^{2}\KL^{2}(\P_{1}\Vert\Q)+3L\KL(\P_{1}\Vert\Q)}{T}.
\]
\end{thm}
\begin{proof}
By (\ref{eq:MF-SVGD-well-defined-1}), for all $t$ in $\left[T\right]$,
\[
\KL(\P_{t+1}\Vert\Q)\leq\KL(\P_{t}\Vert\Q)-\left(\eta_{t}-\frac{\eta_{t}^{2}L}{2}\right)\left\Vert \bg_{\Q}\left[\P_{t}\right]\right\Vert _{\H^{d}}^{2}=\KL(\P_{t}\Vert\Q)-\left(\eta_{t}-\frac{\eta_{t}^{2}L}{2}\right)\KSD_{\H}^{2}(\P_{t}\Vert\Q),
\]
which implies that 
\[
\sum_{t=1}^{T}\left(\eta_{t}-\frac{\eta_{t}^{2}L}{2}\right)\KSD_{\H}^{2}(\P_{t}\Vert\Q)\leq\KL(\P_{1}\Vert\Q)-\KL(\P_{T+1}\Vert\Q)\leq\KL(\P_{1}\Vert\Q).
\]
Note that $\eta_{t}<\frac{2}{L}\Rightarrow\eta_{t}-\frac{\eta_{t}^{2}L}{2}>0,\forall t\in\left[T\right]$.
Therefore, by convexity of $\P\mapsto\KSD_{\H}^{2}(\P\Vert\Q)$ and
the definition of $\bar{\P}_{T}$, we obtain that
\[
\KSD_{\H}^{2}(\bar{\P}_{T}\Vert\Q)\leq\frac{\sum_{t=1}^{T}\left(\eta_{t}-\frac{\eta_{t}^{2}L}{2}\right)\KSD_{\H}^{2}(\P_{t}\Vert\Q)}{\sum_{t=1}^{T}\eta_{t}-\frac{\eta_{t}^{2}L}{2}}\leq\frac{\KL(\P_{1}\Vert\Q)}{\sum_{t=1}^{T}\eta_{t}-\frac{\eta_{t}^{2}L}{2}}.
\]
In particular, when $\eta_{t}=\eta_{\star},\forall t\in\left[T\right]$,
we have
\begin{align*}
\KSD_{\H}^{2}(\bar{\P}_{T}\Vert\Q) & \leq\frac{\KL(\P_{1}\Vert\Q)}{\left(\eta_{\star}-\frac{\eta_{\star}^{2}L}{2}\right)T}\overset{\eta_{\star}\leq\frac{1}{L}}{\leq}\frac{2\KL(\P_{1}\Vert\Q)}{\eta_{\star}T}\\
 & \leq\frac{2\left[L+2K_{1}\sqrt{2L\KL(\P_{1}\Vert\Q)}+8K_{1}^{2}\KL(\P_{1}\Vert\Q)\right]\KL(\P_{1}\Vert\Q)}{T}\\
 & \leq\frac{24K_{1}^{2}\KL^{2}(\P_{1}\Vert\Q)+3L\KL(\P_{1}\Vert\Q)}{T}.
\end{align*}
\end{proof}

\subsection{Full Version of Theorem \ref{thm:MF-NSVGD-rate} and Its Proof.}
\begin{thm}[Full version of Theorem \ref{thm:MF-NSVGD-rate}]
\label{thm:MF-NSVGD-rate-full}Under Assumption \ref{assu:MF-SVGD},
suppose the stepsize $\left\{ \eta_{t}\right\} _{t=1}^{T}$ satisfies
\[
\eta_{t}=\frac{\gamma_{t}}{\left\Vert \bg_{\Q}\left[\P_{t}\right]\right\Vert _{\H^{d}}},\gamma_{t}\leq\frac{1}{2K_{1}},\forall t\in\left[T\right],
\]
then Mean-Field SVGD (Algorithm \ref{alg:MF-SVGD}) guarantees that,
for $L=K_{0}^{2}\beta+2K_{1}^{2}$ defined in Lemma \ref{lem:descent},
\begin{eqnarray*}
\KSD_{\H}^{2}(\bar{\P}_{T}\Vert\Q)\leq\left(\frac{\KL(\P_{1}\Vert\Q)}{\sum_{t=1}^{T}\gamma_{t}}+\frac{\sum_{t=1}^{T}\gamma_{t}^{2}L}{2\sum_{t=1}^{T}\gamma_{t}}\right)^{2} & \text{where} & \bar{\P}_{T}\defeq\frac{\sum_{t=1}^{T}\gamma_{t}\P_{t}}{\sum_{t=1}^{T}\gamma_{t}}.
\end{eqnarray*}
In particular, when
\[
\gamma_{t}=\gamma_{\star}\defeq\min\left\{ \frac{1}{2K_{1}},\sqrt{\frac{2\KL(\P_{1}\Vert\Q)}{LT}}\right\} ,\forall t\in\left[T\right],
\]
we have
\[
\KSD_{\H}^{2}(\bar{\P}_{T}\Vert\Q)\leq\frac{8K_{1}^{2}\KL^{2}(\P_{1}\Vert\Q)}{T^{2}}+\frac{4L\KL(\P_{1}\Vert\Q)}{T}.
\]
\end{thm}
\begin{rem}
For the finite-particle implementation, one can approximate $\left\Vert \bg_{\Q}\left[\P_{t}\right]\right\Vert _{\H^{d}}$
by{\footnotesize 
\begin{align*}
 & \left\Vert \bg_{\Q}\left[\hat{\P}_{t}\right]\right\Vert _{\H^{d}}=\left\Vert \frac{1}{\num}\sum_{i=1}^{\num}K(\cdot,\bx_{i}(t))\nabla V(\bx_{i}(t))-\nabla_{2}K(\cdot,\bx_{i}(t))\right\Vert _{\H^{d}}\\
= & \frac{1}{\num}\sqrt{\sum_{i,j=1}^{\num}\left\langle K(\cdot,\bx_{i}(t))\nabla V(\bx_{i}(t))-\nabla_{2}K(\cdot,\bx_{i}(t)),K(\cdot,\bx_{j}(t))\nabla V(\bx_{j}(t))-\nabla_{2}K(\cdot,\bx_{j}(t))\right\rangle _{\H^{d}}}\\
= & \frac{1}{\num}\sqrt{\sum_{i,j=1}^{\num}A_{i,j}-B_{i,j}-C_{i,j}+D_{i,j}},
\end{align*}
}where
\begin{eqnarray*}
A_{i,j}\defeq K(\bx_{i}(t),\bx_{j}(t))\left\langle \nabla V(\bx_{i}(t)),\nabla V(\bx_{j}(t))\right\rangle , &  & B_{i,j}\defeq\left\langle \nabla V(\bx_{i}(t)),\nabla_{2}K(\bx_{i}(t),\bx_{j}(t))\right\rangle ,\\
C_{i,j}\defeq\left\langle \nabla V(\bx_{j}(t)),\nabla_{1}K(\bx_{i}(t),\bx_{j}(t))\right\rangle , &  & D_{i,j}\defeq\Tr\left(\nabla_{1}\nabla_{2}K(\bx_{i}(t),\bx_{j}(t))\right).
\end{eqnarray*}
\end{rem}
\begin{proof}
By (\ref{eq:MF-NSVGD-well-defined-1}), we have
\begin{align*}
\KL(\P_{t+1}\Vert\Q) & \leq\KL(\P_{t}\Vert\Q)-\gamma_{t}\left\Vert \bg_{\Q}\left[\P_{t}\right]\right\Vert _{\H^{d}}+\frac{\gamma_{t}^{2}L}{2}\\
 & =\KL(\P_{t}\Vert\Q)-\gamma_{t}\KSD_{\H}(\P_{t}\Vert\Q)+\frac{\gamma_{t}^{2}L}{2},
\end{align*}
which implies that
\[
\frac{\sum_{t=1}^{T}\gamma_{t}\KSD_{\H}(\P_{t}\Vert\Q)}{\sum_{t=1}^{T}\gamma_{t}}\leq\frac{\KL(\P_{1}\Vert\Q)}{\sum_{t=1}^{T}\gamma_{t}}+\frac{\sum_{t=1}^{T}\gamma_{t}^{2}L}{2\sum_{t=1}^{T}\gamma_{t}}\Rightarrow\KSD_{\H}^{2}(\bar{\P}_{T}\Vert\Q)\leq\left(\frac{\KL(\P_{1}\Vert\Q)}{\sum_{t=1}^{T}\gamma_{t}}+\frac{\sum_{t=1}^{T}\gamma_{t}^{2}L}{2\sum_{t=1}^{T}\gamma_{t}}\right)^{2}.
\]
In particular, when $\gamma_{t}=\gamma_{\star},\forall t\in\left[T\right]$,
we have
\[
\KSD_{\H}^{2}(\bar{\P}_{T}\Vert\Q)\leq\left(\frac{2K_{1}\KL(\P_{1}\Vert\Q)}{T}+\sqrt{\frac{2L\KL(\P_{1}\Vert\Q)}{T}}\right)^{2}\leq\frac{8K_{1}^{2}\KL^{2}(\P_{1}\Vert\Q)}{T^{2}}+\frac{4L\KL(\P_{1}\Vert\Q)}{T}.
\]
\end{proof}

\subsection{Convergence under Stein-log-Sobolev Inequality}

In this subsection, we show that Mean-Field SVGD converges in $\KL$
divergence under the Stein-log-Sobolev inequality \citep{JMLR:v24:20-602,carrillo2024stein}.
\begin{defn}[Stein-log-Sobolev inequality]
\label{def:SLSI}Given an RKHS $(\H,K,\R^{d})$ and two probability
measures $\P$ and $\Q$ on $\R^{d}$, we say that they together satisfy
the Stein-log-Sobolev Inequality (SLSI) if there exists $\mu>0$ such
that
\[
\KL(\P\Vert\Q)\leq\frac{\KSD_{\H}^{2}(\P\Vert\Q)}{2\mu}.
\]
\end{defn}
\begin{rem}
We omit the discussion of conditions ensuring the SLSI due to its
technical complexity, and refer interested readers to, for example,
\citet[Theorem 1.1]{carrillo2024stein} for details.
\end{rem}
\begin{thm}
\label{thm:MF-SVGD-SLSI-rate}Under Assumption \ref{assu:MF-SVGD}
and assuming that the SLSI (cf. Definition \ref{def:SLSI}) holds
for $\left\{ \left(\P_{t},\Q\right)\right\} _{t=1}^{T}$ with a common
$\mu>0$, suppose the stepsize $\left\{ \eta_{t}\right\} _{t=1}^{T}$
satisfies
\[
\eta_{t}\leq\min\left\{ \frac{2}{L},\frac{1}{2K_{1}\left[\sqrt{2L\KL(\P_{1}\Vert\Q)}+4K_{1}\KL(\P_{1}\Vert\Q)\right]}\right\} ,\forall t\in\left[T\right],
\]
where $L=K_{0}^{2}\beta+2K_{1}^{2}$ is defined in Lemma \ref{lem:descent},
then Mean-Field SVGD (Algorithm \ref{alg:MF-SVGD}) guarantees that
\[
\KL(\P_{T+1}\Vert\Q)\leq\exp\left(-2\mu\sum_{t=1}^{T}\eta_{t}-\frac{\eta_{t}^{2}L}{2}\right)\KL(\P_{1}\Vert\Q).
\]
In particular, when
\[
\eta_{t}=\eta_{\star}\defeq\min\left\{ \frac{1}{L},\frac{1}{2K_{1}\left[\sqrt{2L\KL(\P_{1}\Vert\Q)}+4K_{1}\KL(\P_{1}\Vert\Q)\right]}\right\} ,\forall t\in\left[T\right],
\]
we have
\[
\KL(\P_{T+1}\Vert\Q)\leq\exp\left(-\mu\eta_{\star}T\right)\KL(\P_{1}\Vert\Q).
\]
\end{thm}
\begin{proof}
By (\ref{eq:MF-SVGD-well-defined-1}), for all $t$ in $\left[T\right]$,
\[
\KL(\P_{t+1}\Vert\Q)\leq\KL(\P_{t}\Vert\Q)-\left(\eta_{t}-\frac{\eta_{t}^{2}L}{2}\right)\left\Vert \bg_{\Q}\left[\P_{t}\right]\right\Vert _{\H^{d}}^{2}=\KL(\P_{t}\Vert\Q)-\left(\eta_{t}-\frac{\eta_{t}^{2}L}{2}\right)\KSD_{\H}^{2}(\P_{t}\Vert\Q),
\]
which implies that, under SLSI (cf. Definition \ref{def:SLSI}),
\[
\KL(\P_{t+1}\Vert\Q)\leq\left[1-2\mu\left(\eta_{t}-\frac{\eta_{t}^{2}L}{2}\right)\right]\KL(\P_{t}\Vert\Q)\leq\exp\left(-2\mu\left(\eta_{t}-\frac{\eta_{t}^{2}L}{2}\right)\right)\KL(\P_{t}\Vert\Q).
\]
We unroll the recursion to obtain that
\[
\KL(\P_{T+1}\Vert\Q)\leq\exp\left(-2\mu\sum_{t=1}^{T}\eta_{t}-\frac{\eta_{t}^{2}L}{2}\right)\KL(\P_{1}\Vert\Q).
\]
In particular, when $\eta_{t}=\eta_{\star},\forall t\in\left[T\right]$,
we have
\[
\KL(\P_{T+1}\Vert\Q)\leq\exp\left(-2\mu\left(\eta_{\star}-\frac{\eta_{\star}^{2}L}{2}\right)T\right)\KL(\P_{1}\Vert\Q)\overset{\eta_{\star}\leq\frac{1}{L}}{\leq}\exp\left(-\mu\eta_{\star}T\right)\KL(\P_{1}\Vert\Q).
\]
\end{proof}

\subsection{Theoretical Analysis of Mean-Field SVGD\label{subsec:MF-SVGD-analysis}}

We provide the detailed theoretical analysis of Mean-Field SVGD in
this subsection. Our analysis consists of three main ingredients,
of which the first and third contain the main novel ideas.

\paragraph{First ingredient.}

We begin by highlighting a technical point that is often left implicit
in existing analyses \citep{NEURIPS2020_3202111c,pmlr-v162-salim22a,pmlr-v206-sun23d,fujisawa2025on}:
the well-posedness of the representation
\[
\bg_{\Q}\left[\P\right](\cdot)=\E_{\bx\sim\P}\left[K(\cdot,\bx)\nabla V(\bx)-\nabla_{2}K(\cdot,\bx)\right]
\]
used in Mean-Field SVGD (Algorithm \ref{alg:MF-SVGD}). In particular,
the formal representation alone does not guarantee that $\bg_{\Q}\left[\P\right]\in\H^{d}$.
As the starting point, we therefore need to first establish this well-posedness
rigorously under our assumptions. By Lemma \ref{lem:g_Q}, under Assumption
\ref{enu:MF-SVGD-kernel}, it suffices to verify $\E_{\bx\sim\P}\left[\left\Vert \nabla V(\bx)\right\Vert \right]<+\infty$. 

However, this integrability condition need not hold for an arbitrary
pair $(\P,V)$, or equivalently, $(\P,\Q)$. Our strategy is therefore
to control it through the KL divergence, which motivates one of our
main technical results, Lemma \ref{lem:upper-smooth-variation}, stated
previously in Appendix \ref{sec:general-lemmas}. Specifically, under
$\beta$-upper smooth $V$ (cf. Assumption \ref{enu:MF-SVGD-upper-smooth}),
Lemma \ref{lem:upper-smooth-variation} gives
\[
\E_{\bx\sim\P}\left[\left\Vert \nabla V(\bx)\right\Vert \right]\leq\sqrt{d\beta}+\sqrt{2\beta\KL(\P\Vert\Q)}.
\]
In other words, 
\[
\KL(\P\Vert\Q)<+\infty\Rightarrow\E_{\bx\sim\P}\left[\left\Vert \nabla V(\bx)\right\Vert \right]<+\infty\Rightarrow\bg_{\Q}\left[\P\right]\in\H^{d}.
\]

For readability, we state Lemma \ref{lem:variation} below as a simplified
version of Lemma \ref{lem:upper-smooth-variation}.
\begin{lem}
\label{lem:variation}Under Assumption \ref{enu:MF-SVGD-upper-smooth},
let $\P$ be a probability measure on $\R^{d}$ such that $\KL(\P\Vert\Q)<+\infty$,
then we have $\E_{\bx\sim\P}\left[\left\Vert \nabla V(\bx)\right\Vert \right]<+\infty$.
\end{lem}
\begin{proof}
See Lemma \ref{lem:upper-smooth-variation} for the quantitative version.
\end{proof}

Consequently, to establish that $\bg_{\Q}\left[\P_{t}\right]\in\H^{d}$
for all $t\in\left[T\right]$, it is enough to show $\KL(\P_{t}\Vert\Q)<+\infty,\forall t\in\left[T\right]$.

\paragraph{Second ingredient.}

Based on the above discussion, we next study how the $\KL$ divergence
changes under the pushforward map $\bI-\eta\bff$, where $\bff\in\H^{d}$.
Since SVGD is designed as an iterative descent method to decrease
the $\KL$ divergence, it is natural to expect the $\KL$ divergence
to decrease along the updates. To formalize this intuition, we establish
the following descent inequality, noting that related inequalities
have appeared in the literature:
\begin{lem}
\label{lem:descent}Under Assumptions \ref{enu:MF-SVGD-upper-smooth}
and \ref{enu:MF-SVGD-kernel}, let $\P$ be a probability measure
on $\R^{d}$ such that $\E_{\bx\sim\P}\left[\left\Vert \nabla V(\bx)\right\Vert \right]<+\infty$,
then for any $\bff\in\H^{d}$ and $\left|\eta\right|\leq\frac{1}{2K_{1}\left\Vert \bff\right\Vert _{\H^{d}}}$,
we have
\[
\KL((\bI-\eta\bff)_{\#}\P\Vert\Q)\leq\KL(\P\Vert\Q)-\eta\left\langle \bg_{\Q}\left[\P\right],\bff\right\rangle _{\H^{d}}+\frac{\eta^{2}L}{2}\left\Vert \bff\right\Vert _{\H^{d}}^{2},
\]
where $L\defeq K_{0}^{2}\beta+2K_{1}^{2}$.
\end{lem}
\begin{rem}
The condition $\left|\eta\right|\leq\frac{1}{2K_{1}\left\Vert \bff\right\Vert _{\H^{d}}}$
can be relaxed to $\left|\eta\right|\leq\frac{\alpha}{K_{1}\left\Vert \bff\right\Vert _{\H^{d}}}$
for $\alpha\in\left(0,1\right)$, under which $L$ will be changed
to $K_{0}^{2}\beta+\frac{K_{1}^{2}}{1-\alpha}$.
\end{rem}
\begin{proof}
We defer the proof to Appendix \ref{subsec:Proof-of-Lemma-descent}.
\end{proof}

Substituting $\P=\P_{t}$ and $\bff=\bg_{\Q}\left[\P_{t}\right]$
in Lemma \ref{lem:descent}, and assuming $\KL(\P_{t}\Vert\Q)<+\infty$,
we obtain
\[
\eta_{t}\leq\min\left\{ \frac{2}{L},\frac{1}{2K_{1}\left\Vert \bg_{\Q}\left[\P_{t}\right]\right\Vert _{\H^{d}}}\right\} \Rightarrow\KL(\P_{t+1}\Vert\Q)\leq\KL(\P_{t}\Vert\Q).
\]
Therefore, if $\KL(\P_{1}\Vert\Q)<+\infty$ (i.e., Assumption \ref{enu:MF-SVGD-initial}),
an induction gives $\KL(\P_{t+1}\Vert\Q)\leq\KL(\P_{t}\Vert\Q)\leq\mydots\leq\KL(\P_{1}\Vert\Q)<+\infty$,
implying that $\E_{\bx\sim\P_{t+1}}\left[\left\Vert \nabla V(\bx)\right\Vert \right]<+\infty$
and $\bg_{\Q}\left[\P_{t+1}\right]\in\H^{d}$. Hence, this argument
can be applied recursively to control the $\KL$ divergence along
the entire trajectory.

\paragraph{Third ingredient.}

The final barrier is to eliminate the dependence on $\left\Vert \bg_{\Q}\left[\P_{t}\right]\right\Vert _{\H^{d}}$
when using a nonadaptive stepsize. To this end, we establish the following
inequality in Lemma \ref{lem:KL-cocoercivity}, which, to the best
of our knowledge, is new. The proof of Lemma \ref{lem:KL-cocoercivity}
is inspired by the cocoercivity of smooth convex functions \citep{nesterov2013introductory}.
\begin{lem}
\label{lem:KL-cocoercivity}Under Assumptions \ref{enu:MF-SVGD-upper-smooth}
and \ref{enu:MF-SVGD-kernel}, suppose $\E_{\bx\sim\P}\left[\left\Vert \nabla V(\bx)\right\Vert \right]<+\infty$,
then we have
\[
\left\Vert \bg_{\Q}\left[\P\right]\right\Vert _{\H^{d}}\leq\sqrt{2L\KL(\P\Vert\Q)}+4K_{1}\KL(\P\Vert\Q),
\]
where $L=K_{0}^{2}\beta+2K_{1}^{2}$ is defined in Lemma \ref{lem:descent}.
\end{lem}
\begin{proof}
We defer the proof to Appendix \ref{subsec:Proof-of-Lemma-KL-cocoercivity}.
\end{proof}

Therefore, we know $\left\Vert \bg_{\Q}\left[\P_{t}\right]\right\Vert _{\H^{d}}\leq\sqrt{2L\KL(\P_{t}\Vert\Q)}+4K_{1}\KL(\P_{t}\Vert\Q)$,
which can be further upper bounded by $\mathrm{poly}(\KL(\P_{1}\Vert\Q))$
by our previous discussion.

\paragraph{Analysis for the nonadaptive stepsize.}

Combining the above three ingredients, we obtain the following key
lemma, which plays a central role in the proofs of Theorems \ref{thm:MF-SVGD-rate-full}
and \ref{thm:MF-SVGD-SLSI-rate}.
\begin{lem}
\label{lem:MF-SVGD-well-defined}Under Assumption \ref{assu:MF-SVGD},
suppose the stepsize $\left\{ \eta_{t}\right\} _{t=1}^{T}$ satisfies
\[
\eta_{t}\leq\min\left\{ \frac{2}{L},\frac{1}{2K_{1}\left[\sqrt{2L\KL(\P_{1}\Vert\Q)}+4K_{1}\KL(\P_{1}\Vert\Q)\right]}\right\} ,\forall t\in\left[T\right],
\]
where $L=K_{0}^{2}\beta+2K_{1}^{2}$ is defined in Lemma \ref{lem:descent},
then Mean-Field SVGD (Algorithm \ref{alg:MF-SVGD}) is well-defined
in the following sense:
\begin{enumerate}
\item $\bg_{\Q}\left[\P_{t}\right]\in\H^{d},\forall t\in\left[T\right]$
.
\item $\KL(\P_{t}\Vert\Q)<+\infty,\forall t\in\left[T+1\right]$.
\end{enumerate}
\end{lem}
\begin{proof}
We first note that $\KL(\P_{t}\Vert\Q)<+\infty\overset{\text{Lemma }\ref{lem:variation}}{\Rightarrow}\E_{\bx\sim\P_{t}}\left[\left\Vert \nabla V(\bx)\right\Vert \right]<+\infty$,
which further implies that $\bg_{\Q}\left[\P_{t}\right]\in\H^{d}$
by Lemma \ref{lem:g_Q}. Therefore, it suffices to prove only the
second point.

To do so, we use induction to prove the following proposition:
\begin{equation}
\KL(\P_{t}\Vert\Q)\leq\mydots\leq\KL(\P_{1}\Vert\Q)<+\infty,\forall t\in\left[T+1\right].\label{eq:MF-SVGD-well-defined-hypothesis}
\end{equation}
\begin{itemize}
\item When $t=1$, we have $\KL(\P_{1}\Vert\Q)<+\infty$ by Assumption \ref{enu:MF-SVGD-initial}.
\item Suppose (\ref{eq:MF-SVGD-well-defined-hypothesis}) holds for the
index $t$, where $t\in\left[T\right]$.
\item At time $t+1$, by the induction hypothesis, it suffices to prove
\[
\KL(\P_{t+1}\Vert\Q)\leq\KL(\P_{t}\Vert\Q).
\]
By the induction hypothesis, $\KL(\P_{t}\Vert\Q)\leq\KL(\P_{1}\Vert\Q)<+\infty$,
which implies that $\E_{\bx\sim\P_{t}}\left[\left\Vert \nabla V(\bx)\right\Vert \right]<+\infty$
and $\bg_{\Q}\left[\P_{t}\right]\in\H^{d}$ as mentioned above. Therefore,
\[
\left\Vert \bg_{\Q}\left[\P_{t}\right]\right\Vert _{\H^{d}}\overset{\text{Lemma }\ref{lem:KL-cocoercivity}}{\leq}\sqrt{2L\KL(\P_{t}\Vert\Q)}+4K_{1}\KL(\P_{t}\Vert\Q)\leq\sqrt{2L\KL(\P_{1}\Vert\Q)}+4K_{1}\KL(\P_{1}\Vert\Q).
\]
Next, by the condition on the stepsize, there is
\[
\eta_{t}\leq\frac{1}{2K_{1}\left[\sqrt{2L\KL(\P_{1}\Vert\Q)}+4K_{1}\KL(\P_{1}\Vert\Q)\right]}\leq\frac{1}{2K_{1}\left\Vert \bg_{\Q}\left[\P_{t}\right]\right\Vert _{\H^{d}}}.
\]
Thus,
\begin{align}
\KL(\P_{t+1}\Vert\Q) & =\KL((\bI-\eta_{t}\bg_{\Q}\left[\P_{t}\right])_{\#}\P_{t}\Vert\Q)\nonumber \\
 & \overset{\text{Lemma \ref{lem:descent}}}{\leq}\KL(\P_{t}\Vert\Q)-\left(\eta_{t}-\frac{\eta_{t}^{2}L}{2}\right)\left\Vert \bg_{\Q}\left[\P_{t}\right]\right\Vert _{\H^{d}}^{2}\leq\KL(\P_{t}\Vert\Q),\label{eq:MF-SVGD-well-defined-1}
\end{align}
where the last step is due to $\eta_{t}\leq\frac{2}{L}\Rightarrow\eta_{t}-\frac{\eta_{t}^{2}L}{2}\geq0$.
So we know (\ref{eq:MF-SVGD-well-defined-hypothesis}) holds for time
$t+1$.
\end{itemize}
By induction, we conclude the second point.
\end{proof}

\paragraph{Analysis for the adaptive stepsize.}

The analysis for the adaptive stepsize is relatively simpler, as we
only need the first two ingredients discussed above. Analogous to
Lemma \ref{lem:MF-SVGD-well-defined}, we establish the following
Lemma \ref{lem:MF-NSVGD-well-defined}, which plays a key role in
the proof of Theorem \ref{thm:MF-NSVGD-rate-full}.
\begin{lem}
\label{lem:MF-NSVGD-well-defined}Under Assumption \ref{assu:MF-SVGD},
suppose the stepsize $\left\{ \eta_{t}\right\} _{t=1}^{T}$ satisfies
\[
\eta_{t}=\frac{\gamma_{t}}{\left\Vert \bg_{\Q}\left[\P_{t}\right]\right\Vert _{\H^{d}}},\gamma_{t}\leq\frac{1}{2K_{1}},\forall t\in\left[T\right],
\]
then Mean-Field SVGD (Algorithm \ref{alg:MF-SVGD}) is well-defined
in the following sense:
\begin{enumerate}
\item $\bg_{\Q}\left[\P_{t}\right]\in\H^{d},\forall t\in\left[T\right]$
.
\item $\KL(\P_{t}\Vert\Q)<+\infty,\forall t\in\left[T+1\right]$.
\end{enumerate}
\end{lem}
\begin{proof}
As in the proof of Lemma \ref{lem:MF-SVGD-well-defined}, it suffices
to show that $\KL(\P_{t}\Vert\Q)<+\infty,\forall t\in\left[T+1\right]$.

To do so, we use induction to prove the following proposition:
\begin{equation}
\KL(\P_{t}\Vert\Q)<+\infty,\forall t\in\left[T+1\right].\label{eq:MF-NSVGD-well-defined-hypothesis}
\end{equation}
When $t=1$, $\KL(\P_{1}\Vert\Q)<+\infty$ holds due to Assumption
\ref{enu:MF-SVGD-initial}. Now, suppose (\ref{eq:MF-NSVGD-well-defined-hypothesis})
holds for the index $t$, where $t\in\left[T\right]$. Then, we have
$\E_{\bx\sim\P_{t}}\left[\left\Vert \nabla V(\bx)\right\Vert \right]<+\infty$
and $\bg_{\Q}\left[\P_{t}\right]\in\H^{d}$. At time $t+1$, by the
condition on the stepsize, there is
\[
\left|\eta_{t}\right|=\frac{\gamma_{t}}{\left\Vert \bg_{\Q}\left[\P_{t}\right]\right\Vert _{\H^{d}}}\leq\frac{1}{2K_{1}\left\Vert \bg_{\Q}\left[\P_{t}\right]\right\Vert _{\H^{d}}}.
\]
Thus,
\begin{equation}
\KL(\P_{t+1}\Vert\Q)=\KL\left(\left(\bI-\eta_{t}\bg_{\Q}\left[\P_{t}\right]\right)_{\#}\P_{t}\Vert\Q\right)\overset{\text{Lemma \ref{lem:descent}}}{\leq}\KL(\P_{t}\Vert\Q)-\gamma_{t}\left\Vert \bg_{\Q}\left[\P_{t}\right]\right\Vert _{\H^{d}}+\frac{\gamma_{t}^{2}L}{2}<+\infty.\label{eq:MF-NSVGD-well-defined-1}
\end{equation}
So, we know (\ref{eq:MF-NSVGD-well-defined-hypothesis}) holds for
time $t+1$. By induction, we conclude the second point.
\end{proof}

\subsubsection{Proof of Lemma \ref{lem:descent}\label{subsec:Proof-of-Lemma-descent}}

\begin{proof}
First, $\E_{\bx\sim\P}\left[\left\Vert \nabla V(\bx)\right\Vert \right]<+\infty$
implies that $\bg_{\Q}\left[\P\right]\in\H^{d}$ is well-defined by
Lemma \ref{lem:g_Q}. Moreover, w.l.o.g., we can assume $\KL(\P\Vert\Q)<+\infty$
(which also implies that $\P\ll\Q$); otherwise, the inequality holds
automatically.

Under Assumption \ref{enu:MF-SVGD-kernel}, by Lemma \ref{lem:RKHS-norm},
for any $\bff\in\H^{d}$ and $\bx\in\R^{d}$,
\begin{eqnarray}
\left\Vert \bff(\bx)\right\Vert \leq K_{0}\left\Vert \bff\right\Vert _{\H^{d}} & \text{and} & \left\Vert \bJ\left[\bff\right](\bx)\right\Vert _{\Fro}\leq K_{1}\left\Vert \bff\right\Vert _{\H^{d}}.\label{eq:descent-1}
\end{eqnarray}
Therefore, the condition $\left|\eta\right|\leq\frac{1}{2K_{1}\left\Vert \bff\right\Vert _{\H^{d}}}$
implies that
\begin{equation}
\left|\eta\right|\left\Vert \bJ\left[\bff\right](\bx)\right\Vert _{\op}\leq\left|\eta\right|\left\Vert \bJ\left[\bff\right](\bx)\right\Vert _{\Fro}\leq\frac{1}{2}<1,\forall\bx\in\R^{d},\label{eq:descent-2}
\end{equation}
which further indicates that $\left\Vert (\bI-\eta\bff)(\bx)-(\bI-\eta\bff)(\by)\right\Vert \geq\frac{1}{2}\left\Vert \bx-\by\right\Vert ,\forall\bx,\by\in\R^{d}$.

Therefore, by Lemma \ref{lem:KL-identity}, we have
\begin{align*}
 & \KL((\bI-\eta\bff)_{\#}\P\Vert\Q)-\KL(\P\Vert\Q)\\
= & \E_{\bx\sim\P}\left[-\log q(\bx-\eta\bff(\bx))+\log q(\bx)-\log\left|\det\left(\bI-\eta\bJ\left[\bff\right](\bx)\right)\right|\right]\\
\overset{(\ref{eq:obj})}{=} & \E_{\bx\sim\P}\left[V(\bx-\eta\bff(\bx))-V(\bx)-\log\left|\det\left(\bI-\eta\bJ\left[\bff\right](\bx)\right)\right|\right]\\
\overset{(a)}{\leq} & \E_{\bx\sim\P}\left[-\eta\left\langle \nabla V(\bx),\bff(\bx)\right\rangle +\frac{\eta^{2}\beta}{2}\left\Vert \bff(\bx)\right\Vert ^{2}-\log\left|\det\left(\bI-\eta\bJ\left[\bff\right](\bx)\right)\right|\right]\\
\overset{(b)}{\leq} & \E_{\bx\sim\P}\left[-\eta\left\langle \nabla V(\bx),\bff(\bx)\right\rangle +\frac{\eta^{2}\beta}{2}\left\Vert \bff(\bx)\right\Vert ^{2}+\eta\Tr\left(\bJ\left[\bff\right](\bx)\right)+\eta^{2}\left\Vert \bJ\left[\bff\right](\bx)\right\Vert _{\mathrm{F}}^{2}\right]\\
\overset{(c)}{=} & -\eta\left\langle \bg_{\Q}\left[\P\right],\bff\right\rangle +\eta^{2}\E_{\bx\sim\P}\left[\frac{\beta}{2}\left\Vert \bff(\bx)\right\Vert ^{2}+\left\Vert \bJ\left[\bff\right](\bx)\right\Vert _{\mathrm{F}}^{2}\right]\\
\overset{(\ref{eq:descent-1})}{\leq} & -\eta\left\langle \bg_{\Q}\left[\P\right],\bff\right\rangle +\frac{\eta^{2}\left(K_{0}^{2}\beta+2K_{1}^{2}\right)}{2}\left\Vert \bff\right\Vert _{\H^{d}}^{2}=-\eta\left\langle \bg_{\Q}\left[\P\right],\bff\right\rangle +\frac{\eta^{2}L}{2}\left\Vert \bff\right\Vert _{\H^{d}}^{2},
\end{align*}
where $(a)$ is due to $\beta$-upper smoothness of $V$ (cf. Assumption
\ref{enu:MF-SVGD-upper-smooth}), $(b)$ is by, for $\boldsymbol{A}(\bx)\defeq\eta\bJ\left[\bff\right](\bx)$
(note that $\left\Vert \boldsymbol{A}(\bx)\right\Vert _{\op}\overset{(\ref{eq:descent-2})}{\leq}\frac{1}{2},\forall\bx\in\R^{d}$),
\[
-\log\left|\det\left(\bI-\boldsymbol{A}(\bx)\right)\right|\overset{\text{Lemma }\ref{lem:matrix-ineq}}{\leq}\Tr(\boldsymbol{A}(\bx))+\frac{\left\Vert \boldsymbol{A}(\bx)\right\Vert _{\mathrm{F}}^{2}}{2(1-\left\Vert \boldsymbol{A}(\bx)\right\Vert _{\op})}\leq\Tr(\boldsymbol{A}(\bx))+\left\Vert \boldsymbol{A}(\bx)\right\Vert _{\mathrm{F}}^{2},\forall\bx\in\R^{d},
\]
and $(c)$ follows from
\begin{align*}
-\eta\left\langle \nabla V(\bx),\bff(\bx)\right\rangle +\eta\Tr\left(\bJ\left[\bff\right](\bx)\right) & =\eta\left(\left\langle \nabla\log q(\bx),\bff(\bx)\right\rangle +\left\langle \nabla,\bff(\bx)\right\rangle \right)=\eta\T_{\Q}\left[\bff\right](\bx)\\
\Rightarrow\E_{\bx\sim\P}\left[-\eta\left\langle \nabla V(\bx),\bff(\bx)\right\rangle +\eta\Tr\left(\bJ\left[\bff\right](\bx)\right)\right] & =\eta\E_{\bx\sim\P}\left[\T_{\Q}\left[\bff\right](\bx)\right]\overset{\text{Lemma }\ref{lem:g_Q}}{=}-\eta\left\langle \bg_{\Q}\left[\P\right],\bff\right\rangle _{\H^{d}}.
\end{align*}
\end{proof}

\subsubsection{Proof of Lemma \ref{lem:KL-cocoercivity}\label{subsec:Proof-of-Lemma-KL-cocoercivity}}

\begin{proof}
First, $\E_{\bx\sim\P}\left[\left\Vert \nabla V(\bx)\right\Vert \right]<+\infty$
implies that $\bg_{\Q}\left[\P\right]\in\H^{d}$ is well-defined by
Lemma \ref{lem:g_Q}. Moreover, w.l.o.g., we can assume $\KL(\P\Vert\Q)<+\infty$
(which also implies that $\P\ll\Q$); otherwise, the inequality holds
automatically.

By Lemma \ref{lem:descent}, for any $\left\Vert \bff\right\Vert _{\H^{d}}\leq\frac{1}{2K_{1}}$,
\[
0\leq\KL((\bI-\bff)_{\#}\P\Vert\Q)\leq\KL(\P\Vert\Q)-\left\langle \bg_{\Q}\left[\P\right],\bff\right\rangle _{\H^{d}}+\frac{L}{2}\left\Vert \bff\right\Vert _{\H^{d}}^{2}.
\]
Now, we take $\bff=\frac{\bg_{\Q}\left[\P\right]}{L+2K_{1}\left\Vert \bg_{\Q}\left[\P\right]\right\Vert _{\H^{d}}}$
in the above inequality to have
\begin{align*}
0 & \leq\KL(\P\Vert\Q)-\frac{\left\Vert \bg_{\Q}\left[\P\right]\right\Vert _{\H^{d}}^{2}}{L+2K_{1}\left\Vert \bg_{\Q}\left[\P\right]\right\Vert _{\H^{d}}}+\frac{L\left\Vert \bg_{\Q}\left[\P\right]\right\Vert _{\H^{d}}^{2}}{2\left(L+2K_{1}\left\Vert \bg_{\Q}\left[\P\right]\right\Vert _{\H^{d}}\right)^{2}}\\
 & \leq\KL(\P\Vert\Q)-\frac{\left\Vert \bg_{\Q}\left[\P\right]\right\Vert _{\H^{d}}^{2}}{L+2K_{1}\left\Vert \bg_{\Q}\left[\P\right]\right\Vert _{\H^{d}}}+\frac{\left\Vert \bg_{\Q}\left[\P\right]\right\Vert _{\H^{d}}^{2}}{2\left(L+2K_{1}\left\Vert \bg_{\Q}\left[\P\right]\right\Vert _{\H^{d}}\right)}\\
 & =\KL(\P\Vert\Q)-\frac{\left\Vert \bg_{\Q}\left[\P\right]\right\Vert _{\H^{d}}^{2}}{2\left(L+2K_{1}\left\Vert \bg_{\Q}\left[\P\right]\right\Vert _{\H^{d}}\right)}.
\end{align*}
Rearrange terms to obtain that
\[
\left\Vert \bg_{\Q}\left[\P\right]\right\Vert _{\H^{d}}^{2}-4K_{1}\KL(\P\Vert\Q)\left\Vert \bg_{\Q}\left[\P\right]\right\Vert _{\H^{d}}-2L\KL(\P\Vert\Q)\leq0,
\]
which implies that
\begin{align*}
\left\Vert \bg_{\Q}\left[\P\right]\right\Vert _{\H^{d}} & \leq\frac{4K_{1}\KL(\P\Vert\Q)+\sqrt{16K_{1}^{2}\KL^{2}(\P\Vert\Q)+8L\KL(\P\Vert\Q)}}{2}\\
 & \leq\sqrt{2L\KL(\P\Vert\Q)}+4K_{1}\KL(\P\Vert\Q).
\end{align*}
\end{proof}

\section{Missing Proofs for Finite-Particle SVGD\label{sec:FP-SVGD-proofs}}

\subsection{Full Version of Theorem \ref{thm:FP-SVGD-better-rate} and Its Proof.}
\begin{thm}[Full version of Theorem \ref{thm:FP-SVGD-better-rate}]
\label{thm:FP-SVGD-better-rate-full}Under Assumption \ref{assu:FP-SVGD}
(with Assumption \ref{enu:FP-SVGD-optional}), suppose the stepsize
$\left\{ \eta_{t}\right\} _{t=1}^{T}$ satisfies
\[
\eta_{t}\leq\frac{1}{2\sqrt{5K_{0}^{4}\beta^{2}+5K_{1}^{4}+5K_{2}^{2}+20\num K_{0}^{2}K_{1}^{2}\beta\left(V^{\star}-V_{\star}\right)+10\num K_{0}^{2}K_{1}^{4}\beta\sum_{s=1}^{t-1}\eta_{s}}},\forall t\in\left[T\right],
\]
then Finite-Particle SVGD (Algorithm \ref{alg:FP-SVGD}) guarantees
that
\begin{align*}
 & \E_{\stack{\bx}(1)}\left[\KSD_{\H}^{2}\left(\frac{\sum_{t=1}^{T}\eta_{t}\hat{\P}_{t}}{\sum_{t=1}^{T}\eta_{t}}\Big\Vert\Q\right)\right]\\
\leq & \frac{2C_{\KL}d}{\sum_{t=1}^{T}\eta_{t}}+\frac{2C_{\star}d}{\num}+\frac{12\sum_{t=1}^{T}\eta_{t}^{2}\left(dK_{0}^{4}\beta^{2}+K_{2}^{2}+2K_{0}^{2}K_{1}^{2}\beta(V^{\star}-V_{\star})+K_{0}^{2}K_{1}^{4}\beta\sum_{s=1}^{t-1}\eta_{s}\right)}{\num\sum_{t=1}^{T}\eta_{t}}.
\end{align*}
In particular, when
\begin{align}
\eta_{t}=\eta_{\star}\defeq\min & \left\{ \frac{1}{4\sqrt{5K_{0}^{4}\beta^{2}+5K_{1}^{4}+5K_{2}^{2}+20K_{0}^{2}K_{1}^{2}\beta\left(V^{\star}-V_{\star}\right)\num}},\frac{1}{2\sqrt[3]{20K_{0}^{2}K_{1}^{4}\beta\num T}},\right.\nonumber \\
 & \left.\sqrt{\frac{C_{\KL}d\num}{\left(dK_{0}^{4}\beta^{2}+K_{2}^{2}+2K_{0}^{2}K_{1}^{2}\beta(V^{\star}-V_{\star})\right)T}},\sqrt[3]{\frac{C_{\KL}d\num}{K_{0}^{2}K_{1}^{4}\beta T^{2}}}\right\} ,\forall t\in\left[T\right],\label{eq:FP-SVGD-better-rate-stepsize}
\end{align}
we have
\begin{align*}
 & \E_{\stack{\bx}(1)}\left[\KSD_{\H}^{2}\left(\frac{\sum_{t=1}^{T}\hat{\P}_{t}}{T}\Big\Vert\Q\right)\right]\\
\lesssim & \frac{C_{\KL}d\sqrt{K_{0}^{4}\beta^{2}+K_{1}^{4}+K_{2}^{2}+K_{0}^{2}K_{1}^{2}\beta\left(V^{\star}-V_{\star}\right)\num}}{T}+\frac{C_{\KL}d\sqrt[3]{K_{0}^{2}K_{1}^{4}\beta\num}}{T^{\frac{2}{3}}}\\
 & +\sqrt{\frac{C_{\KL}d\left(dK_{0}^{4}\beta^{2}+K_{2}^{2}+K_{0}^{2}K_{1}^{2}\beta(V^{\star}-V_{\star})\right)}{\num T}}+\sqrt[3]{\frac{C_{\KL}^{2}d^{2}K_{0}^{2}K_{1}^{4}\beta}{\num T}}+\frac{C_{\star}d}{\num}.
\end{align*}
\end{thm}
\begin{rem}
To recover Theorem \ref{thm:FP-SVGD-better-rate}, we take $T=\num^{2}$
to obtain the $\O(1/\num)$ rate.
\end{rem}
\begin{proof}
We recall that $\hat{\P}_{t}=\frac{1}{\num}\sum_{i=1}^{\num}\delta_{\bx_{i}(t)}$
and $\bg_{\Q}\left[\P\right](\cdot)=\E_{\bx\sim\P}\left[K(\cdot,\bx)\nabla V(\bx)-\nabla_{2}K(\cdot,\bx)\right]$,
and use the following equation to have
\begin{align*}
\E_{\stack{\bx}\sim\stack{\P}_{t}}\left[\left\Vert \bg_{\Q}(\cdot,\stack{\bx})\right\Vert _{\H^{d}}^{2}\right] & =\E_{\stack{\bx}(1)}\left[\left\Vert \bg_{\Q}(\cdot,\stack{\bx}(t))\right\Vert _{\H^{d}}^{2}\right]\overset{(\ref{eq:FP-SVGD-g-def})}{=}\E_{\stack{\bx}(1)}\left[\left\Vert \bg_{\Q}\left[\hat{\P}_{t}\right]\right\Vert _{\H^{d}}^{2}\right]\\
 & \overset{\text{Lemma }\ref{lem:g_Q}}{=}\E_{\stack{\bx}(1)}\left[\KSD_{\H}^{2}(\hat{\P}_{t}\Vert\Q)\right].
\end{align*}
Therefore, by Lemma \ref{lem:FP-SVGD-descent}, for any $t\in\left[T\right]$,
\begin{align*}
\KL(\stack{\P}_{t+1}\Vert\Q^{\otimes\num})\leq & \KL(\stack{\P}_{t}\Vert\Q^{\otimes\num})-\frac{\eta_{t}\num}{2}\E_{\stack{\bx}(1)}\left[\KSD_{\H}^{2}(\hat{\P}_{t}\Vert\Q)\right]+\eta_{t}\E_{\stack{\bx}\sim\stack{\P}_{t}}\left[\sum_{i=1}^{\num}\left\langle \nabla_{2,\bx_{i}},\bg_{\Q}(\bx_{i},\stack{\bx})\right\rangle \right]\\
 & +\eta_{t}^{2}\left(6dK_{0}^{4}\beta^{2}+6K_{2}^{2}+12K_{0}^{2}K_{1}^{2}\beta(V^{\star}-V_{\star})+6K_{0}^{2}K_{1}^{4}\beta\sum_{s=1}^{t-1}\eta_{s}\right)\\
\overset{\text{Lemma }\ref{lem:FP-SVGD-g-prop}}{\leq} & \KL(\stack{\P}_{t}\Vert\Q^{\otimes\num})-\frac{\eta_{t}\num}{2}\E_{\stack{\bx}(1)}\left[\KSD_{\H}^{2}(\hat{\P}_{t}\Vert\Q)\right]+\eta_{t}C_{\star}d\\
 & +\eta_{t}^{2}\left(6dK_{0}^{4}\beta^{2}+6K_{2}^{2}+12K_{0}^{2}K_{1}^{2}\beta(V^{\star}-V_{\star})+6K_{0}^{2}K_{1}^{4}\beta\sum_{s=1}^{t-1}\eta_{s}\right).
\end{align*}
Sum the above inequality over $t=1$ to $T$, rearrange terms, drop
the nonnegative term $\KL(\stack{\P}_{T+1}\Vert\Q^{\otimes\num})$,
divide both sides by $\sum_{t=1}^{T}\frac{\eta_{t}\num}{2}$, and
use the convexity of $\P\mapsto\KSD_{\H}^{2}(\P\Vert\Q)$ to have
\begin{align*}
 & \E_{\stack{\bx}(1)}\left[\KSD_{\H}^{2}\left(\frac{\sum_{t=1}^{T}\eta_{t}\hat{\P}_{t}}{\sum_{t=1}^{T}\eta_{t}}\Big\Vert\Q\right)\right]\leq\frac{\sum_{t=1}^{T}\eta_{t}\E_{\stack{\bx}(1)}\left[\KSD_{\H}^{2}(\hat{\P}_{t}\Vert\Q)\right]}{\sum_{t=1}^{T}\eta_{t}}\\
\leq & \frac{2\KL(\stack{\P}_{1}\Vert\Q^{\otimes\num})}{\num\sum_{t=1}^{T}\eta_{t}}+\frac{2C_{\star}d}{\num}+\frac{12\sum_{t=1}^{T}\eta_{t}^{2}\left(dK_{0}^{4}\beta^{2}+K_{2}^{2}+2K_{0}^{2}K_{1}^{2}\beta(V^{\star}-V_{\star})+K_{0}^{2}K_{1}^{4}\beta\sum_{s=1}^{t-1}\eta_{s}\right)}{\num\sum_{t=1}^{T}\eta_{t}}\\
\leq & \frac{2C_{\KL}d}{\sum_{t=1}^{T}\eta_{t}}+\frac{2C_{\star}d}{\num}+\frac{12\sum_{t=1}^{T}\eta_{t}^{2}\left(dK_{0}^{4}\beta^{2}+K_{2}^{2}+2K_{0}^{2}K_{1}^{2}\beta(V^{\star}-V_{\star})+K_{0}^{2}K_{1}^{4}\beta\sum_{s=1}^{t-1}\eta_{s}\right)}{\num\sum_{t=1}^{T}\eta_{t}},
\end{align*}
where the last step is by $\KL(\stack{\P}_{1}\Vert\Q^{\otimes\num})\overset{\text{Assumption }\ref{enu:FP-SVGD-initial}}{\leq}C_{\KL}d\num$.

Now, suppose $\eta_{t}=\eta_{\star},\forall t\in\left[T\right]$ for
some $\eta_{\star}>0$ , we can simplify the bound into
\begin{align*}
 & \E_{\stack{\bx}(1)}\left[\KSD_{\H}^{2}\left(\frac{\sum_{t=1}^{T}\hat{\P}_{t}}{T}\Big\Vert\Q\right)\right]\\
\leq & \frac{2C_{\KL}d}{\eta_{\star}T}+\frac{2C_{\star}d}{\num}+\frac{12\left(dK_{0}^{4}\beta^{2}+K_{2}^{2}+2K_{0}^{2}K_{1}^{2}\beta(V^{\star}-V_{\star})\right)\eta_{\star}}{\num}+\frac{6K_{0}^{2}K_{1}^{4}\beta\eta_{\star}^{2}T}{\num}.
\end{align*}
In particular, when $\eta_{\star}$ equals (\ref{eq:FP-SVGD-better-rate-stepsize}),
we have
\begin{align*}
 & \E_{\stack{\bx}(1)}\left[\KSD_{\H}^{2}\left(\frac{\sum_{t=1}^{T}\hat{\P}_{t}}{T}\Big\Vert\Q\right)\right]\\
\lesssim & \frac{C_{\KL}d\sqrt{K_{0}^{4}\beta^{2}+K_{1}^{4}+K_{2}^{2}+K_{0}^{2}K_{1}^{2}\beta\left(V^{\star}-V_{\star}\right)\num}}{T}+\frac{C_{\KL}d\sqrt[3]{K_{0}^{2}K_{1}^{4}\beta\num}}{T^{\frac{2}{3}}}\\
 & +\sqrt{\frac{C_{\KL}d\left(dK_{0}^{4}\beta^{2}+K_{2}^{2}+K_{0}^{2}K_{1}^{2}\beta(V^{\star}-V_{\star})\right)}{\num T}}+\sqrt[3]{\frac{C_{\KL}^{2}d^{2}K_{0}^{2}K_{1}^{4}\beta}{\num T}}+\frac{C_{\star}d}{\num}.
\end{align*}
\end{proof}

\subsection{Full Version of Theorem \ref{thm:FP-SVGD-worse-rate} and Its Proof.}
\begin{thm}[Full version of Theorem \ref{thm:FP-SVGD-worse-rate}]
\label{thm:FP-SVGD-worse-rate-full}Under Assumption \ref{assu:FP-SVGD}
(without Assumption \ref{enu:FP-SVGD-optional}), suppose the stepsize
$\left\{ \eta_{t}\right\} _{t=1}^{T}$ satisfies
\[
\eta_{t}\leq\frac{1}{2\sqrt{5K_{0}^{4}\beta^{2}+5K_{1}^{4}+5K_{2}^{2}+20\num K_{0}^{2}K_{1}^{2}\beta\left(V^{\star}-V_{\star}\right)+10\num K_{0}^{2}K_{1}^{4}\beta\sum_{s=1}^{t-1}\eta_{s}}},\forall t\in\left[T\right],
\]
then Finite-Particle SVGD (Algorithm \ref{alg:FP-SVGD}) guarantees
that
\begin{align*}
 & \E_{\stack{\bx}(1)}\left[\KSD_{\H}^{2}\left(\frac{\sum_{t=1}^{T}\eta_{t}\hat{\P}_{t}}{\sum_{t=1}^{T}\eta_{t}}\Big\Vert\Q\right)\right]\\
\leq & \frac{2C_{\KL}d}{\sum_{t=1}^{T}\eta_{t}}+\frac{2(K_{0}K_{1}\sqrt{2\beta(V^{\star}-V_{\star})}+dK_{0}^{2}\beta+\sqrt{d}K_{2})}{\num}+\frac{2K_{0}K_{1}^{2}\sqrt{\beta}\sum_{t=1}^{T}\eta_{t}\sqrt{\sum_{s=1}^{t-1}\eta_{s}}}{\num\sum_{t=1}^{T}\eta_{t}}\\
 & +\frac{12\sum_{t=1}^{T}\eta_{t}^{2}\left(dK_{0}^{4}\beta^{2}+K_{2}^{2}+2K_{0}^{2}K_{1}^{2}\beta(V^{\star}-V_{\star})+K_{0}^{2}K_{1}^{4}\beta\sum_{s=1}^{t-1}\eta_{s}\right)}{\num\sum_{t=1}^{T}\eta_{t}}.
\end{align*}
In particular, when
\begin{align}
\eta_{t}=\eta_{\star}\defeq\min & \left\{ \frac{1}{4\sqrt{5K_{0}^{4}\beta^{2}+5K_{1}^{4}+5K_{2}^{2}+20K_{0}^{2}K_{1}^{2}\beta\left(V^{\star}-V_{\star}\right)\num}},\frac{1}{2\sqrt[3]{20K_{0}^{2}K_{1}^{4}\beta\num T}},\right.\nonumber \\
 & \left.\sqrt{\frac{C_{\KL}d\num}{\left(dK_{0}^{4}\beta^{2}+K_{2}^{2}+2K_{0}^{2}K_{1}^{2}\beta(V^{\star}-V_{\star})\right)T}},\sqrt[3]{\frac{C_{\KL}d\num}{K_{0}^{2}K_{1}^{4}\beta T^{2}}},\sqrt[3]{\frac{C_{\KL}^{2}d^{2}\num^{2}}{K_{0}^{2}K_{1}^{4}\beta T^{3}}}\right\} ,\forall t\in\left[T\right],\label{eq:FP-SVGD-worse-rate-full-stepsize}
\end{align}
we have
\begin{align*}
 & \E_{\stack{\bx}(1)}\left[\KSD_{\H}^{2}\left(\frac{\sum_{t=1}^{T}\hat{\P}_{t}}{T}\Big\Vert\Q\right)\right]\\
\lesssim & \frac{C_{\KL}d\sqrt{K_{0}^{4}\beta^{2}+K_{1}^{4}+K_{2}^{2}+K_{0}^{2}K_{1}^{2}\beta\left(V^{\star}-V_{\star}\right)\num}}{T}+\frac{C_{\KL}d\sqrt[3]{K_{0}^{2}K_{1}^{4}\beta\num}}{T^{\frac{2}{3}}}\\
 & +\sqrt{\frac{C_{\KL}d\left(dK_{0}^{4}\beta^{2}+K_{2}^{2}+K_{0}^{2}K_{1}^{2}\beta(V^{\star}-V_{\star})\right)}{\num T}}+\sqrt[3]{\frac{C_{\KL}^{2}d^{2}K_{0}^{2}K_{1}^{4}\beta}{\num T}}\\
 & +\frac{K_{0}K_{1}\sqrt{\beta(V^{\star}-V_{\star})}+dK_{0}^{2}\beta+\sqrt{d}K_{2}}{\num}+\frac{\sqrt[3]{C_{\KL}dK_{0}^{2}K_{1}^{4}\beta}}{\num^{\frac{2}{3}}}.
\end{align*}
\end{thm}
\begin{rem}
To recover Theorem \ref{thm:FP-SVGD-worse-rate}, we take $T=\num^{\frac{3}{2}}$
to obtain the $\O(1/\num^{\frac{2}{3}})$ rate.
\end{rem}
\begin{proof}
We recall that $\hat{\P}_{t}=\frac{1}{\num}\sum_{i=1}^{\num}\delta_{\bx_{i}(t)}$
and $\bg_{\Q}\left[\P\right](\cdot)=\E_{\bx\sim\P}\left[K(\cdot,\bx)\nabla V(\bx)-\nabla_{2}K(\cdot,\bx)\right]$,
and use the following equation to have
\begin{align*}
\E_{\stack{\bx}\sim\stack{\P}_{t}}\left[\left\Vert \bg_{\Q}(\cdot,\stack{\bx})\right\Vert _{\H^{d}}^{2}\right] & =\E_{\stack{\bx}(1)}\left[\left\Vert \bg_{\Q}(\cdot,\stack{\bx}(t))\right\Vert _{\H^{d}}^{2}\right]\overset{(\ref{eq:FP-SVGD-g-def})}{=}\E_{\stack{\bx}(1)}\left[\left\Vert \bg_{\Q}\left[\hat{\P}_{t}\right]\right\Vert _{\H^{d}}^{2}\right]\\
 & \overset{\text{Lemma }\ref{lem:g_Q}}{=}\E_{\stack{\bx}(1)}\left[\KSD_{\H}^{2}(\hat{\P}_{t}\Vert\Q)\right].
\end{align*}
Therefore, by Lemma \ref{lem:FP-SVGD-descent}, for any $t\in\left[T\right]$,
\begin{align*}
\KL(\stack{\P}_{t+1}\Vert\Q^{\otimes\num})\leq & \KL(\stack{\P}_{t}\Vert\Q^{\otimes\num})-\frac{\eta_{t}\num}{2}\E_{\stack{\bx}(1)}\left[\KSD_{\H}^{2}(\hat{\P}_{t}\Vert\Q)\right]+\eta_{t}\E_{\stack{\bx}\sim\stack{\P}_{t}}\left[\sum_{i=1}^{\num}\left\langle \nabla_{2,\bx_{i}},\bg_{\Q}(\bx_{i},\stack{\bx})\right\rangle \right]\\
 & +\eta_{t}^{2}\left(6dK_{0}^{4}\beta^{2}+6K_{2}^{2}+12K_{0}^{2}K_{1}^{2}\beta(V^{\star}-V_{\star})+6K_{0}^{2}K_{1}^{4}\beta\sum_{s=1}^{t-1}\eta_{s}\right).
\end{align*}
Note that
\[
\sum_{i=1}^{\num}\left\langle \nabla_{2,\bx_{i}},\bg_{\Q}(\bx_{i},\stack{\bx})\right\rangle \overset{\text{Lemma }\ref{lem:FP-SVGD-g-prop}}{\leq}K_{0}K_{1}\sqrt{\frac{2\beta}{N}\sum_{i=1}^{\num}V(\bx_{i})-V_{\star}}+dK_{0}^{2}\beta+\sqrt{d}K_{2}
\]
and
\[
\frac{1}{\num}\sum_{i=1}^{\num}V(\bx_{i})-V_{\star}\overset{(\ref{eq:FP-SVGD-descent-1})}{\leq}V^{\star}-V_{\star}+\frac{K_{1}^{2}}{2}\sum_{s=1}^{t-1}\eta_{s},\enspace\stack{\P}_{t}\text{-almost surely.}
\]
Therefore,
\begin{align*}
\KL(\stack{\P}_{t+1}\Vert\Q^{\otimes\num})\leq & \KL(\stack{\P}_{t}\Vert\Q^{\otimes\num})-\frac{\eta_{t}\num}{2}\E_{\stack{\bx}(1)}\left[\KSD_{\H}^{2}(\hat{\P}_{t}\Vert\Q)\right]\\
 & +\eta_{t}\left(K_{0}K_{1}\sqrt{2\beta\left(V^{\star}-V_{\star}+\frac{K_{1}^{2}}{2}\sum_{s=1}^{t-1}\eta_{s}\right)}+dK_{0}^{2}\beta+\sqrt{d}K_{2}\right)\\
 & +\eta_{t}^{2}\left(6dK_{0}^{4}\beta^{2}+6K_{2}^{2}+12K_{0}^{2}K_{1}^{2}\beta(V^{\star}-V_{\star})+6K_{0}^{2}K_{1}^{4}\beta\sum_{s=1}^{t-1}\eta_{s}\right).
\end{align*}
Sum the above inequality over $t=1$ to $T$, rearrange terms, drop
the nonnegative term $\KL(\stack{\P}_{T+1}\Vert\Q^{\otimes\num})$,
divide both sides by $\sum_{t=1}^{T}\frac{\eta_{t}\num}{2}$, and
use the convexity of $\P\mapsto\KSD_{\H}^{2}(\P\Vert\Q)$ to have
\begin{align*}
 & \E_{\stack{\bx}(1)}\left[\KSD_{\H}^{2}\left(\frac{\sum_{t=1}^{T}\eta_{t}\hat{\P}_{t}}{\sum_{t=1}^{T}\eta_{t}}\Big\Vert\Q\right)\right]\leq\frac{\sum_{t=1}^{T}\eta_{t}\E_{\stack{\bx}(1)}\left[\KSD_{\H}^{2}(\hat{\P}_{t}\Vert\Q)\right]}{\sum_{t=1}^{T}\eta_{t}}\\
\leq & \frac{2\KL(\stack{\P}_{1}\Vert\Q^{\otimes\num})}{\num\sum_{t=1}^{T}\eta_{t}}+\frac{2(K_{0}K_{1}\sqrt{2\beta(V^{\star}-V_{\star})}+dK_{0}^{2}\beta+\sqrt{d}K_{2})}{\num}+\frac{2K_{0}K_{1}^{2}\sqrt{\beta}\sum_{t=1}^{T}\eta_{t}\sqrt{\sum_{s=1}^{t-1}\eta_{s}}}{\num\sum_{t=1}^{T}\eta_{t}}\\
 & +\frac{12\sum_{t=1}^{T}\eta_{t}^{2}\left(dK_{0}^{4}\beta^{2}+K_{2}^{2}+2K_{0}^{2}K_{1}^{2}\beta(V^{\star}-V_{\star})+K_{0}^{2}K_{1}^{4}\beta\sum_{s=1}^{t-1}\eta_{s}\right)}{\num\sum_{t=1}^{T}\eta_{t}}\\
\leq & \frac{2C_{\KL}d}{\sum_{t=1}^{T}\eta_{t}}+\frac{2(K_{0}K_{1}\sqrt{2\beta(V^{\star}-V_{\star})}+dK_{0}^{2}\beta+\sqrt{d}K_{2})}{\num}+\frac{2K_{0}K_{1}^{2}\sqrt{\beta}\sum_{t=1}^{T}\eta_{t}\sqrt{\sum_{s=1}^{t-1}\eta_{s}}}{\num\sum_{t=1}^{T}\eta_{t}}\\
 & +\frac{12\sum_{t=1}^{T}\eta_{t}^{2}\left(dK_{0}^{4}\beta^{2}+K_{2}^{2}+2K_{0}^{2}K_{1}^{2}\beta(V^{\star}-V_{\star})+K_{0}^{2}K_{1}^{4}\beta\sum_{s=1}^{t-1}\eta_{s}\right)}{\num\sum_{t=1}^{T}\eta_{t}},
\end{align*}
where the last step is by $\KL(\stack{\P}_{1}\Vert\Q^{\otimes\num})\overset{\text{Assumption }\ref{enu:FP-SVGD-initial}}{\leq}C_{\KL}d\num$.

Now, suppose $\eta_{t}=\eta_{\star},\forall t\in\left[T\right]$ for
some $\eta_{\star}>0$ , we can simplify the bound into
\begin{align*}
 & \E_{\stack{\bx}(1)}\left[\KSD_{\H}^{2}\left(\frac{\sum_{t=1}^{T}\hat{\P}_{t}}{T}\Big\Vert\Q\right)\right]\\
\leq & \frac{2C_{\KL}d}{\eta_{\star}T}+\frac{2(K_{0}K_{1}\sqrt{2\beta(V^{\star}-V_{\star})}+dK_{0}^{2}\beta+\sqrt{d}K_{2})}{\num}+\frac{2K_{0}K_{1}^{2}\sqrt{\beta\eta_{\star}T}}{\num}\\
 & +\frac{12\left(dK_{0}^{4}\beta^{2}+K_{2}^{2}+2K_{0}^{2}K_{1}^{2}\beta(V^{\star}-V_{\star})\right)\eta_{\star}}{\num}+\frac{6K_{0}^{2}K_{1}^{4}\beta\eta_{\star}^{2}T}{\num}.
\end{align*}
In particular, when $\eta_{\star}$ equals (\ref{eq:FP-SVGD-worse-rate-full-stepsize}),
we have
\begin{align*}
 & \E_{\stack{\bx}(1)}\left[\KSD_{\H}^{2}\left(\frac{\sum_{t=1}^{T}\hat{\P}_{t}}{T}\Big\Vert\Q\right)\right]\\
\lesssim & \frac{C_{\KL}d\sqrt{K_{0}^{4}\beta^{2}+K_{1}^{4}+K_{2}^{2}+K_{0}^{2}K_{1}^{2}\beta\left(V^{\star}-V_{\star}\right)\num}}{T}+\frac{C_{\KL}d\sqrt[3]{K_{0}^{2}K_{1}^{4}\beta\num}}{T^{\frac{2}{3}}}\\
 & +\sqrt{\frac{C_{\KL}d\left(dK_{0}^{4}\beta^{2}+K_{2}^{2}+K_{0}^{2}K_{1}^{2}\beta(V^{\star}-V_{\star})\right)}{\num T}}+\sqrt[3]{\frac{C_{\KL}^{2}d^{2}K_{0}^{2}K_{1}^{4}\beta}{\num T}}\\
 & +\frac{K_{0}K_{1}\sqrt{\beta(V^{\star}-V_{\star})}+dK_{0}^{2}\beta+\sqrt{d}K_{2}}{\num}+\frac{\sqrt[3]{C_{\KL}dK_{0}^{2}K_{1}^{4}\beta}}{\num^{\frac{2}{3}}}.
\end{align*}
\end{proof}

\subsection{Theoretical Analysis of Finite-Particle SVGD\label{subsec:FP-SVGD-analysis}}

We provide the detailed theoretical analysis of Finite-Particle SVGD
in this subsection. Our proof strategy builds on \citet{ICLR2025_a9f61e75},
but contains several important new ideas and technical improvements,
which we discuss later.

\paragraph{Reformulation of Finite-Particle SVGD.}

Inspired by \citet{ICLR2025_a9f61e75}, we first introduce the following
$\uparrow$ operation.
\begin{defn}
\label{def:lift}Given a function $\bff:\R^{d}\times(\R^{d})^{\num}\to\R^{d}$,
we define $\bff^{\uparrow\num}$ by
\begin{align*}
\bff^{\uparrow\num}:(\R^{d})^{\num} & \to(\R^{d})^{\num};\\
\stack{\bx}=(\bx_{1}^{\top},\mydots,\bx_{\num}^{\top})^{\top} & \mapsto\bff^{\uparrow\num}(\stack{\bx})\defeq\left(\begin{array}{c}
\bff(\bx_{1},\stack{\bx})\\
\vdots\\
\bff(\bx_{\num},\stack{\bx})
\end{array}\right).
\end{align*}
\end{defn}
\begin{rem}
More generally, the $\uparrow$ operation can be defined with $\num$
replaced by any $n\in\N$. For simplicity, we restrict attention to
$n=\num$.
\end{rem}
With the $\uparrow$ operation, the finite-particle update rule can
be reformulated as follows.
\begin{enumerate}
\item First, define the stacked particle vector
\[
\stack{\bx}(t)\defeq(\bx_{1}^{\top}(t),\mydots,\bx_{\num}^{\top}(t))^{\top}\in(\R^{d})^{\num},\forall t\in\left[T+1\right].
\]
\item Then, starting from $\stack{\bx}(1)\in(\R^{d})^{\num}$, the update
rule can be written as
\[
\stack{\bx}(t+1)=\stack{\bx}(t)-\eta_{t}\bg_{\Q}^{\uparrow\num}(\stack{\bx}(t)),\forall t\in\left[T\right],
\]
where
\begin{equation}
\bg_{\Q}(\bx,\stack{\by})\defeq\frac{1}{\num}\sum_{i=1}^{\num}K(\bx,\by_{i})\nabla V(\by_{i})-\nabla_{2}K(\bx,\by_{i}),\forall(\bx,\stack{\by})\in\R^{d}\times(\R^{d})^{\num}.\label{eq:FP-SVGD-g-def}
\end{equation}
\item Equivalently, letting $\stack{\P}_{t}\defeq\Law(\stack{\bx}(t)),\forall t\in\left[T+1\right]$,
we have
\[
\stack{\P}_{t+1}=\left(\bI-\eta_{t}\bg_{\Q}^{\uparrow\num}\right)_{\#}\stack{\P}_{t},\forall t\in\left[T\right].
\]
\end{enumerate}

\paragraph{First ingredient.}

The first ingredient of our analysis yields several new technical
inequalities.

We begin with Lemma \ref{lem:FP-SVGD-g-prop}, which provides three
bounds related to $\bg_{\Q}$. The first inequality improves upon
\citet[Lemma 2]{ICLR2025_a9f61e75}, whose analysis relies on a growth
condition on $V$ that we do not impose. The second inequality is
new and does not appear in \citet{ICLR2025_a9f61e75}. Importantly,
it is the key to removing the optional Assumption \ref{enu:FP-SVGD-optional}.
Concretely, one can show
\begin{equation}
\sum_{i=1}^{\num}\left\langle \nabla_{2,\bx_{i}},\bg_{\Q}(\bx_{i},\stack{\bx})\right\rangle \overset{(\ref{eq:FP-SVGD-g-2})}{=}\frac{1}{\num}\sum_{i=1}^{\num}\left\langle \nabla_{2}K(\bx_{i},\bx_{i}),\nabla V(\bx_{i})\right\rangle +K(\bx_{i},\bx_{i})\Delta V(\bx_{i})-\Delta_{2}K(\bx_{i},\bx_{i}).\label{eq:FP-SVGD-first-ingredient}
\end{equation}
In \citet{ICLR2025_a9f61e75}, the R.H.S. of (\ref{eq:FP-SVGD-first-ingredient})
is controlled directly through Assumption \ref{enu:FP-SVGD-optional},
corresponding to the third inequality in Lemma \ref{lem:FP-SVGD-g-prop}.
In contrast, our novel observation is that, even without Assumption
\ref{enu:FP-SVGD-optional}, the R.H.S. of (\ref{eq:FP-SVGD-first-ingredient})
can still be properly upper bounded, leading to the second inequality
in Lemma \ref{lem:FP-SVGD-g-prop}.
\begin{lem}
\label{lem:FP-SVGD-g-prop}Under Assumptions \ref{enu:FP-SVGD-smooth+lb}
and \ref{enu:FP-SVGD-kernel}, for any $\stack{\bx}\in(\R^{d})^{\num}$,
we have
\begin{enumerate}
\item $\left\Vert \bg_{\Q}(\cdot,\stack{\bx})\right\Vert _{\H^{d}}\leq K_{0}\sqrt{\frac{2\beta}{\num}\sum_{i=1}^{\num}\left[V(\bx_{i})-V_{\star}\right]}+K_{1}$.
\item $\sum_{i=1}^{\num}\left\langle \nabla_{2,\bx_{i}},\bg_{\Q}(\bx_{i},\stack{\bx})\right\rangle \leq K_{0}K_{1}\sqrt{\frac{2\beta}{N}\sum_{i=1}^{\num}\left[V(\bx_{i})-V_{\star}\right]}+dK_{0}^{2}\beta+\sqrt{d}K_{2}$.
\item $\sum_{i=1}^{\num}\left\langle \nabla_{2,\bx_{i}},\bg_{\Q}(\bx_{i},\stack{\bx})\right\rangle \leq C_{\star}d$
if Assumption \ref{enu:FP-SVGD-optional} additionally holds.
\end{enumerate}
\end{lem}
\begin{rem}
In fact, this lemma continues to hold if the $\beta$-smoothness condition
in Assumption \ref{enu:FP-SVGD-smooth+lb} is replaced by the weaker
$\beta$-upper smoothness condition, provided that $V$ remains twice
differentiable.
\end{rem}
\begin{proof}
We defer the proof to Appendix \ref{subsec:Proof-of-Lemma-g-prop}.
\end{proof}

Next, we provide two additional inequalities involving $\bg_{\Q}^{\uparrow\num}$
in Lemma \ref{lem:FP-SVGD-g-lift-prop}, which constitutes another
key component of the first ingredient. The first inequality is new
and is introduced to facilitate the application of Lemma \ref{lem:KL-identity}.
The second is inspired by \citet[Lemma 4]{ICLR2025_a9f61e75}, but
yields a sharper bound.
\begin{lem}
\label{lem:FP-SVGD-g-lift-prop}Under Assumptions \ref{enu:FP-SVGD-smooth+lb}
and \ref{enu:FP-SVGD-kernel}, for any $\stack{\bx},\stack{\by}\in(\R^{d})^{\num}$,
we have
\begin{enumerate}
\item $\left\Vert \bg_{\Q}^{\uparrow\num}(\stack{\bx})-\bg_{\Q}^{\uparrow\num}(\stack{\by})\right\Vert \leq\sqrt{5K_{0}^{4}\beta^{2}+5K_{1}^{4}+5K_{2}^{2}+20K_{0}^{2}K_{1}^{2}\beta\sum_{i=1}^{\num}\left[V(\bx_{i})-V_{\star}\right]}\left\Vert \stack{\bx}-\stack{\by}\right\Vert $.
\item $\left\Vert \bJ\left[\bg_{\Q}^{\uparrow\num}\right](\stack{\bx})\right\Vert _{\Fro}\leq\sqrt{2\num K_{1}^{2}\left\Vert \bg_{\Q}(\cdot,\stack{\bx})\right\Vert _{\H^{d}}^{2}+6dK_{0}^{4}\beta^{2}+6K_{2}^{2}+\frac{12K_{0}^{2}K_{1}^{2}\beta}{\num}\sum_{i=1}^{\num}\left[V(\bx_{i})-V_{\star}\right]}$.
\end{enumerate}
\end{lem}
\begin{rem}
\label{rem:FP-SVGD-upper-hard}Currently, we can only prove this lemma
under $\beta$-smoothness, which constitutes the main barrier to extending
our analysis to the weaker $\beta$-upper smooth case.
\end{rem}
\begin{proof}
We defer the proof to Appendix \ref{subsec:Proof-of-Lemma-g-lift-prop}.
\end{proof}

\paragraph{Second ingredient.}

As seen before, all the inequalities discussed above, except the third
one in Lemma \ref{lem:FP-SVGD-g-prop}, involve the term $\frac{1}{\num}\sum_{i=1}^{\num}V(\bx_{i})-V_{\star}$.
Therefore, our second ingredient is to control this quantity along
the trajectory, i.e., $\frac{1}{\num}\sum_{i=1}^{\num}V(\bx_{i}(t))-V_{\star}$,
which was also studied in \citet[Lemma 3]{ICLR2025_a9f61e75}. 

However, their proof relies on the additional growth condition. By
contrast, our new Lemma \ref{lem:FP-SVGD-potential} establishes a
desired upper bound without this restrictive assumption, while requiring
only a constant threshold on the stepsize, rather than the $\O(1/\sqrt{T})$
threshold required in \citet[Lemma 3]{ICLR2025_a9f61e75}. Moreover,
our bound depends linearly on the stepsize $\left\{ \eta_{t}\right\} _{t=1}^{T}$,
yielding a sharper dependence than \citet[Lemma 3]{ICLR2025_a9f61e75},
whose bound scales as $\max\left\{ \left(\eta t\right)^{\frac{1}{1-\alpha}},1\right\} $
when $\eta_{t}=\eta,\forall t\in\left[T\right]$, where $\alpha\in\left[0,1/2\right)$
parameterizes the growth condition.
\begin{lem}
\label{lem:FP-SVGD-potential}Under Assumptions \ref{enu:FP-SVGD-smooth+lb},
\ref{enu:FP-SVGD-initial}(only point (a)), and \ref{enu:FP-SVGD-kernel},
suppose the stepsize $\left\{ \eta_{t}\right\} _{t=1}^{T}$ satisfies
\[
\eta_{t}\leq\frac{1}{K_{0}^{2}\beta},\forall t\in\left[T\right],
\]
then Finite-Particle SVGD (Algorithm \ref{alg:FP-SVGD}) guarantees
that
\[
\frac{1}{\num}\sum_{i=1}^{\num}V(\bx_{i}(t))-V_{\star}\leq V^{\star}-V_{\star}+\frac{K_{1}^{2}}{2}\sum_{s=1}^{t-1}\eta_{s},\forall t\in\left[T+1\right].
\]
\end{lem}
\begin{rem}
Like Lemma \ref{lem:FP-SVGD-g-prop}, Lemma \ref{lem:FP-SVGD-potential}
also holds under the weaker $\beta$-upper smoothness condition.
\end{rem}
\begin{proof}
We defer the proof to Appendix \ref{subsec:Proof-of-Lemma-potential}.
\end{proof}

\paragraph{Third ingredient.}

With the previous three lemmas in place, we are ready to present the
third and central ingredient of our analysis, Lemma \ref{lem:FP-SVGD-descent},
which establishes a descent inequality for $\KL(\stack{\P}_{t}\Vert\Q^{\otimes\num})$
based on Lemma \ref{lem:KL-identity}. The key novelty is that, rather
than relying solely on pointwise control of the Jacobian, we establish
a lower-Lipschitz property on a set of full $\stack{\P}_{t}$-measure.
This directly verifies the condition required by Lemma \ref{lem:KL-identity},
even when the relevant trajectory-dependent set is not necessarily
connected.
\begin{lem}
\label{lem:FP-SVGD-descent}Under Assumptions \ref{enu:FP-SVGD-smooth+lb},
\ref{enu:FP-SVGD-initial}, and \ref{enu:FP-SVGD-kernel}, suppose
the stepsize $\left\{ \eta_{t}\right\} _{t=1}^{T}$ satisfies
\[
\eta_{t}\leq\frac{1}{2\sqrt{5K_{0}^{4}\beta^{2}+5K_{1}^{4}+5K_{2}^{2}+20\num K_{0}^{2}K_{1}^{2}\beta\left(V^{\star}-V_{\star}\right)+10\num K_{0}^{2}K_{1}^{4}\beta\sum_{s=1}^{t-1}\eta_{s}}},\forall t\in\left[T\right],
\]
then Finite-Particle SVGD (Algorithm \ref{alg:FP-SVGD}) guarantees
that
\begin{align*}
\KL(\stack{\P}_{t+1}\Vert\Q^{\otimes\num})\leq & \KL(\stack{\P}_{t}\Vert\Q^{\otimes\num})-\frac{\eta_{t}\num}{2}\E_{\stack{\bx}\sim\stack{\P}_{t}}\left[\left\Vert \bg_{\Q}(\cdot,\stack{\bx})\right\Vert _{\H^{d}}^{2}\right]+\eta_{t}\E_{\stack{\bx}\sim\stack{\P}_{t}}\left[\sum_{i=1}^{\num}\left\langle \nabla_{2,\bx_{i}},\bg_{\Q}(\bx_{i},\stack{\bx})\right\rangle \right]\\
 & +\eta_{t}^{2}\left(6dK_{0}^{4}\beta^{2}+6K_{2}^{2}+12K_{0}^{2}K_{1}^{2}\beta(V^{\star}-V_{\star})+6K_{0}^{2}K_{1}^{4}\beta\sum_{s=1}^{t-1}\eta_{s}\right),\forall t\in\left[T\right].
\end{align*}
\end{lem}
\begin{proof}
Let $\S_{1}=\left\{ (\bx_{1}^{\top},\mydots,\bx_{\num}^{\top})^{\top}\in(\R^{d})^{\num}:\frac{1}{\num}\sum_{i=1}^{\num}V(\bx_{i})<V^{\star}\right\} $
be as specified in Assumption \ref{enu:FP-SVGD-initial}, and recursively
define 
\[
\S_{t+1}\defeq\left(\bI-\eta_{t}\bg_{\Q}^{\uparrow\num}\right)(\S_{t}),\forall t\in\left[T\right].
\]
Note that, for any $t\in\left[T+1\right]$,
\[
1\geq\stack{\P}_{t}(\S_{t})=\Pr\left[\stack{\bx}(t)\in\S_{t}\right]\geq\Pr\left[\stack{\bx}(1)\in\S_{1}\right]\overset{\text{Assumption }\ref{enu:FP-SVGD-initial}}{=}1\Rightarrow\stack{\P}_{t}(\S_{t})=1.
\]
Moreover, for any $\stack{\bx}\in\S_{t}$, there exists $\stack{\bx}(1)\in\S_{1}$
such that $\stack{\bx}$ is obtained after $t-1$ Finite-Particle
SVGD updates starting from $\stack{\bx}(1)$. Therefore (note that
the condition on the stepsize ensures $\eta_{t}\leq\frac{1}{K_{0}^{2}\beta},\forall t\in\left[T\right]$),
\begin{equation}
\frac{1}{\num}\sum_{i=1}^{\num}V(\bx_{i})-V_{\star}\overset{\text{Lemma }\ref{lem:FP-SVGD-potential}}{\leq}V^{\star}-V_{\star}+\frac{K_{1}^{2}}{2}\sum_{s=1}^{t-1}\eta_{s},\forall\stack{\bx}\in\S_{t},t\in\left[T+1\right].\label{eq:FP-SVGD-descent-1}
\end{equation}

Note that $K\in C^{2}(\R^{d}\times\R^{d},\R)$ implies that $\bg_{\Q}(\cdot,\stack{\bx})\in\H^{d}$
for any $\stack{\bx}\in(\R^{d})^{\num}$, meaning that $\left\Vert \bg_{\Q}(\cdot,\stack{\bx})\right\Vert _{\H^{d}}^{2}$
is well-defined. Moreover, for any $\stack{\bx}\in\S_{t}$, we have
\[
\left\Vert \bg_{\Q}(\cdot,\stack{\bx})\right\Vert _{\H^{d}}\overset{\text{Lemma }\ref{lem:FP-SVGD-g-prop}}{\leq}K_{0}\sqrt{\frac{2\beta}{\num}\sum_{i=1}^{\num}V(\bx_{i})-V_{\star}}+K_{1}\overset{(\ref{eq:FP-SVGD-descent-1})}{\leq}K_{0}\sqrt{2\beta\left(V^{\star}-V_{\star}\right)+\frac{K_{1}^{2}}{2}\sum_{s=1}^{t-1}\eta_{s}}+K_{1},
\]
which implies that 
\[
\E_{\stack{\bx}\sim\stack{\P}_{t}}\left[\left\Vert \bg_{\Q}(\cdot,\stack{\bx})\right\Vert _{\H^{d}}^{2}\right]<+\infty.
\]
Therefore, w.l.o.g., we can assume $\KL(\stack{\P}_{t}\Vert\Q^{\otimes\num})<+\infty$
(which also implies that $\stack{\P}_{t}\ll\Q^{\otimes\num}$); otherwise,
the inequality holds automatically.

Next, we observe that, for any $\stack{\bx},\stack{\by}\in\S_{t}$,
\begin{align*}
 & \left\Vert \bg_{\Q}^{\uparrow\num}(\stack{\bx})-\bg_{\Q}^{\uparrow\num}(\stack{\by})\right\Vert \\
\overset{\text{Lemma }\ref{lem:FP-SVGD-g-lift-prop}}{\leq} & \sqrt{5K_{0}^{4}\beta^{2}+5K_{1}^{4}+5K_{2}^{2}+20K_{0}^{2}K_{1}^{2}\beta\sum_{i=1}^{\num}V(\bx_{i})-V_{\star}}\left\Vert \stack{\bx}-\stack{\by}\right\Vert \\
\overset{(\ref{eq:FP-SVGD-descent-1})}{\leq} & \sqrt{5K_{0}^{4}\beta^{2}+5K_{1}^{4}+5K_{2}^{2}+20\num K_{0}^{2}K_{1}^{2}\beta\left(V^{\star}-V_{\star}\right)+10\num K_{0}^{2}K_{1}^{4}\beta\sum_{s=1}^{t-1}\eta_{s}}\left\Vert \stack{\bx}-\stack{\by}\right\Vert .
\end{align*}
Combining the above inequality with the condition 
\[
\eta_{t}\leq\frac{1}{2\sqrt{5K_{0}^{4}\beta^{2}+5K_{1}^{4}+5K_{2}^{2}+20\num K_{0}^{2}K_{1}^{2}\beta\left(V^{\star}-V_{\star}\right)+10\num K_{0}^{2}K_{1}^{4}\beta\sum_{s=1}^{t-1}\eta_{s}}}
\]
implies that
\begin{align}
 & \left\Vert \eta_{t}\bg_{\Q}^{\uparrow\num}(\stack{\bx})-\eta_{t}\bg_{\Q}^{\uparrow\num}(\stack{\by})\right\Vert \leq\frac{1}{2}\left\Vert \stack{\bx}-\stack{\by}\right\Vert ,\forall\stack{\bx},\stack{\by}\in\S_{t}\label{eq:FP-SVGD-descent-2}\\
\Rightarrow & \left\Vert (\bI-\eta_{t}\bg_{\Q}^{\uparrow\num})(\stack{\bx})-(\bI-\eta_{t}\bg_{\Q}^{\uparrow\num})(\stack{\by})\right\Vert \geq\frac{1}{2}\left\Vert \stack{\bx}-\stack{\by}\right\Vert ,\forall\stack{\bx},\stack{\by}\in\S_{t}.\nonumber 
\end{align}
Additionally, by invariance of domain, this also indicates that $\S_{t}$
is open (and hence Borel) for all $t\in\left[T+1\right]$, since $\S_{1}$
is open by its definition.

Therefore, letting $q^{\otimes\num}(\stack{\bx})\defeq\prod_{i=1}^{\num}q(\bx_{i}),\forall\stack{\bx}\in(\R^{d})^{\num}$
be the density of $\Q^{\otimes\num}$, we have
\begin{align}
 & \KL(\stack{\P}_{t+1}\Vert\Q^{\otimes\num})-\KL(\stack{\P}_{t}\Vert\Q^{\otimes\num})=\KL((\bI-\eta_{t}\bg_{\Q}^{\uparrow\num})_{\#}\stack{\P}_{t}\Vert\Q^{\otimes\num})-\KL(\stack{\P}_{t}\Vert\Q^{\otimes\num})\nonumber \\
\overset{\text{Lemma \ref{lem:KL-identity}}}{=} & \E_{\stack{\bx}\sim\stack{\P}_{t}}\left[-\log q^{\otimes\num}(\stack{\bx}-\eta_{t}\bg_{\Q}^{\uparrow\num}(\stack{\bx}))+\log q^{\otimes\num}(\stack{\bx})-\log\left|\det\left(\bI-\eta_{t}\bJ\left[\bg_{\Q}^{\uparrow\num}\right](\stack{\bx})\right)\right|\right]\nonumber \\
= & \E_{\stack{\bx}\sim\stack{\P}_{t}}\left[\sum_{i=1}^{\num}\left(-\log q(\bx_{i}-\eta_{t}\bg_{\Q}(\bx_{i},\stack{\bx}))+\log q(\bx_{i})\right)-\log\left|\det\left(\bI-\eta_{t}\bJ\left[\bg_{\Q}^{\uparrow\num}\right](\stack{\bx})\right)\right|\right]\nonumber \\
\overset{(\ref{eq:obj})}{=} & \E_{\stack{\bx}\sim\stack{\P}_{t}}\left[\sum_{i=1}^{\num}\left(V(\bx_{i}-\eta_{t}\bg_{\Q}(\bx_{i},\stack{\bx}))-V(\bx_{i})\right)-\log\left|\det\left(\bI-\eta_{t}\bJ\left[\bg_{\Q}^{\uparrow\num}\right](\stack{\bx})\right)\right|\right]\nonumber \\
\overset{(a)}{\leq} & \E_{\stack{\bx}\sim\stack{\P}_{t}}\left[\sum_{i=1}^{\num}\left(-\eta_{t}\left\langle \nabla V(\bx_{i}),\bg_{\Q}(\bx_{i},\stack{\bx})\right\rangle +\frac{\eta_{t}^{2}\beta}{2}\left\Vert \bg_{\Q}(\bx_{i},\stack{\bx})\right\Vert ^{2}\right)\right]\nonumber \\
 & +\E_{\stack{\bx}\sim\stack{\P}_{t}}\left[-\log\left|\det\left(\bI-\eta_{t}\bJ\left[\bg_{\Q}^{\uparrow\num}\right](\stack{\bx})\right)\right|\right]\nonumber \\
\overset{(b)}{\leq} & \E_{\stack{\bx}\sim\stack{\P}_{t}}\left[\sum_{i=1}^{\num}\left(-\eta_{t}\left\langle \nabla V(\bx_{i}),\bg_{\Q}(\bx_{i},\stack{\bx})\right\rangle +\frac{\eta_{t}^{2}\beta}{2}\left\Vert \bg_{\Q}(\bx_{i},\stack{\bx})\right\Vert ^{2}\right)\right]\nonumber \\
 & +\E_{\stack{\bx}\sim\stack{\P}_{t}}\left[\eta_{t}\Tr\left(\bJ\left[\bg_{\Q}^{\uparrow\num}\right](\stack{\bx})\right)+\eta_{t}^{2}\left\Vert \bJ\left[\bg_{\Q}^{\uparrow\num}\right](\stack{\bx})\right\Vert _{\Fro}^{2}\right]\label{eq:FP-SVGD-descent-3}
\end{align}
where $(a)$ is due to $\beta$-smoothness of $V$ (cf. Assumption
\ref{enu:FP-SVGD-smooth+lb}) and $(b)$ is by, for $\bA(\stack{\bx})\defeq\eta_{t}\bJ\left[\bg_{\Q}^{\uparrow\num}\right](\stack{\bx})$
(note that $\left\Vert \bA(\stack{\bx})\right\Vert _{\op}\leq\frac{1}{2},\forall\stack{\bx}\in\S_{t}$
due to (\ref{eq:FP-SVGD-descent-2}) and the openness of $\S_{t}$),
\[
-\log\left|\det\left(\bI-\bA(\stack{\bx})\right)\right|\overset{\text{Lemma }\ref{lem:matrix-ineq}}{\leq}\Tr\left(\bA(\stack{\bx})\right)+\frac{\left\Vert \bA(\stack{\bx})\right\Vert _{\Fro}^{2}}{2(1-\left\Vert \bA(\stack{\bx})\right\Vert _{\op})}\leq\Tr\left(\bA(\stack{\bx})\right)+\left\Vert \bA(\stack{\bx})\right\Vert _{\Fro}^{2},\forall\stack{\bx}\in\S_{t}.
\]

One more step, we observe that for any differentiable $\bff:\R^{d}\times(\R^{d})^{\num}\to\R^{d}$,
\begin{equation}
\Tr\left(\bJ\left[\bff^{\uparrow\num}\right](\stack{\bx})\right)=\sum_{i=1}^{\num}\left\langle \nabla_{\bx_{i}},\bff(\bx_{i},\stack{\bx})\right\rangle =\sum_{i=1}^{\num}\left\langle \nabla_{1},\bff(\bx_{i},\stack{\bx})\right\rangle +\left\langle \nabla_{2,\bx_{i}},\bff(\bx_{i},\stack{\bx})\right\rangle .\label{eq:FP-SVGD-descent-4}
\end{equation}
By (\ref{eq:FP-SVGD-descent-3}) and (\ref{eq:FP-SVGD-descent-4}),
we have
\begin{align*}
 & \KL(\stack{\P}_{t+1}\Vert\Q^{\otimes\num})-\KL(\stack{\P}_{t}\Vert\Q^{\otimes\num})\\
\leq & \E_{\stack{\bx}\sim\stack{\P}_{t}}\left[-\eta_{t}\sum_{i=1}^{\num}\left(\left\langle \nabla V(\bx_{i}),\bg_{\Q}(\bx_{i},\stack{\bx})\right\rangle -\left\langle \nabla_{1},\bg_{\Q}(\bx_{i},\stack{\bx})\right\rangle \right)\right]\\
 & +\E_{\stack{\bx}\sim\stack{\P}_{t}}\left[\eta_{t}\sum_{i=1}^{\num}\left\langle \nabla_{2,\bx_{i}},\bg_{\Q}(\bx_{i},\stack{\bx})\right\rangle +\frac{\eta_{t}^{2}\beta}{2}\sum_{i=1}^{\num}\left\Vert \bg_{\Q}(\bx_{i},\stack{\bx})\right\Vert ^{2}+\eta_{t}^{2}\left\Vert \bJ\left[\bg_{\Q}^{\uparrow\num}\right](\stack{\bx})\right\Vert _{\Fro}^{2}\right]\\
\overset{(c)}{=} & \E_{\stack{\bx}\sim\stack{\P}_{t}}\left[-\eta_{t}\num\left\Vert \bg_{\Q}(\cdot,\stack{\bx})\right\Vert _{\H^{d}}^{2}+\eta_{t}\sum_{i=1}^{\num}\left\langle \nabla_{2,\bx_{i}},\bg_{\Q}(\bx_{i},\stack{\bx})\right\rangle \right]\\
 & +\E_{\stack{\bx}\sim\stack{\P}_{t}}\left[\frac{\eta_{t}^{2}\beta}{2}\sum_{i=1}^{\num}\left\Vert \bg_{\Q}(\bx_{i},\stack{\bx})\right\Vert ^{2}+\eta_{t}^{2}\left\Vert \bJ\left[\bg_{\Q}^{\uparrow\num}\right](\stack{\bx})\right\Vert _{\Fro}^{2}\right]\\
\overset{(d)}{\leq} & \E_{\stack{\bx}\sim\stack{\P}_{t}}\left[-\eta_{t}\num\left(1-\frac{\eta_{t}(K_{0}^{2}\beta+4K_{1}^{2})}{2}\right)\left\Vert \bg_{\Q}(\cdot,\stack{\bx})\right\Vert _{\H^{d}}^{2}\right]+\eta_{t}\E_{\stack{\bx}\sim\stack{\P}_{t}}\left[\sum_{i=1}^{\num}\left\langle \nabla_{2,\bx_{i}},\bg_{\Q}(\bx_{i},\stack{\bx})\right\rangle \right]\\
 & +\eta_{t}^{2}\left(6dK_{0}^{4}\beta^{2}+6K_{2}^{2}+12K_{0}^{2}K_{1}^{2}\beta(V^{\star}-V_{\star})+6K_{0}^{2}K_{1}^{4}\beta\sum_{s=1}^{t-1}\eta_{s}\right)\\
\overset{(e)}{\leq} & -\frac{\eta_{t}\num}{2}\E_{\stack{\bx}\sim\stack{\P}_{t}}\left[\left\Vert \bg_{\Q}(\cdot,\stack{\bx})\right\Vert _{\H^{d}}^{2}\right]+\eta_{t}\E_{\stack{\bx}\sim\stack{\P}_{t}}\left[\sum_{i=1}^{\num}\left\langle \nabla_{2,\bx_{i}},\bg_{\Q}(\bx_{i},\stack{\bx})\right\rangle \right]\\
 & +\eta_{t}^{2}\left(6dK_{0}^{4}\beta^{2}+6K_{2}^{2}+12K_{0}^{2}K_{1}^{2}\beta(V^{\star}-V_{\star})+6K_{0}^{2}K_{1}^{4}\beta\sum_{s=1}^{t-1}\eta_{s}\right),
\end{align*}
where $(c)$ is due to
\begin{align*}
 & \left\langle \nabla V(\bx_{i}),\bg_{\Q}(\bx_{i},\stack{\bx})\right\rangle -\left\langle \nabla_{1},\bg_{\Q}(\bx_{i},\stack{\bx})\right\rangle \\
= & \sum_{j=1}^{d}\partial_{j}V(\bx_{i})g_{\Q,j}(\bx_{i},\stack{\bx})-\partial_{1,j}g_{\Q,j}(\bx_{i},\stack{\bx})\\
= & \sum_{j=1}^{d}\partial_{j}V(\bx_{i})\left\langle g_{\Q,j}(\cdot,\stack{\bx}),K(\cdot,\bx_{i})\right\rangle _{\H}-\left\langle g_{\Q,j}(\cdot,\stack{\bx}),\partial_{2,j}K(\cdot,\bx_{i})\right\rangle _{\H}\\
= & \left\langle \bg_{\Q}(\cdot,\stack{\bx}),K(\cdot,\bx_{i})\nabla V(\bx_{i})-\nabla_{2}K(\cdot,\bx_{i})\right\rangle _{\H^{d}},
\end{align*}
which implies that
\begin{align*}
 & \sum_{i=1}^{\num}\left\langle \nabla V(\bx_{i}),\bg_{\Q}(\bx_{i},\stack{\bx})\right\rangle -\left\langle \nabla_{1},\bg_{\Q}(\bx_{i},\stack{\bx})\right\rangle \\
= & \num\left\langle \bg_{\Q}(\cdot,\stack{\bx}),\frac{1}{\num}\sum_{i=1}^{\num}K(\cdot,\bx_{i})\nabla V(\bx_{i})-\nabla_{2}K(\cdot,\bx_{i})\right\rangle _{\H^{d}}\overset{(\ref{eq:FP-SVGD-g-def})}{=}\num\left\Vert \bg_{\Q}(\cdot,\stack{\bx})\right\Vert _{\H^{d}}^{2},
\end{align*}
$(d)$ is by the following two bounds:
\[
\left\Vert \bg_{\Q}(\bx_{i},\stack{\bx})\right\Vert ^{2}\overset{\text{Lemma }\ref{lem:RKHS-norm}}{\leq}K_{0}^{2}\left\Vert \bg_{\Q}(\cdot,\stack{\bx})\right\Vert _{\H^{d}}^{2}\Rightarrow\frac{\eta_{t}^{2}\beta}{2}\sum_{i=1}^{\num}\left\Vert \bg_{\Q}(\bx_{i},\stack{\bx})\right\Vert ^{2}\leq\frac{\eta_{t}^{2}\num K_{0}^{2}\beta}{2}\left\Vert \bg_{\Q}(\cdot,\stack{\bx})\right\Vert _{\H^{d}}^{2}
\]
and, for any $\stack{\bx}\in\S_{t}$,
\begin{align*}
 & \left\Vert \bJ\left[\bg_{\Q}^{\uparrow\num}\right](\stack{\bx})\right\Vert _{\Fro}^{2}\overset{\text{Lemma }\ref{lem:FP-SVGD-g-lift-prop}}{\leq}2\num K_{1}^{2}\left\Vert \bg_{\Q}(\cdot,\stack{\bx})\right\Vert _{\H^{d}}^{2}+6dK_{0}^{4}\beta^{2}+6K_{2}^{2}+\frac{12K_{0}^{2}K_{1}^{2}\beta}{\num}\sum_{i=1}^{\num}V(\bx_{i})-V_{\star}\\
\overset{(\ref{eq:FP-SVGD-descent-1})}{\leq} & 2\num K_{1}^{2}\left\Vert \bg_{\Q}(\cdot,\stack{\bx})\right\Vert _{\H^{d}}^{2}+6dK_{0}^{4}\beta^{2}+6K_{2}^{2}+12K_{0}^{2}K_{1}^{2}\beta(V^{\star}-V_{\star})+6K_{0}^{2}K_{1}^{4}\beta\sum_{s=1}^{t-1}\eta_{s},
\end{align*}
and $(e)$ follows from
\begin{align*}
 & \eta_{t}\leq\frac{1}{2\sqrt{5K_{0}^{4}\beta^{2}+5K_{1}^{4}+5K_{2}^{2}+20\num K_{0}^{2}K_{1}^{2}\beta\left(V^{\star}-V_{\star}\right)+10\num K_{0}^{2}K_{1}^{4}\beta\sum_{s=1}^{t-1}\eta_{s}}}\\
\Rightarrow & \eta_{t}(K_{0}^{2}\beta+4K_{1}^{2})\leq1.
\end{align*}
\end{proof}

\subsubsection{A Helpful Intermediate Lemma}

We provide a useful auxiliary lemma for the $\uparrow$ operation.
\begin{lem}
\label{lem:lift-Jacobian}Given an RKHS $(\H,K,\R^{d})$ with $K\in C^{2}(\R^{d}\times\R^{d},\R)$,
then for any differentiable $\bff:\R^{d}\times(\R^{d})^{\num}\to\R^{d}$
such that $\bff(\cdot,\stack{\bx})\in\H^{d},\forall\stack{\bx}\in(\R^{d})^{\num}$,
we have
\[
\left\Vert \bJ\left[\bff^{\uparrow\num}\right](\stack{\bx})\right\Vert _{\Fro}\leq\sqrt{2\sum_{i=1}^{\num}\left\Vert \nabla_{2}K(\cdot,\bx_{i})\right\Vert _{\H^{d}}^{2}\left\Vert \bff(\cdot,\stack{\bx})\right\Vert _{\H^{d}}^{2}+2\sum_{i=1}^{\num}\sum_{j=1}^{d}\sum_{k=1}^{\num}\sum_{l=1}^{d}\left(\partial_{2,k,l}f_{j}(\bx_{i},\stack{\bx})\right)^{2}}.
\]
\end{lem}
\begin{proof}
We first remark that, by Lemma \ref{lem:RKHS-differentiability},
$\nabla_{2}K(\cdot,\bx)\in\H^{d},\forall\bx\in\R^{d}$. Hence, the
R.H.S. of the inequality is well-defined. Note that, given $i\in\left[\num\right]$,
$j\in\left[d\right]$, $k\in\left[\num\right]$, $l\in\left[d\right]$,
there is
\begin{align*}
\left(\bJ\left[\bff^{\uparrow\num}\right](\stack{\bx})\right)_{ij,kl} & =\frac{\partial f_{j}(\bx_{i},\stack{\bx})}{\partial x_{k,l}}=\begin{cases}
\partial_{1,l}f_{j}(\bx_{i},\stack{\bx})+\partial_{2,k,l}f_{j}(\bx_{i},\stack{\bx}) & k=i\\
\partial_{2,k,l}f_{j}(\bx_{i},\stack{\bx}) & k\neq i
\end{cases}\\
 & =\1\left[k=i\right]\partial_{1,l}f_{j}(\bx_{i},\stack{\bx})+\partial_{2,k,l}f_{j}(\bx_{i},\stack{\bx})\\
 & =\1\left[k=i\right]\left\langle f_{j}(\cdot,\stack{\bx}),\partial_{2,l}K(\cdot,\bx_{i})\right\rangle _{\H}+\partial_{2,k,l}f_{j}(\bx_{i},\stack{\bx}).
\end{align*}
Therefore, we know
\begin{align*}
\left\Vert \bJ\left[\bff^{\uparrow\num}\right](\stack{\bx})\right\Vert _{\Fro} & =\sqrt{\sum_{i=1}^{\num}\sum_{j=1}^{d}\sum_{k=1}^{\num}\sum_{l=1}^{d}\left(\1\left[k=i\right]\left\langle f_{j}(\cdot,\stack{\bx}),\partial_{2,l}K(\cdot,\bx_{i})\right\rangle _{\H}+\partial_{2,k,l}f_{j}(\bx_{i},\stack{\bx})\right)^{2}}\\
 & \leq\sqrt{2\sum_{i=1}^{\num}\sum_{j=1}^{d}\sum_{k=1}^{\num}\sum_{l=1}^{d}\left[\1\left[k=i\right]\left\langle f_{j}(\cdot,\stack{\bx}),\partial_{2,l}K(\cdot,\bx_{i})\right\rangle _{\H}^{2}+\left(\partial_{2,k,l}f_{j}(\bx_{i},\stack{\bx})\right)^{2}\right]}\\
 & \leq\sqrt{2\sum_{i=1}^{\num}\sum_{j=1}^{d}\sum_{k=1}^{\num}\sum_{l=1}^{d}\left[\1\left[k=i\right]\left\Vert f_{j}(\cdot,\stack{\bx})\right\Vert _{\H}^{2}\left\Vert \partial_{2,l}K(\cdot,\bx_{i})\right\Vert _{\H}^{2}+\left(\partial_{2,k,l}f_{j}(\bx_{i},\stack{\bx})\right)^{2}\right]}\\
 & =\sqrt{2\sum_{i=1}^{\num}\left\Vert \nabla_{2}K(\cdot,\bx_{i})\right\Vert _{\H^{d}}^{2}\left\Vert \bff(\cdot,\stack{\bx})\right\Vert _{\H^{d}}^{2}+2\sum_{i=1}^{\num}\sum_{j=1}^{d}\sum_{k=1}^{\num}\sum_{l=1}^{d}\left(\partial_{2,k,l}f_{j}(\bx_{i},\stack{\bx})\right)^{2}}.
\end{align*}
\end{proof}

\subsubsection{Proof of Lemma \ref{lem:FP-SVGD-g-prop}\label{subsec:Proof-of-Lemma-g-prop}}

\begin{proof}
We first note that, under Assumption \ref{enu:FP-SVGD-smooth+lb},
Lemma \ref{lem:upper-smooth-gradient-value-bound} gives that
\begin{equation}
\left\Vert \nabla V(\bx)\right\Vert ^{2}\leq2\beta\left(V(\bx)-V_{\star}\right),\forall\bx\in\R^{d}.\label{eq:FP-SVGD-g-gradient-value}
\end{equation}
Moreover, under Assumption \ref{enu:FP-SVGD-kernel}, there are
\begin{eqnarray}
\sup_{\bx\in\R^{d}}\left\Vert K(\cdot,\bx)\right\Vert _{\H}\leq K_{0}, & \sup_{\bx\in\R^{d}}\left\Vert \nabla_{2}K(\cdot,\bx)\right\Vert _{\H^{d}}\leq K_{1}, & \sup_{\bx,\by\in\R^{d}}\left\Vert \nabla_{2}^{2}K(\bx,\by)\right\Vert _{\mathrm{F}}\leq K_{2}.\label{eq:FP-SVGD-g-constant}
\end{eqnarray}

Now, we are ready to prove these three inequalities. In the following
proof, $\stack{\bx}\in(\R^{d})^{\num}$ is fixed.
\begin{enumerate}
\item Note that $\bg_{\Q}(\cdot,\stack{\bx})\in\H^{d}$ under Assumption
\ref{enu:FP-SVGD-kernel}. Thus, we have
\begin{align}
\left\Vert \bg_{\Q}(\cdot,\stack{\bx})\right\Vert _{\H^{d}} & \overset{(\ref{eq:FP-SVGD-g-def})}{=}\frac{1}{\num}\left\Vert \sum_{i=1}^{\num}K(\cdot,\bx_{i})\nabla V(\bx_{i})-\nabla_{2}K(\cdot,\bx_{i})\right\Vert _{\H^{d}}\nonumber \\
 & \leq\frac{1}{\num}\sum_{i=1}^{\num}\left\Vert K(\cdot,\bx_{i})\nabla V(\bx_{i})\right\Vert _{\H^{d}}+\left\Vert \nabla_{2}K(\cdot,\bx_{i})\right\Vert _{\H^{d}}\nonumber \\
 & =\frac{1}{\num}\sum_{i=1}^{\num}\left\Vert K(\cdot,\bx_{i})\right\Vert _{\H}\left\Vert \nabla V(\bx_{i})\right\Vert +\left\Vert \nabla_{2}K(\cdot,\bx_{i})\right\Vert _{\H^{d}}\overset{(\ref{eq:FP-SVGD-g-constant})}{\leq}\frac{K_{0}}{\num}\left(\sum_{i=1}^{\num}\left\Vert \nabla V(\bx_{i})\right\Vert \right)+K_{1}\nonumber \\
 & \overset{(\ref{eq:FP-SVGD-g-gradient-value})}{\leq}\frac{K_{0}}{\num}\left(\sum_{i=1}^{\num}\sqrt{2\beta(V(\bx_{i})-V_{\star})}\right)+K_{1}\leq K_{0}\sqrt{\frac{2\beta}{\num}\sum_{i=1}^{\num}V(\bx_{i})-V_{\star}}+K_{1},\label{eq:FP-SVGD-g-1}
\end{align}
where the last step follows from concavity of $a\mapsto\sqrt{a}$.
\item Given $i\in\left[\num\right]$, we have
\begin{align*}
 & \left\langle \nabla_{2,\bx_{i}},\bg_{\Q}(\bx_{i},\stack{\bx})\right\rangle =\sum_{j=1}^{d}\partial_{2,i,j}g_{\Q,j}(\bx_{i},\stack{\bx})\\
\overset{(\ref{eq:FP-SVGD-g-def})}{=} & \frac{1}{\num}\sum_{j=1}^{d}\partial_{2,j}K(\bx_{i},\bx_{i})\partial_{j}V(\bx_{i})+K(\bx_{i},\bx_{i})\partial_{j}^{2}V(\bx_{i})-\partial_{2,j}^{2}K(\bx_{i},\bx_{i})\\
= & \frac{1}{\num}\left[\left\langle \nabla_{2}K(\bx_{i},\bx_{i}),\nabla V(\bx_{i})\right\rangle +K(\bx_{i},\bx_{i})\Delta V(\bx_{i})-\Delta_{2}K(\bx_{i},\bx_{i})\right],
\end{align*}
which implies that
\begin{equation}
\sum_{i=1}^{\num}\left\langle \nabla_{2,\bx_{i}},\bg_{\Q}(\bx_{i},\stack{\bx})\right\rangle =\frac{1}{\num}\sum_{i=1}^{\num}\left\langle \nabla_{2}K(\bx_{i},\bx_{i}),\nabla V(\bx_{i})\right\rangle +K(\bx_{i},\bx_{i})\Delta V(\bx_{i})-\Delta_{2}K(\bx_{i},\bx_{i}).\label{eq:FP-SVGD-g-2}
\end{equation}
One more step, we know
\begin{align}
\left\langle \nabla_{2}K(\bx_{i},\bx_{i}),\nabla V(\bx_{i})\right\rangle  & \leq\left\Vert \nabla_{2}K(\bx_{i},\bx_{i})\right\Vert \left\Vert \nabla V(\bx_{i})\right\Vert \leq\left\Vert K(\cdot,\bx_{i})\right\Vert _{\H}\left\Vert \nabla_{2}K(\cdot,\bx_{i})\right\Vert _{\H^{d}}\left\Vert \nabla V(\bx_{i})\right\Vert \nonumber \\
 & \overset{(\ref{eq:FP-SVGD-g-constant})}{\leq}K_{0}K_{1}\left\Vert \nabla V(\bx_{i})\right\Vert \overset{(\ref{eq:FP-SVGD-g-gradient-value})}{\leq}K_{0}K_{1}\sqrt{2\beta(V(\bx_{i})-V_{\star})}.\label{eq:FP-SVGD-g-3}
\end{align}
Moreover, we have, under Assumption \ref{enu:FP-SVGD-smooth+lb},
\begin{equation}
K(\bx_{i},\bx_{i})\Delta V(\bx_{i})=\left\Vert K(\cdot,\bx_{i})\right\Vert _{\H}^{2}\Tr(\nabla^{2}V(\bx_{i}))\leq\left\Vert K(\cdot,\bx_{i})\right\Vert _{\H}^{2}d\left\Vert \nabla^{2}V(\bx_{i})\right\Vert _{\op}\overset{(\ref{eq:FP-SVGD-g-constant})}{\leq}dK_{0}^{2}\beta,\label{eq:FP-SVGD-g-4}
\end{equation}
and
\begin{equation}
-\Delta_{2}K(\bx_{i},\bx_{i})=-\Tr(\nabla_{2}^{2}K(\bx_{i},\bx_{i}))\leq\sqrt{d}\left\Vert \nabla_{2}^{2}K(\bx_{i},\bx_{i})\right\Vert _{\Fro}\overset{(\ref{eq:FP-SVGD-g-constant})}{\leq}\sqrt{d}K_{2}.\label{eq:FP-SVGD-g-5}
\end{equation}
Hence, after plugging (\ref{eq:FP-SVGD-g-3}), (\ref{eq:FP-SVGD-g-4}),
and (\ref{eq:FP-SVGD-g-5}) back into (\ref{eq:FP-SVGD-g-2}), we
obtain that
\begin{align*}
\sum_{i=1}^{\num}\left\langle \nabla_{2,\bx_{i}},\bg_{\Q}(\bx_{i},\stack{\bx})\right\rangle  & \leq\frac{1}{\num}\sum_{i=1}^{\num}K_{0}K_{1}\sqrt{2\beta(V(\bx_{i})-V_{\star})}+dK_{0}^{2}\beta+\sqrt{d}K_{2}\\
 & \leq K_{0}K_{1}\sqrt{\frac{2\beta}{N}\sum_{i=1}^{\num}V(\bx_{i})-V_{\star}}+dK_{0}^{2}\beta+\sqrt{d}K_{2},
\end{align*}
where the last step is due to concavity of $a\mapsto\sqrt{a}$.
\item If Assumption \ref{enu:FP-SVGD-optional} holds, we can directly upper
bound (\ref{eq:FP-SVGD-g-2}) by $C_{\star}d$.
\end{enumerate}
\end{proof}

\subsubsection{Proof of Lemma \ref{lem:FP-SVGD-g-lift-prop}\label{subsec:Proof-of-Lemma-g-lift-prop}}

\begin{proof}
We first note that, under Assumption \ref{enu:FP-SVGD-smooth+lb},
Lemma \ref{lem:upper-smooth-gradient-value-bound} states that
\begin{equation}
\left\Vert \nabla V(\bx)\right\Vert ^{2}\leq2\beta\left(V(\bx)-V_{\star}\right),\forall\bx\in\R^{d}.\label{eq:FP-SVGD-g-lift-gradient-value}
\end{equation}
Moreover, under Assumption \ref{enu:FP-SVGD-kernel}, there are
\begin{eqnarray}
\sup_{\bx\in\R^{d}}\left\Vert K(\cdot,\bx)\right\Vert _{\H}\leq K_{0}, & \sup_{\bx\in\R^{d}}\left\Vert \nabla_{2}K(\cdot,\bx)\right\Vert _{\H^{d}}\leq K_{1}, & \sup_{\bx,\by\in\R^{d}}\left\Vert \nabla_{2}^{2}K(\bx,\by)\right\Vert _{\mathrm{F}}\leq K_{2},\label{eq:FP-SVGD-g-lift-constant}
\end{eqnarray}
which implies that, by Lemma \ref{lem:RKHS-smooth}, for any $\bx,\by,\bz\in\R^{d}$
\begin{align}
\left|K(\bz,\bx)-K(\bz,\by)\right| & \leq K_{0}K_{1}\left\Vert \bx-\by\right\Vert ,\label{eq:FP-SVGD-g-lift-smooth-1}\\
\left\Vert \nabla_{2}K(\bx,\bz)-\nabla_{2}K(\by,\bz)\right\Vert  & \leq K_{1}^{2}\left\Vert \bx-\by\right\Vert ,\label{eq:FP-SVGD-g-lift-smooth-2}\\
\left\Vert \nabla_{2}K(\bz,\bx)-\nabla_{2}K(\bz,\by)\right\Vert  & \leq K_{2}\left\Vert \bx-\by\right\Vert .\label{eq:FP-SVGD-g-lift-smooth-3}
\end{align}

Now, we are ready to prove these two inequalities.
\begin{enumerate}
\item By Definition \ref{def:lift}, we know
\begin{align}
 & \left\Vert \bg_{\Q}^{\uparrow\num}(\stack{\bx})-\bg_{\Q}^{\uparrow\num}(\stack{\by})\right\Vert =\sqrt{\sum_{i=1}^{\num}\left\Vert \bg_{\Q}(\bx_{i},\stack{\bx})-\bg_{\Q}(\by_{i},\stack{\by})\right\Vert ^{2}}\nonumber \\
\overset{(\ref{eq:FP-SVGD-g-def})}{=} & \sqrt{\sum_{i=1}^{\num}\left\Vert \frac{1}{\num}\sum_{j=1}^{\num}K(\bx_{i},\bx_{j})\nabla V(\bx_{j})-\nabla_{2}K(\bx_{i},\bx_{j})-K(\by_{i},\by_{j})\nabla V(\by_{j})+\nabla_{2}K(\by_{i},\by_{j})\right\Vert ^{2}}\nonumber \\
\leq & \sqrt{\frac{1}{\num}\sum_{i=1}^{\num}\sum_{j=1}^{\num}\left\Vert K(\bx_{i},\bx_{j})\nabla V(\bx_{j})-\nabla_{2}K(\bx_{i},\bx_{j})-K(\by_{i},\by_{j})\nabla V(\by_{j})+\nabla_{2}K(\by_{i},\by_{j})\right\Vert ^{2}}\nonumber \\
\leq & \sqrt{\mathrm{I}+\mathrm{II}+\mathrm{III}+\mathrm{IV}+\mathrm{V}},\label{eq:FP-SVGD-g-lift-1}
\end{align}
where
\begin{align}
\mathrm{I} & \defeq\frac{5}{\num}\sum_{i=1}^{\num}\sum_{j=1}^{\num}\left(K(\bx_{i},\bx_{j})-K(\by_{i},\bx_{j})\right)^{2}\left\Vert \nabla V(\bx_{j})\right\Vert ^{2},\label{eq:FP-SVGD-g-lift-I}\\
\mathrm{II} & \defeq\frac{5}{\num}\sum_{i=1}^{\num}\sum_{j=1}^{\num}\left(K(\by_{i},\bx_{j})-K(\by_{i},\by_{j})\right)^{2}\left\Vert \nabla V(\bx_{j})\right\Vert ^{2},\label{eq:FP-SVGD-g-lift-II}\\
\mathrm{III} & \defeq\frac{5}{\num}\sum_{i=1}^{\num}\sum_{j=1}^{\num}K^{2}(\by_{i},\by_{j})\left\Vert \nabla V(\bx_{j})-\nabla V(\by_{j})\right\Vert ^{2},\label{eq:FP-SVGD-g-lift-III}\\
\mathrm{IV} & \defeq\frac{5}{\num}\sum_{i=1}^{\num}\sum_{j=1}^{\num}\left\Vert \nabla_{2}K(\bx_{i},\bx_{j})-\nabla_{2}K(\by_{i},\bx_{j})\right\Vert ^{2},\label{eq:FP-SVGD-g-lift-IV}\\
\mathrm{V} & \defeq\frac{5}{\num}\sum_{i=1}^{\num}\sum_{j=1}^{\num}\left\Vert \nabla_{2}K(\by_{i},\bx_{j})-\nabla_{2}K(\by_{i},\by_{j})\right\Vert ^{2}.\label{eq:FP-SVGD-g-lift-V}
\end{align}
\textbf{Term $\mathrm{I}$.} Note that
\[
\left|K(\bx_{i},\bx_{j})-K(\by_{i},\bx_{j})\right|=\left|K(\bx_{j},\bx_{i})-K(\bx_{j},\by_{i})\right|\overset{(\ref{eq:FP-SVGD-g-lift-smooth-1})}{\leq}K_{0}K_{1}\left\Vert \bx_{i}-\by_{i}\right\Vert ,
\]
which implies that
\begin{align}
\mathrm{I} & \overset{(\ref{eq:FP-SVGD-g-lift-I})}{\leq}\frac{5K_{0}^{2}K_{1}^{2}}{\num}\sum_{i=1}^{\num}\sum_{j=1}^{\num}\left\Vert \bx_{i}-\by_{i}\right\Vert ^{2}\left\Vert \nabla V(\bx_{j})\right\Vert ^{2}=\frac{5K_{0}^{2}K_{1}^{2}}{\num}\left(\sum_{j=1}^{\num}\left\Vert \nabla V(\bx_{j})\right\Vert ^{2}\right)\left\Vert \stack{\bx}-\stack{\by}\right\Vert ^{2}\nonumber \\
 & \overset{(\ref{eq:FP-SVGD-g-lift-gradient-value})}{\leq}\frac{10K_{0}^{2}K_{1}^{2}\beta}{\num}\left(\sum_{j=1}^{\num}V(\bx_{j})-V_{\star}\right)\left\Vert \stack{\bx}-\stack{\by}\right\Vert ^{2}.\label{eq:FP-SVGD-g-lift-I-bound}
\end{align}
\textbf{Term $\mathrm{II}$.} Note that
\[
\left|K(\by_{i},\bx_{j})-K(\by_{i},\by_{j})\right|\overset{(\ref{eq:FP-SVGD-g-lift-smooth-1})}{\leq}K_{0}K_{1}\left\Vert \bx_{j}-\by_{j}\right\Vert ,
\]
which implies that
\begin{align}
\mathrm{II} & \overset{(\ref{eq:FP-SVGD-g-lift-II})}{\leq}5K_{0}^{2}K_{1}^{2}\sum_{j=1}^{\num}\left\Vert \bx_{j}-\by_{j}\right\Vert ^{2}\left\Vert \nabla V(\bx_{j})\right\Vert ^{2}\leq5K_{0}^{2}K_{1}^{2}\left(\sum_{j=1}^{\num}\left\Vert \nabla V(\bx_{j})\right\Vert ^{2}\right)\left\Vert \stack{\bx}-\stack{\by}\right\Vert ^{2}\nonumber \\
 & \overset{(\ref{eq:FP-SVGD-g-lift-gradient-value})}{\leq}10K_{0}^{2}K_{1}^{2}\beta\left(\sum_{j=1}^{\num}V(\bx_{j})-V_{\star}\right)\left\Vert \stack{\bx}-\stack{\by}\right\Vert ^{2}.\label{eq:FP-SVGD-g-lift-II-bound}
\end{align}
\textbf{Term $\mathrm{III}$.} Note that
\[
\left|K(\by_{i},\by_{j})\right|=\left|\left\langle K(\cdot,\by_{i}),K(\cdot,\by_{j})\right\rangle _{\H}\right|\leq\left\Vert K(\cdot,\by_{i})\right\Vert _{\H}\left\Vert K(\cdot,\by_{j})\right\Vert _{\H}\overset{(\ref{eq:FP-SVGD-g-lift-constant})}{\leq}K_{0}^{2},
\]
which implies that
\begin{equation}
\mathrm{III}\overset{(\ref{eq:FP-SVGD-g-lift-III})}{\leq}5K_{0}^{4}\sum_{j=1}^{\num}\left\Vert \nabla V(\bx_{j})-\nabla V(\by_{j})\right\Vert ^{2}\leq5K_{0}^{4}\beta^{2}\sum_{j=1}^{\num}\left\Vert \bx_{j}-\by_{j}\right\Vert ^{2}=5K_{0}^{4}\beta^{2}\left\Vert \stack{\bx}-\stack{\by}\right\Vert ^{2}.\label{eq:FP-SVGD-g-lift-III-bound}
\end{equation}
\textbf{Term $\mathrm{IV}$.} Note that
\[
\left\Vert \nabla_{2}K(\bx_{i},\bx_{j})-\nabla_{2}K(\by_{i},\bx_{j})\right\Vert \overset{(\ref{eq:FP-SVGD-g-lift-smooth-2})}{\leq}K_{1}^{2}\left\Vert \bx_{i}-\by_{i}\right\Vert ,
\]
which implies that
\begin{equation}
\mathrm{IV}\overset{(\ref{eq:FP-SVGD-g-lift-IV})}{\leq}5K_{1}^{4}\sum_{i=1}^{\num}\left\Vert \bx_{i}-\by_{i}\right\Vert ^{2}=5K_{1}^{4}\left\Vert \stack{\bx}-\stack{\by}\right\Vert ^{2}.\label{eq:FP-SVGD-g-lift-IV-bound}
\end{equation}
\textbf{Term $\mathrm{V}$.} Note that
\[
\left\Vert \nabla_{2}K(\by_{i},\bx_{j})-\nabla_{2}K(\by_{i},\by_{j})\right\Vert \overset{(\ref{eq:FP-SVGD-g-lift-smooth-3})}{\leq}K_{2}\left\Vert \bx_{j}-\by_{j}\right\Vert ,
\]
which implies that
\begin{equation}
\mathrm{V}\overset{(\ref{eq:FP-SVGD-g-lift-V})}{\leq}5K_{2}^{2}\sum_{j=1}^{\num}\left\Vert \bx_{j}-\by_{j}\right\Vert ^{2}=5K_{2}^{2}\left\Vert \stack{\bx}-\stack{\by}\right\Vert ^{2}.\label{eq:FP-SVGD-g-lift-V-bound}
\end{equation}
Finally, we plug (\ref{eq:FP-SVGD-g-lift-I-bound}), (\ref{eq:FP-SVGD-g-lift-II-bound}),
(\ref{eq:FP-SVGD-g-lift-III-bound}), (\ref{eq:FP-SVGD-g-lift-IV-bound}),
and (\ref{eq:FP-SVGD-g-lift-V-bound}) back into $(\ref{eq:FP-SVGD-g-lift-1})$
to conclude that
\[
\left\Vert \bg_{\Q}^{\uparrow\num}(\stack{\bx})-\bg_{\Q}^{\uparrow\num}(\stack{\by})\right\Vert \leq\sqrt{5K_{0}^{4}\beta^{2}+5K_{1}^{4}+5K_{2}^{2}+20K_{0}^{2}K_{1}^{2}\beta\sum_{i=1}^{\num}V(\bx_{i})-V_{\star}}\left\Vert \stack{\bx}-\stack{\by}\right\Vert .
\]
\item By Lemma \ref{lem:lift-Jacobian}, for any $\stack{\bx}\in(\R^{d})^{\num}$,
\begin{align}
\left\Vert \bJ\left[\bg_{\Q}^{\uparrow\num}\right](\stack{\bx})\right\Vert _{\Fro} & \leq\sqrt{2\sum_{i=1}^{\num}\left\Vert \nabla_{2}K(\cdot,\bx_{i})\right\Vert _{\H^{d}}^{2}\left\Vert \bg_{\Q}(\cdot,\stack{\bx})\right\Vert _{\H^{d}}^{2}+2\sum_{i=1}^{\num}\sum_{j=1}^{d}\sum_{k=1}^{\num}\sum_{l=1}^{d}\left(\partial_{2,k,l}g_{\Q,j}(\bx_{i},\stack{\bx})\right)^{2}}\nonumber \\
 & \overset{(\ref{eq:FP-SVGD-g-lift-constant})}{\leq}\sqrt{2\num K_{1}^{2}\left\Vert \bg_{\Q}(\cdot,\stack{\bx})\right\Vert _{\H^{d}}^{2}+2\sum_{i=1}^{\num}\sum_{j=1}^{d}\sum_{k=1}^{\num}\sum_{l=1}^{d}\left(\partial_{2,k,l}g_{\Q,j}(\bx_{i},\stack{\bx})\right)^{2}}.\label{eq:FP-SVGD-g-lift-2}
\end{align}
Given $i\in\left[\num\right]$, $j\in\left[d\right]$, $k\in\left[\num\right]$,
$l\in\left[d\right]$, we observe that
\[
\partial_{2,k,l}g_{\Q,j}(\bx_{i},\stack{\bx})\overset{(\ref{eq:FP-SVGD-g-def})}{=}\frac{1}{\num}\left[\partial_{2,l}K(\bx_{i},\bx_{k})\partial_{j}V(\bx_{k})+K(\bx_{i},\bx_{k})\partial_{l}\partial_{j}V(\bx_{k})-\partial_{2,l}\partial_{2,j}K(\bx_{i},\bx_{k})\right],
\]
which implies that
\begin{align}
 & \sum_{i=1}^{\num}\sum_{j=1}^{d}\sum_{k=1}^{\num}\sum_{l=1}^{d}\left(\partial_{2,k,l}g_{\Q,j}(\bx_{i},\stack{\bx})\right)^{2}\nonumber \\
= & \frac{1}{\num^{2}}\sum_{i=1}^{\num}\sum_{j=1}^{d}\sum_{k=1}^{\num}\sum_{l=1}^{d}\left(\partial_{2,l}K(\bx_{i},\bx_{k})\partial_{j}V(\bx_{k})+K(\bx_{i},\bx_{k})\partial_{l}\partial_{j}V(\bx_{k})-\partial_{2,l}\partial_{2,j}K(\bx_{i},\bx_{k})\right)^{2}\nonumber \\
\leq & \mathrm{VI}+\mathrm{VII}+\mathrm{VIII},\label{eq:FP-SVGD-g-lift-3}
\end{align}
where
\begin{align}
\mathrm{VI} & \defeq\frac{3}{\num^{2}}\sum_{i=1}^{\num}\sum_{j=1}^{d}\sum_{k=1}^{\num}\sum_{l=1}^{d}\left(\partial_{2,l}K(\bx_{i},\bx_{k})\partial_{j}V(\bx_{k})\right)^{2},\label{eq:FP-SVGD-g-lift-VI}\\
\mathrm{VII} & \defeq\frac{3}{\num^{2}}\sum_{i=1}^{\num}\sum_{j=1}^{d}\sum_{k=1}^{\num}\sum_{l=1}^{d}\left(K(\bx_{i},\bx_{k})\partial_{l}\partial_{j}V(\bx_{k})\right)^{2},\label{eq:FP-SVGD-g-lift-VII}\\
\mathrm{VIII} & \defeq\frac{3}{\num^{2}}\sum_{i=1}^{\num}\sum_{j=1}^{d}\sum_{k=1}^{\num}\sum_{l=1}^{d}\left(\partial_{2,l}\partial_{2,j}K(\bx_{i},\bx_{k})\right)^{2}.\label{eq:FP-SVGD-g-lift-VIII}
\end{align}
\textbf{Term $\mathrm{VI}$.} We have
\begin{align*}
\left|\partial_{2,l}K(\bx_{i},\bx_{k})\right| & =\left|\left\langle K(\cdot,\bx_{i}),\partial_{2,l}K(\cdot,\bx_{k})\right\rangle _{\H}\right|\\
 & \leq\left\Vert K(\cdot,\bx_{i})\right\Vert _{\H}\left\Vert \partial_{2,l}K(\cdot,\bx_{k})\right\Vert _{\H}\overset{(\ref{eq:FP-SVGD-g-lift-constant})}{\leq}K_{0}\left\Vert \partial_{2,l}K(\cdot,\bx_{k})\right\Vert _{\H},
\end{align*}
which implies that
\begin{align}
\mathrm{VI} & \overset{(\ref{eq:FP-SVGD-g-lift-VI})}{\leq}\frac{3}{\num^{2}}\sum_{i=1}^{\num}\sum_{j=1}^{d}\sum_{k=1}^{\num}\sum_{l=1}^{d}\left(K_{0}\left\Vert \partial_{2,l}K(\cdot,\bx_{k})\right\Vert _{\H}\partial_{j}V(\bx_{k})\right)^{2}\nonumber \\
 & =\frac{3K_{0}^{2}}{\num}\sum_{k=1}^{\num}\left(\sum_{l=1}^{d}\left\Vert \partial_{2,l}K(\cdot,\bx_{k})\right\Vert _{\H}^{2}\right)\left(\sum_{j=1}^{d}\left(\partial_{j}V(\bx_{k})\right)^{2}\right)\nonumber \\
 & =\frac{3K_{0}^{2}}{\num}\sum_{k=1}^{\num}\left\Vert \nabla_{2}K(\cdot,\bx_{k})\right\Vert _{\H^{d}}^{2}\left\Vert \nabla V(\bx_{k})\right\Vert ^{2}\nonumber \\
 & \overset{(\ref{eq:FP-SVGD-g-lift-constant})}{\leq}\frac{3K_{0}^{2}K_{1}^{2}}{\num}\sum_{k=1}^{\num}\left\Vert \nabla V(\bx_{k})\right\Vert ^{2}\overset{(\ref{eq:FP-SVGD-g-lift-gradient-value})}{\leq}\frac{6K_{0}^{2}K_{1}^{2}\beta}{\num}\sum_{k=1}^{\num}V(\bx_{k})-V_{\star}.\label{eq:FP-SVGD-g-lift-VI-bound}
\end{align}
\textbf{Term $\mathrm{VII}$.} We have
\[
\left|K(\bx_{i},\bx_{k})\right|=\left|\left\langle K(\cdot,\bx_{i}),K(\cdot,\bx_{k})\right\rangle _{\H}\right|\leq\left\Vert K(\cdot,\bx_{i})\right\Vert _{\H}\left\Vert K(\cdot,\bx_{k})\right\Vert _{\H}\overset{(\ref{eq:FP-SVGD-g-lift-constant})}{\leq}K_{0}^{2},
\]
and, under Assumption \ref{enu:FP-SVGD-smooth+lb},
\[
\sup_{\bx\in\R^{d}}\left\Vert \nabla^{2}V(\bx)\right\Vert _{\Fro}\leq\sup_{\bx\in\R^{d}}\sqrt{d}\left\Vert \nabla^{2}V(\bx)\right\Vert _{\op}\leq\sqrt{d}\beta,
\]
which together imply that
\begin{equation}
\mathrm{VII}\overset{(\ref{eq:FP-SVGD-g-lift-VII})}{\leq}\frac{3K_{0}^{4}}{\num^{2}}\sum_{i=1}^{\num}\sum_{j=1}^{d}\sum_{k=1}^{\num}\sum_{l=1}^{d}\left(\partial_{l}\partial_{j}V(\bx_{k})\right)^{2}=\frac{3K_{0}^{4}}{\num^{2}}\sum_{i=1}^{\num}\sum_{k=1}^{\num}\left\Vert \nabla^{2}V(\bx_{k})\right\Vert _{\Fro}^{2}\leq3dK_{0}^{4}\beta^{2}.\label{eq:FP-SVGD-g-lift-VII-bound}
\end{equation}
\textbf{Term $\mathrm{VIII}$.} We have
\begin{equation}
\mathrm{VIII}\overset{(\ref{eq:FP-SVGD-g-lift-VIII})}{=}\frac{3}{\num^{2}}\sum_{i=1}^{\num}\sum_{k=1}^{\num}\left\Vert \nabla_{2}^{2}K(\bx_{i},\bx_{k})\right\Vert _{\mathrm{F}}^{2}\overset{(\ref{eq:FP-SVGD-g-lift-constant})}{\leq}3K_{2}^{2}.\label{eq:FP-SVGD-g-lift-VIII-bound}
\end{equation}
Finally, we plug (\ref{eq:FP-SVGD-g-lift-VI-bound}), (\ref{eq:FP-SVGD-g-lift-VII-bound}),
and (\ref{eq:FP-SVGD-g-lift-VIII-bound}) back into (\ref{eq:FP-SVGD-g-lift-3})
to obtain that
\[
\sum_{i=1}^{\num}\sum_{j=1}^{d}\sum_{k=1}^{\num}\sum_{l=1}^{d}\left(\partial_{2,k,l}g_{\Q,j}(\bx_{i},\stack{\bx})\right)^{2}\leq3dK_{0}^{4}\beta^{2}+3K_{2}^{2}+\frac{6K_{0}^{2}K_{1}^{2}\beta}{\num}\sum_{k=1}^{\num}V(\bx_{k})-V_{\star}.
\]
We combine the above inequality with (\ref{eq:FP-SVGD-g-lift-2})
to have
\[
\left\Vert \bJ\left[\bg_{\Q}^{\uparrow\num}\right](\stack{\bx})\right\Vert _{\Fro}\leq\sqrt{2\num K_{1}^{2}\left\Vert \bg_{\Q}(\cdot,\stack{\bx})\right\Vert _{\H^{d}}^{2}+6dK_{0}^{4}\beta^{2}+6K_{2}^{2}+\frac{12K_{0}^{2}K_{1}^{2}\beta}{\num}\sum_{k=1}^{\num}V(\bx_{k})-V_{\star}}.
\]
\end{enumerate}
\end{proof}

\subsubsection{Proof of Lemma \ref{lem:FP-SVGD-potential}\label{subsec:Proof-of-Lemma-potential}}

\begin{proof}
Given $t\in\left[T\right]$, by $\beta$-smoothness (cf. Assumption
\ref{enu:FP-SVGD-smooth+lb}), for all $i\in\left[\num\right]$,
\begin{align*}
V(\bx_{i}(t+1)) & \leq V(\bx_{i}(t))+\left\langle \nabla V(\bx_{i}(t)),\bx_{i}(t+1)-\bx_{i}(t)\right\rangle +\frac{\beta}{2}\left\Vert \bx_{i}(t+1)-\bx_{i}(t)\right\Vert ^{2}\\
 & =V(\bx_{i}(t))-\eta_{t}\left\langle \nabla V(\bx_{i}(t)),\bg_{\Q}(\bx_{i}(t),\stack{\bx}(t))\right\rangle +\frac{\eta_{t}^{2}\beta}{2}\left\Vert \bg_{\Q}(\bx_{i}(t),\stack{\bx}(t))\right\Vert ^{2},
\end{align*}
which implies that
\begin{equation}
\frac{1}{\num}\sum_{i=1}^{\num}V(\bx_{i}(t+1))\leq\frac{1}{\num}\sum_{i=1}^{\num}V(\bx_{i}(t))-\eta_{t}\left\langle \nabla V(\bx_{i}(t)),\bg_{\Q}(\bx_{i}(t),\stack{\bx}(t))\right\rangle +\frac{\eta_{t}^{2}\beta}{2}\left\Vert \bg_{\Q}(\bx_{i}(t),\stack{\bx}(t))\right\Vert ^{2}.\label{eq:FP-SVGD-potential-1}
\end{equation}

By the kernel trick, for all $i\in\left[\num\right]$, we have
\begin{align}
 & \left\langle \nabla V(\bx_{i}(t)),\bg_{\Q}(\bx_{i}(t),\stack{\bx}(t))\right\rangle =\sum_{j=1}^{d}\partial_{j}V(\bx_{i}(t))g_{\Q,j}(\bx_{i}(t),\stack{\bx}(t))\nonumber \\
= & \sum_{j=1}^{d}\partial_{j}V(\bx_{i}(t))\left\langle g_{\Q,j}(\cdot,\stack{\bx}(t)),K(\cdot,\bx_{i}(t))\right\rangle _{\H}=\left\langle K(\cdot,\bx_{i}(t))\nabla V(\bx_{i}(t)),\bg_{\Q}(\cdot,\stack{\bx}(t))\right\rangle _{\H^{d}}.\label{eq:FP-SVGD-potential-2}
\end{align}
Combine (\ref{eq:FP-SVGD-potential-1}) and (\ref{eq:FP-SVGD-potential-2})
to obtain that
\begin{align}
 & \frac{1}{\num}\sum_{i=1}^{\num}V(\bx_{i}(t+1))\nonumber \\
\leq & \frac{1}{\num}\sum_{i=1}^{\num}V(\bx_{i}(t))-\eta_{t}\left\langle \frac{1}{\num}\sum_{i=1}^{\num}K(\cdot,\bx_{i}(t))\nabla V(\bx_{i}(t)),\bg_{\Q}(\cdot,\stack{\bx}(t))\right\rangle _{\H^{d}}+\frac{\eta_{t}^{2}\beta}{2\num}\sum_{i=1}^{\num}\left\Vert \bg_{\Q}(\bx_{i}(t),\stack{\bx}(t))\right\Vert ^{2}\nonumber \\
\overset{(a)}{\leq} & \frac{1}{\num}\sum_{i=1}^{\num}V(\bx_{i}(t))-\eta_{t}\left\langle \frac{1}{\num}\sum_{i=1}^{\num}K(\cdot,\bx_{i}(t))\nabla V(\bx_{i}(t)),\bg_{\Q}(\cdot,\stack{\bx}(t))\right\rangle _{\H^{d}}+\frac{\eta_{t}^{2}K_{0}^{2}\beta}{2}\left\Vert \bg_{\Q}(\cdot,\stack{\bx}(t))\right\Vert _{\H^{d}}^{2}\nonumber \\
= & \frac{1}{\num}\sum_{i=1}^{\num}V(\bx_{i}(t))-\frac{\eta_{t}-\eta_{t}^{2}K_{0}^{2}\beta}{2}\left\Vert \bg_{\Q}(\cdot,\stack{\bx}(t))\right\Vert _{\H^{d}}^{2}-\frac{\eta_{t}}{2}\left\Vert \frac{1}{\num}\sum_{i=1}^{\num}K(\cdot,\bx_{i}(t))\nabla V(\bx_{i}(t))\right\Vert _{\H^{d}}^{2}\nonumber \\
 & +\frac{\eta_{t}}{2}\left\Vert \frac{1}{\num}\sum_{i=1}^{\num}K(\cdot,\bx_{i}(t))\nabla V(\bx_{i}(t))-\bg_{\Q}(\cdot,\stack{\bx}(t))\right\Vert _{\H^{d}}^{2}\nonumber \\
\overset{(\ref{eq:FP-SVGD-g-def})}{=} & \frac{1}{\num}\sum_{i=1}^{\num}V(\bx_{i}(t))-\frac{\eta_{t}-\eta_{t}^{2}K_{0}^{2}\beta}{2}\left\Vert \bg_{\Q}(\cdot,\stack{\bx}(t))\right\Vert _{\H^{d}}^{2}-\frac{\eta_{t}}{2}\left\Vert \frac{1}{\num}\sum_{i=1}^{\num}K(\cdot,\bx_{i}(t))\nabla V(\bx_{i}(t))\right\Vert _{\H^{d}}^{2}\nonumber \\
 & +\frac{\eta_{t}}{2}\left\Vert \frac{1}{\num}\sum_{i=1}^{\num}\nabla_{2}K(\cdot,\bx_{i}(t))\right\Vert _{\H^{d}}^{2}\overset{(b)}{\leq}\frac{1}{\num}\sum_{i=1}^{\num}V(\bx_{i}(t))+\frac{\eta_{t}K_{1}^{2}}{2},\label{eq:FP-SVGD-potential-3}
\end{align}
where $(a)$ is due to Lemma \ref{lem:RKHS-norm} and Assumption \ref{enu:FP-SVGD-kernel}
and $(b)$ follows from $\eta_{t}\leq\frac{1}{K_{0}^{2}\beta}\Rightarrow\eta_{t}-\eta_{t}^{2}K_{0}^{2}\beta\geq0$
and $\left\Vert \frac{1}{\num}\sum_{i=1}^{\num}\nabla_{2}K(\cdot,\bx_{i}(t))\right\Vert _{\H^{d}}\leq\frac{1}{\num}\sum_{i=1}^{\num}\left\Vert \nabla_{2}K(\cdot,\bx_{i}(t))\right\Vert _{\H^{d}}\leq K_{1}$
(cf. Assumption \ref{enu:FP-SVGD-kernel}).

Finally, iterating (\ref{eq:FP-SVGD-potential-3}), we have, for any
$t\in\left[T\right]$,
\[
\frac{1}{\num}\sum_{i=1}^{\num}V(\bx_{i}(t+1))\leq\frac{1}{\num}\sum_{i=1}^{\num}V(\bx_{i}(1))+\frac{K_{1}^{2}}{2}\sum_{s=1}^{t}\eta_{s}\leq V^{\star}+\frac{K_{1}^{2}}{2}\sum_{s=1}^{t}\eta_{s},
\]
where the last step is due to the initial condition (cf. Assumption
\ref{enu:FP-SVGD-initial}). After subtracting $V_{\star}$ from both
sides and changing $t$ to $t-1$, we conclude the proof.
\end{proof}